\documentclass[11pt,a4paper]{kinex}

\usepackage[authoryear,sort&compress,round]{natbib}
\usepackage{amsmath,amssymb,booktabs,tabularx,array,multirow}
\usepackage{subcaption}
\usepackage{wrapfig}
\usepackage{float}
\usepackage{placeins}
\usepackage{xspace}
\usepackage{tikz}
\usetikzlibrary{arrows.meta,positioning,fit,backgrounds,calc,shapes.geometric,decorations.pathreplacing}

\newcommand{\kinex}{\textsc{Kinex}\xspace}
\newcommand{\kinexsim}{\textsc{Kinex-Sim}\xspace}
\newcommand{\code}[1]{\texttt{#1}}

\newif\ifdraft
\drafttrue

\newcommand{\feedback}[2][]{\ifdraft{\color{KinexControl!80!black}\textbf{[Feedback\if\relax\detokenize{#1}\relax\else~(#1)\fi:}~#2\textbf{]}}\fi}

\newcommand{\oursrow}{\rowcolor{KinexSoft}}

\title{Kinex: One Self-Improving Agent for Every Robot}
\shorttitle{Kinex: One Self-Improving Agent for Every Robot}

\author{%
  Chenxiao Gao$^{1,*}$,
  Rushi Qiang$^{1,*}$,
  Haitong Ma$^{2,*}$,
  Yizhou Zhao$^{1,*}$,
  Huijie Tang$^{1}$,\\
  \bfseries Yuyang Zhang$^{2}$,
  Lening Li$^{2}$,
  Na Li$^{2,\dagger}$,
  Bo Dai$^{1,\dagger}$\\
  \normalfont $^{1}$Georgia Institute of Technology\qquad $^{2}$Harvard University%
}
\authornote{$^*$Core contributors.\qquad $^\dagger$Equal advising.}
\correspondingauthor{\href{mailto:cgao@gatech.edu}{\texttt{cgao@gatech.edu}}, \href{mailto:bodai@cc.gatech.edu}{\texttt{bodai@cc.gatech.edu}}}

\projectlinks{%
  \projectlink{\kinexsymbol}{Website}{https://kinex-agent.org}
  \projectlink{\faGithub}{Code}{https://github.com/stacx-lab/kinex}
  \projectlink{\faBook}{Documentation}{https://kinex-agent.org/docs/}%
}

\begin{abstract}
Coding agents now excel at software engineering, yet controlling physical robots remains difficult without a general embodied harness.
Existing harnesses rely on rigid task-specific wrappers, suffer from timing mismatches between simulation and hardware, and expose static tools that cannot accumulate experience.
We present the \kinex agent, which equips any foundation model with a general and self-improving robotics harness, allowing it to operate across diverse robot morphologies in both simulation and the real world. 
\kinex structures robot control into three layers, comprising a \emph{Device} layer of modular ROS~2 interfaces, an \emph{Execution} layer orchestrating them via Python \code{asyncio} over a persistent runtime with a unified \code{world} clock for sim-to-real alignment, and a \emph{Skill} layer of progressively disclosed procedural guidance.
Beyond interactive control, \kinex supports two self-improving deployment modes: \emph{Code-as-Policy} distills a standalone task program that runs with zero LLM calls, while \emph{Code-as-Skill} distills a reusable, task-agnostic library of tools and skills that an LLM agent invokes at runtime, transferring across unseen tasks and models.
Empirically, on RoboDojo at the highest reasoning effort, \kinex with only raw primitives operates purely zero-shot without prior task knowledge and reaches 77.4\% success at up to $4.8\times$ lower API cost than baseline harnesses, while self-improvement via \emph{Code-as-Skill} raises this to 79.8\%.
On RoboCasa, \emph{Code-as-Skill} doubles zero-shot success from 41\% to 82\% and transfers directly across unseen models. In real-world trials on a physical bimanual robot, \kinex simplifies hardware onboarding and achieves zero-shot control with 32\% lower wall time and 49\% lower API cost on average than baseline harnesses, while simulation-distilled \emph{Code-as-Policy} programs transfer zero-shot to cut execution time by over $3\times$ with zero LLM calls at runtime.
\end{abstract}

\teaser{
\begin{figure}[H]
\centering
\vspace{-2pt}
\resizebox{\linewidth}{!}{\input{figures/kinex-overview.tikz}}
\caption{\textbf{The \kinex agent.} \kinex pairs any foundation model with a three-layer harness that connects it to physical and simulated robots. This architecture enables self-improvement, allowing the agent to control robots, compose tools, and consolidate reusable programs and skills.}
\label{fig:overview}
\end{figure}
}

\begin{document}
\maketitle
\clearpage

\section{Introduction}
\label{sec:intro}

Coding agents powered by foundation models now excel at writing, executing, and debugging software in general computing environments~\citep{wang2024codeact,yang2024sweagent,xie2024osworld}.
In robotics, foundation-model control has progressed along two tracks: end-to-end vision-language-action (VLA) policies mapping observations directly to low-level actions~\citep{brohan2023rt2,kim2024openvla,black2025pi0,black2025pi05}, and language planners synthesizing executable code over fixed primitives~\citep{ahn2022saycan,liang2023code,sun2023adaplanner,huang2023voxposer,huang2024rekep}.
Yet end-to-end policies struggle with open-vocabulary instructions and novel compositions without task-specific data, while existing code planners rely on hand-crafted, benchmark-specific APIs.
This gap has spurred \emph{robot-use agents} (RUAs) that connect coding agents directly to robots, where the mediating \emph{harness} proves as decisive as the underlying model~\citep{chu2026openrua,yuan2026openrua,lai2026harnessstudy}.

Despite rapid progress, existing RUA harnesses largely prescribe rigid, task- or benchmark-specific wrappers~\citep{yuan2026openrua,yang2026ora,wang2026thea,li2026roboharness,shen2026embodiedswe}.
By pre-bundling high-level composite logic across perception, kinematics, and actuation into fixed APIs, they fail to express the foundational primitives of a robotics stack and hinder integration with existing hardware, neural models, and robotics packages.
Meanwhile, public simulation benchmarks~\citep{liu2023libero,nasiriany2024robocasa,chen2026robodojo} rely on synchronous \code{step(action)} loops and simulator-specific clocks that diverge from asynchronous real-world hardware execution, and physical deployment still requires manual driver setup and calibration.
Moreover, static tool suites cap zero-shot performance by locking in fixed behaviors and preventing agents from composing custom control logic, while self-improving harnesses built atop such bespoke APIs likewise yield limited gains~\citep{lu2026aspire,chen2026gap,hu2026etm,wang2026regenharness,li2026embodiedevo,huang2026rax}.

Rather than pre-engineering every high-level tool, we argue that a general robotics harness should take an \emph{infrastructure-first} approach satisfying three foundational properties:
(i)~\emph{primitive expressiveness}, exposing existing hardware drivers, neural models, and ROS~2 packages~\citep{macenski2022ros2} through foundational robot operations spanning one-shot queries, continuous streams, and long-running asynchronous actions;
(ii)~\emph{real-sim consistency}, aligning interfaces, timing, and setup so that identical programs transfer unchanged across simulators and physical hardware; and
(iii)~\emph{compositionality}, enabling agents to compose primitives into custom tools and skills, both as reasoning scales and as they consolidate past experience.
We realize this paradigm in the \kinex agent, which pairs any foundation model with the \kinex harness.
\kinex builds on three pillars (Figure~\ref{fig:overview}):
\begin{itemize}
  \item \textbf{Device--Execution--Skill Architecture (Section~\ref{sec:architecture}).}
  A three-layer ROS~2 stack exposing hardware, neural models, and robotics packages as typed devices, orchestrating them via Python \code{asyncio} programs on a persistent runtime, and encoding procedural guidance and onboarding workflows in progressively disclosed Markdown skills.

  \item \textbf{Real-Sim Alignment (Section~\ref{sec:realsim}).}
  \kinex combines a multi-simulator ROS~2 suite (\kinexsim) wrapping eight public benchmarks with 14 robot embodiments and 892 tasks, agent-assisted hardware onboarding, and unified spatial and temporal management anchored by a shared \code{world} clock so identical programs and skills run unchanged across simulation and physical hardware.

  \item \textbf{Self-Improving Embodied Harness (Section~\ref{sec:selfimprove}).}
  Agents practice in isolated parallel trials and distill their experience into two self-improving deployment modes: \emph{Code-as-Policy}, a standalone task program that runs with zero LLM calls, and \emph{Code-as-Skill}, a reusable, task-agnostic tool and skill library that an LLM agent invokes at runtime.
\end{itemize}

We validate this design across simulation benchmarks and physical hardware (Section~\ref{sec:experiments}).
On RoboDojo at the highest reasoning effort, \kinex with only raw primitives runs purely zero-shot with no prior task knowledge or hand-crafted tools, reaching 77.4\% success to surpass every hand-designed baseline at nearly $5\times$ lower API cost than human-designed tools, while self-improvement via \emph{Code-as-Skill} further raises this to 79.8\%.
On RoboCasa, \emph{Code-as-Skill} doubles zero-shot success across the 50 target tasks from 41\% to 82\%, reduces agent turns by about 30\%, and transfers directly across unseen models.
In real-world trials on a physical bimanual robot, \kinex simplifies hardware onboarding and cuts zero-shot wall time by 32\% and API cost by 49\% on average compared to OpenRUA~\citep{chu2026openrua}, while simulation-distilled \emph{Code-as-Policy} programs transfer zero-shot to run over $3\times$ faster with zero LLM calls at runtime.

\section{System Architecture: The Three-Layer Stack}
\label{sec:architecture}
\kinex organizes robot control into an \emph{infrastructure-first} stack comprising the \emph{Device}, \emph{Execution}, and \emph{Skill} layers (Figure~\ref{fig:overview}).
By decoupling typed ROS~2 capabilities (Section~\ref{sec:devices}), asynchronous Python orchestration (Section~\ref{sec:graph}), and progressively disclosed procedural guidance (Section~\ref{sec:skills-integration}), this architecture lets coding agents control any robot morphology and compose arbitrary multi-device workflows without task-specific wrappers.

\subsection{The Device Layer: Typed Decomposition over ROS~2}
\label{sec:devices}
\begin{figure}[htbp]
\centering
\captionsetup{skip=4pt}
\begin{tikzpicture}[x=1bp,y=-1bp,line cap=round,line join=round,
  every node/.style={inner sep=0pt,outer sep=0pt,text=devInk},
  heading/.style={anchor=base west,font=\fontsize{11.7}{13}\kinexfigureheading},
  column heading/.style={anchor=base west,font=\fontfamily{lato-TLF}\bfseries\fontsize{8.5}{9}\selectfont},
  detail/.style={anchor=base west,font=\fontfamily{lato-TLF}\mdseries\fontsize{7.8}{8.8}\selectfont},
  identifier/.style={anchor=base west,font=\ttfamily\mdseries\fontsize{7.8}{8.8}\selectfont},
  profile type/.style={text=devViolet,font=\ttfamily\mdseries\fontsize{7.3}{8}\selectfont},
  shell/.style={draw=devInk,line width=.8bp},
  guide/.style={draw=devViolet!75,line width=.65bp},
  pics/arm/.style={code={
    \draw[draw=devInk,line width=7.7bp] (0,0) -- (-13,21) -- (-8,41);
    \draw[draw=devLilac,line width=5.9bp] (0,0) -- (-13,21) -- (-8,41);
    \draw[draw=devViolet,line width=1.1bp] (-4,5) -- (-10,15) (-10,27) -- (-7,36);
    \foreach \joint/\radius in {(0,0)/5,(-13,21)/4.4,(-8,41)/3.2}{
      \filldraw[shell,fill=devSoft] \joint circle[radius=\radius bp];
      \fill[devViolet] \joint circle[radius=1.6bp];
    }
    \path[shell,fill=devInk,rounded corners=1bp] (-16,36) rectangle (-9,40.7);
    \fill[devLilac] (-13,38.3) circle[radius=1.4bp];
    \path[shell,fill=devLilac,rounded corners=.9bp] (-13,46) rectangle (-3,50.4);
    \draw[shell,line width=1.8bp] (-11.5,51) -- (-11.5,55) -- (-9.4,58)
                                     (-4.5,51) -- (-4.5,55) -- (-6.6,58);
  }}
]
\definecolor{devInk}{HTML}{272938}
\definecolor{devViolet}{HTML}{6258AE}
\definecolor{devLilac}{HTML}{DBD8FA}
\definecolor{devSoft}{HTML}{F3F2FA}
\definecolor{devLine}{HTML}{A9A9C0}
\path[use as bounding box] (0,0) rectangle (453,221);
\path[fill=devSoft!62,draw=devLine!73,line width=.65bp,rounded corners=6bp]
  (.4,.4) rectangle (452.6,220.6);
\begin{scope}[shift={(0,7)}]
\draw[devLine!70,line width=.5bp] (226,2) -- (226,134);
\node[heading] at (8,11) {Bimanual mobile manipulator};
\node[heading] at (235,11) {Quadruped manipulator};
\newcommand{\devCallout}[5]{%
  \draw[guide] #3;
  \node[identifier,anchor=base #1,yshift=1bp] at #2 {#4};
  \node[profile type,anchor=base #1,yshift=-7bp] at #2 {#5};}

\begin{scope}[shift={(6.5,3)},scale=.93]
\begin{scope}[shift={(119,0)}]
  \draw[devLine,densely dashed,line width=.55bp] (0,35) -- (0,43) (0,106) -- (0,113);
  \path[shell,fill=devSoft,rounded corners=2bp] (-14,21) rectangle (14,35);
  \path[fill=devInk,rounded corners=2bp] (-11.5,23.5) rectangle (11.5,32.5);
  \foreach \x in {-6,6}{\fill[devLilac] (\x,28) circle[radius=2.1bp];}
  \path[shell,fill=devLilac,rounded corners=1.2bp]
    (-19,43) -- (19,43) -- (16,56) -- (9,61) -- (-9,61) -- (-16,56) -- cycle;
  \path[shell,fill=devSoft,rounded corners=1bp]
    (-9,61) -- (9,61) -- (7,101) -- (3,106) -- (-5,106) -- (-8,101) -- cycle;
  \path[fill=devViolet] (-4,64) rectangle (0,99);
  \foreach \y in {70,80,90}{\draw[devViolet!70,line width=.8bp] (3,\y) -- (6,\y);}
  \draw[devInk,line width=2bp] (-23,48) -- (-18,48) (18,48) -- (23,48);
  \pic at (-25,48) {arm};
  \pic[xscale=-1] at (25,48) {arm};
  \foreach \x in {-21,21}{
    \path[shell,fill=devInk,rounded corners=2bp] (\x-4.5,129) rectangle (\x+4.5,140);
  }
  \path[shell,fill=devLilac] (-29,121) -- (-20,113) -- (19,113) -- (29,121)
    -- (28,130) -- (21,135) -- (-21,135) -- (-28,130) -- cycle;
  \draw[shell,fill=devSoft] (-29,121) -- (-20,113) -- (19,113) -- (29,121)
    -- (21,125) -- (-21,125) -- cycle;
  \path[fill=devInk,rounded corners=1bp] (-14,129) rectangle (14,131);
\end{scope}

\devCallout{east}{(59,28)}{(62,28) -- (103,28)}{head\_camera}{rgbd}
\devCallout{east}{(59,55)}{(62,55) -- (88,55)}{right\_arm}{joint}
\devCallout{east}{(59,79)}{(62,79) -- (68,79) -- (78,86)}{right\_camera}{rgbd}
\devCallout{east}{(59,102)}{(62,102) -- (73,102) -- (82,97)}{right\_gripper}{gripper}
\devCallout{east}{(59,126)}{(62,126) -- (88,126)}{base}{locomotion}
\devCallout{west}{(178,55)}{(175,55) -- (150,55)}{left\_arm}{joint}
\devCallout{west}{(178,79)}{(175,79) -- (170,79) -- (160,86)}{left\_camera}{rgbd}
\devCallout{west}{(178,102)}{(175,102) -- (166,102) -- (156,97)}{left\_gripper}{gripper}
\devCallout{west}{(178,126)}{(175,126) -- (157,126) -- (127,95)}{torso}{joint}
\end{scope}

\begin{scope}[shift={(235,0)}]
  \newcommand{\devLeg}[4]{%
    \begin{scope}
      \coordinate (hip) at #1; \coordinate (knee) at #2; \coordinate (foot) at #3;
      \draw[devInk,line width=7.7bp] (hip) -- (knee);
      \draw[#4,line width=5.9bp] (hip) -- (knee);
      \draw[devInk,line width=3.5bp] (knee) -- (foot);
      \draw[#4,line width=1.7bp] (knee) -- (foot);
      \filldraw[shell,fill=#4] (knee) circle[radius=3.3bp];
      \fill[devInk] (knee) circle[radius=1.15bp];
      \begin{scope}[shift={(foot)}]
        \path[shell,fill=devInk,rounded corners=1.1bp]
          (-2.1,-1.5) -- (1.9,-1.7) -- (4.6,.2) -- (4.3,1.9) -- (-3,1.9) -- cycle;
      \end{scope}
    \end{scope}}
  \devLeg{(76,78)}{(70,99)}{(83,122)}{devLine}
  \devLeg{(144,77)}{(136,99)}{(148,121)}{devLine}

  \path[shell,fill=devSoft] (58,72) -- (72,64) -- (138,64) -- (152,69)
    -- (137,76) -- (67,77) -- cycle;
  \path[shell,fill=devLilac] (58,72) -- (67,77) -- (137,76) -- (134,86)
    -- (125,91) -- (74,90) -- (61,86) -- cycle;
  \path[shell,fill=devViolet!64] (137,76) -- (152,69) -- (152,78) -- (146,84)
    -- (134,86) -- cycle;
  \path[fill=devSoft] (76,79) -- (119,78.5) -- (113,85.5) -- (83,85.5) -- cycle;
  \foreach \x in {88,92,96,100}{\draw[devLine,line width=1bp] (\x,83.3) -- ++(2.2,-2.7);}
  \devLeg{(66,82)}{(54,103)}{(62,130)}{devLilac}
  \devLeg{(130,82)}{(115,105)}{(125,131)}{devLilac}
  \foreach \x in {66,130}{
    \filldraw[shell,fill=devSoft] (\x,82) circle[radius=5.3bp];
    \filldraw[draw=devInk,line width=.55bp,fill=devViolet!72] (\x,82) circle[radius=3.1bp];}

  \path[shell,fill=devInk] (74,69) -- (80,65.5) -- (88,67.1) -- (82,71) -- cycle;
  \draw[devLilac,line width=.65bp] (78,68.8) -- (81.2,67) -- (84.5,67.7);
  \path[draw=devInk,fill=devInk,rounded corners=.8bp]
    (139,76.1) -- (151,70.2) -- (151,75) -- (139,81) -- cycle;
  \foreach \x/\y in {142/77,148/74.2}{\fill[devLilac] (\x,\y) circle[radius=1.35bp];}

  \path[shell,fill=devViolet!75] (98,64.2) -- (106,59.5) -- (121,61.7)
    -- (121,66.4) -- (114,70.4) -- (98,68.5) -- cycle;
  \path[shell,fill=devSoft] (98,64.2) -- (105.5,59.7) -- (121,61.7)
    -- (113.8,66) -- cycle;
  \draw[devInk,line width=8bp] (109,61) -- (94,42) -- (115,27);
  \draw[devLilac,line width=6.1bp] (109,61) -- (94,42) -- (115,27);
  \draw[devViolet,line width=.9bp] (104,57.2) -- (97.4,48.8) (99.2,40.3) -- (109,33.3);
  \draw[devInk,line width=5.3bp] (115,27) -- (130,31);
  \draw[devLilac,line width=3.8bp] (115,27) -- (130,31);
  \foreach \x/\y/\r in {109/61/4.7,94/42/4.6,115/27/3.5,130/31/2.8}{
    \filldraw[shell,fill=devSoft] (\x,\y) circle[radius=\r bp];
    \fill[devViolet] (\x,\y) circle[radius=1.4bp];}
  \begin{scope}[shift={(129,31)},rotate=-19]
    \path[shell,fill=devLilac,rounded corners=.8bp] (1,-4) rectangle (5,4);
    \draw[devInk,line width=1.6bp] (5,-3.2) -- (10.5,-3.4) -- (13,-1.4)
      (5,3.2) -- (10.5,3.4) -- (13,1.4);
  \end{scope}
  \path[shell,fill=devInk,rounded corners=.8bp] (119.6,22.3) rectangle (126.5,26.8);
  \fill[devLilac] (124.7,24.5) circle[radius=1.2bp];

  \devCallout{east}{(42,42)}{(45,42) -- (88.5,42)}{arm}{joint}
  \devCallout{east}{(42,64)}{(45,64) -- (64,64) -- (75.5,67.7)}{body\_imu}{imu}
  \devCallout{east}{(42,90)}{(45,90) -- (53,90) -- (59.2,85.5)}{base}{locomotion}
  \devCallout{west}{(160,25)}{(157,25) -- (128,25)}{wrist\_camera}{rgb}
  \devCallout{west}{(160,46)}{(157,46) -- (152,46) -- (141.5,36.2)}{gripper}{gripper}
  \devCallout{west}{(160,75)}{(157,75) -- (152.4,75)}{front\_camera}{rgbd}
\end{scope}

\node[heading] (keytitle) at (8,151) {Kinex device types};
\node[detail,anchor=base east] (legend) at (445,150) {Hardware shown above};
\fill[devViolet] ([xshift=-4.3bp]legend.west) circle[radius=1.5bp];
\draw[devLine!75,line width=.5bp]
  ([xshift=5bp]keytitle.east |- legend.west) -- ([xshift=-10bp]legend.west);
\foreach \x/\category in {8/Actuation,157/Sensing,307/World and extensions}{
  \node[column heading,text=devViolet] at (\x,163.8) {\category};}
\foreach \x/\y/\type/\example in {
  8/174/locomotion/Wheeled or legged base,8/184/joint/Arm or torso,
  8/194/gripper/Parallel gripper,8/204/suction/Vacuum cup,
  157/174/rgb/Color camera,157/184/rgbd/Color and depth camera,
  157/194/imu/Inertial sensor,157/204/force\_torque/{Wrist force/torque},
  307/174/world/World frame and clock,307/184/model/Segmentation model,
  307/194/other/Custom device}{
  \node[identifier] at (\x+6,\y) {\type};
  \node[detail] at (\x+60,\y) {\example};
}
\foreach \x/\y in {8/174,8/184,8/194,157/174,157/184,157/194}{
  \fill[devViolet] (\x+1.7,\y-2.4) circle[radius=1.5bp];}
\end{scope}
\end{tikzpicture}
\caption{\textbf{From robot hardware to typed \kinex devices.}
Each component shows its device name above its profile type (e.g., both wheeled and quadruped bases share \code{locomotion}), drawn from the eleven types listed below.}
\label{fig:device-decomposition}
\end{figure}
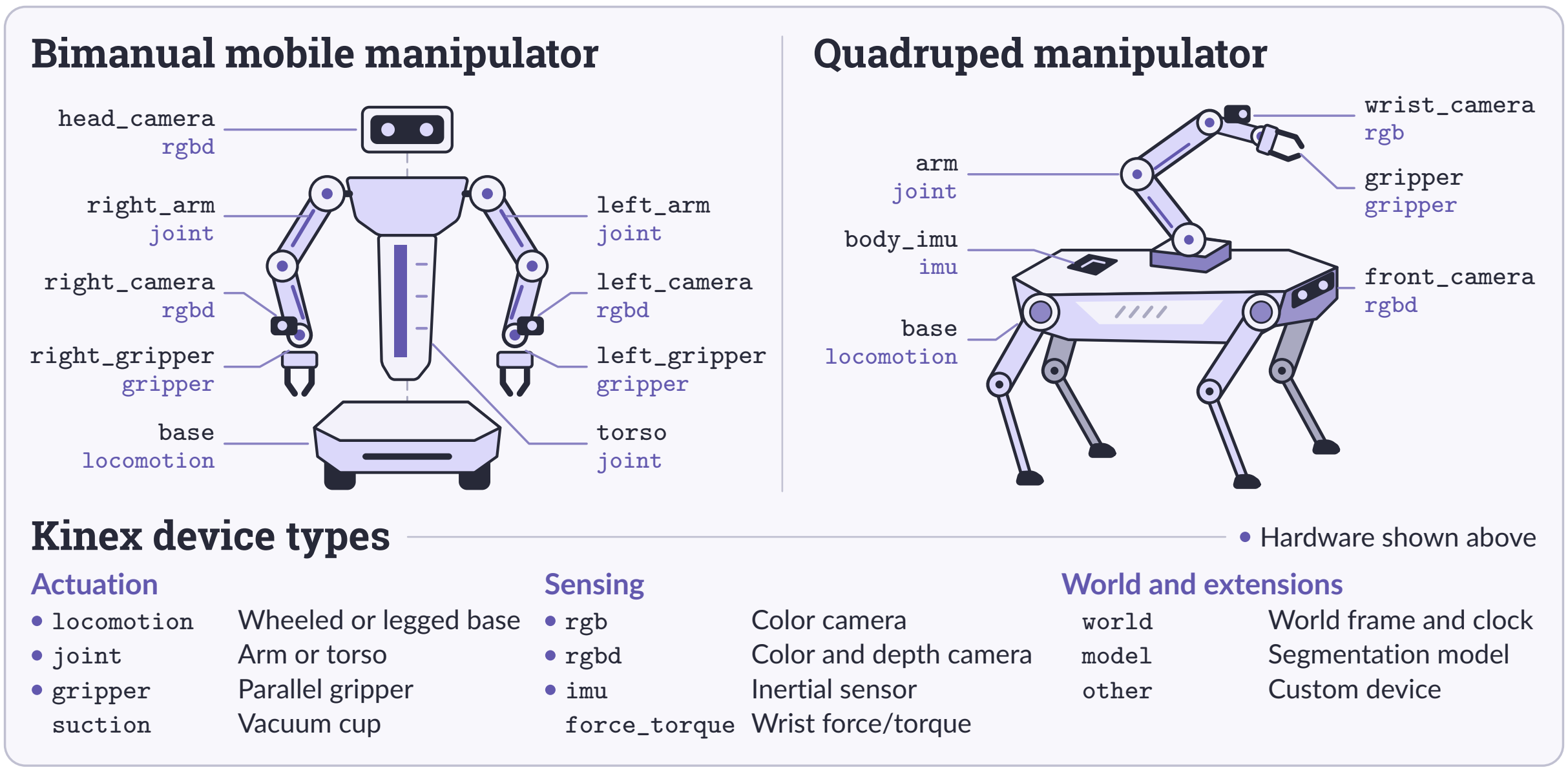

Grounded in ROS~2~\citep{macenski2022ros2}, the \emph{Device} layer departs from monolithic robot interfaces by decomposing a robotic system into named, independent devices, including bases, arms, grippers, and cameras (Figure~\ref{fig:device-decomposition}).
\kinex supports eleven device types, each specified by a schema-validated \code{profile.yaml} that combines shared attributes (e.g., extrinsics and access interfaces) with type-specific parameters such as joint kinematics or camera intrinsics.

This decomposition yields three structural advantages: (i)~\emph{unconstrained composition} across arbitrary subsets of actuators and sensors; (ii)~\emph{fault tolerance}, enabling the agent to adapt using the remaining devices if a component goes offline; and (iii)~\emph{morphological generality}, cleanly representing non-standard configurations such as a single arm paired with multiple external cameras or dual dexterous hands.

\begin{figure}[htbp]
\centering
\captionsetup{skip=4pt}
\begin{tikzpicture}[x=1bp, y=-1bp, line cap=round, line join=round,
  every node/.style={inner sep=0pt, outer sep=0pt, text=opInk},
  heading/.style={anchor=base west, font=\fontsize{11.7}{13}\kinexfigureheading},
  actor/.style={anchor=base, font=\fontfamily{lato-TLF}\bfseries\fontsize{8.5}{9}\selectfont},
  payload/.style={above=2bp, font=\fontfamily{lato-TLF}\mdseries\fontsize{7.4}{8}\selectfont},
  snippet/.style={anchor=base, font=\ttfamily\mdseries\fontsize{7.8}{8.8}\selectfont},
  lifeline/.style={draw=opLine, line width=.65bp},
  message/.style={line width=.85bp, -{Stealth[length=4bp,width=3.5bp]}},
  outbound/.style={message, draw=opViolet}, inbound/.style={message, draw=opInk},
  running/.style={fill=opLilac, draw=opViolet, line width=.65bp},
  pics/terminal/.style={code={
    \path[draw=opInk,fill=opInk,rounded corners=1.2bp] (-9,-7) rectangle (9,5);
    \draw[opLilac,line width=1bp] (-5,-4) -- (-2,-1) -- (-5,2) (0,2) -- (4,2);
    \path[fill=opLilac,draw=opInk,line width=.7bp]
      (-9,5) -- (9,5) -- (12,8) -- (-12,8) -- cycle;
  }},
  pics/chip/.style={code={
    \foreach \pin in {-4,0,4}{
      \draw[opInk,line width=.9bp] (\pin,-9) -- (\pin,-6) (\pin,6) -- (\pin,9)
        (-9,\pin) -- (-6,\pin) (6,\pin) -- (9,\pin);
    }
    \path[fill=opLilac,draw=opInk,line width=.8bp,rounded corners=1bp] (-6.5,-6.5) rectangle (6.5,6.5);
    \path[fill=opViolet,rounded corners=.5bp] (-3.5,-3.5) rectangle (3.5,3.5);
  }},
  pics/camera/.style={code={
    \path[fill=opInk] (-8,-5) -- (-6,-8) -- (-1,-8) -- (1,-5) -- cycle;
    \path[draw=opInk,fill=opLilac,line width=.8bp,rounded corners=1.4bp] (-11,-5) rectangle (11,7);
    \fill[opInk] (2,1) circle[radius=4.7bp];
    \fill[opLilac] (2,1) circle[radius=2.6bp];
    \fill[opViolet] (-7,-2) circle[radius=1bp];
  }},
  pics/arm/.style={code={
    \draw[opInk,line width=4bp] (-7,6) -- (-3,-5) -- (5,-1);
    \draw[opLilac,line width=2bp] (-7,6) -- (-3,-5) -- (5,-1);
    \foreach \joint in {(-7,6),(-3,-5),(5,-1)}{
      \filldraw[fill=opViolet,draw=opInk,line width=.6bp] \joint circle[radius=2bp];
    }
    \draw[opInk,line width=1.05bp] (6,-1) -- (9,-3) -- (11,-1) (6,0) -- (9,2) -- (11,0);
    \path[fill=opInk] (-11,7) -- (-4,7) -- (-2,9) -- (-13,9) -- cycle;
  }}
]
\definecolor{opInk}{HTML}{272938}
\definecolor{opViolet}{HTML}{6258AE}
\definecolor{opLilac}{HTML}{DBD8FA}
\definecolor{opSoft}{HTML}{F3F2FA}
\definecolor{opLine}{HTML}{A9A9C0}
\path[use as bounding box] (0,0) rectangle (453,141);
\path[fill=opSoft,rounded corners=2.5bp] (0,122) rectangle (453,141);
\foreach \divider in {149,304}{\draw[opLine,line width=.45bp] (\divider,1) -- (\divider,138);}

\newcommand{\opActors}[4]{%
  \pic at (23,29) {#1};
  \pic at (119,29) {#3};
  \node[actor] at (23,47) {#2};
  \node[actor] at (119,47) {#4};
}
\begin{scope}
  \node[heading] at (0,11) {Service};
  \opActors{terminal}{Client}{chip}{SAM3}
  \draw[lifeline] (23,51) -- (23,97) (119,51) -- (119,97);
  \path[running] (116.5,65) rectangle (121.5,97);
  \draw[outbound] (23,65) -- node[payload]{image + prompt} (116.5,65);
  \draw[inbound] (116.5,97) -- node[payload]{segmentation mask} (23,97);
  \node[snippet] at (74.5,134) {\textcolor{opViolet}{await} dev.service("detect")(**kw)};
\end{scope}
\begin{scope}[xshift=155bp]
  \node[heading] at (0,11) {Topic};
  \opActors{camera}{Camera}{terminal}{Subscriber}
  \draw[lifeline] (23,51) -- (23,99) (119,51) -- (119,99);
  \foreach \frame/\level in {1/65,2/82,3/99}{
    \draw[outbound] (23,\level) -- node[payload]{RGB frame \frame} (119,\level);
  }
  \foreach \level in {105,109,113}{\fill[opViolet] (71,\level) circle[radius=.8bp];}
  \node[snippet] at (71.5,134) {\textcolor{opViolet}{async for} frame \textcolor{opViolet}{in} frames:};
\end{scope}
\begin{scope}[xshift=310bp]
  \node[heading] at (0,11) {Action};
  \opActors{terminal}{Client}{arm}{Arm}
  \draw[lifeline] (23,51) -- (23,116) (119,51) -- (119,116);
  \path[running] (116.5,65) rectangle (121.5,116);
  \draw[outbound] (23,65) -- node[payload]{move goal} (116.5,65);
  \draw[inbound] (116.5,82) -- node[payload]{progress feedback} (23,82);
  \draw[outbound,dash pattern=on 2.4bp off 1.8bp] (23,99) -- node[payload]{cancel (optional)} (116.5,99);
  \draw[inbound] (116.5,116) -- node[payload]{final result} (23,116);
  \node[snippet,anchor=base west] at (4.5,129) {goal = arm.action("move")(**kw)};
  \node[snippet,anchor=base west] at (4.5,137.8) {result = \textcolor{opViolet}{await} goal};
\end{scope}
\end{tikzpicture}
\caption{\textbf{Message flow for three ROS~2 device operations.}
Time runs from top to bottom. Shaded bars mark the time a device spends processing a request or executing a goal.}
\label{fig:ros-operations}
\end{figure}
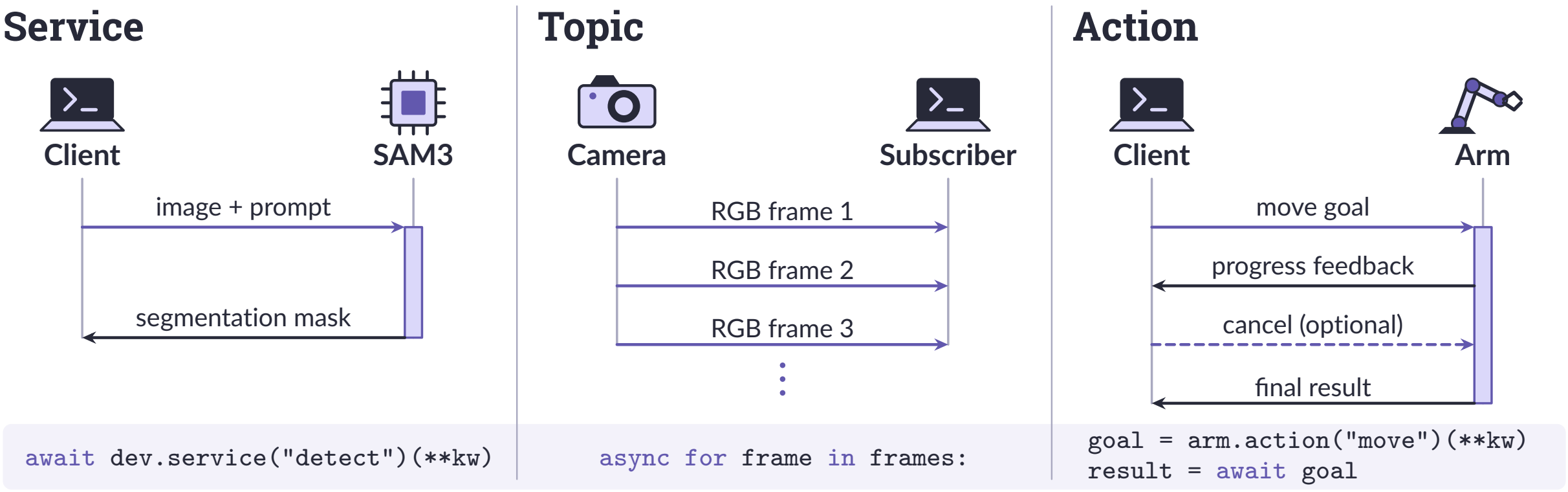

\paragraph{Device operations and distributed communication.}
All device operations map onto three ROS~2 primitives (Figure~\ref{fig:ros-operations}), where \code{service} handles blocking one-shot requests such as SAM3~\citep{carion2026sam3} segmentation or inverse kinematics, \code{topic} delivers continuous streams including camera feeds and joint states, and \code{action} manages long-running asynchronous goals with progress feedback, as in arm servoing.
Because these operations run over ROS~2's Data Distribution Service (DDS) middleware, devices can execute across separate processes, local machines, or cloud servers and exchange sensor and control traffic peer to peer without turning the agent host into a bottleneck.

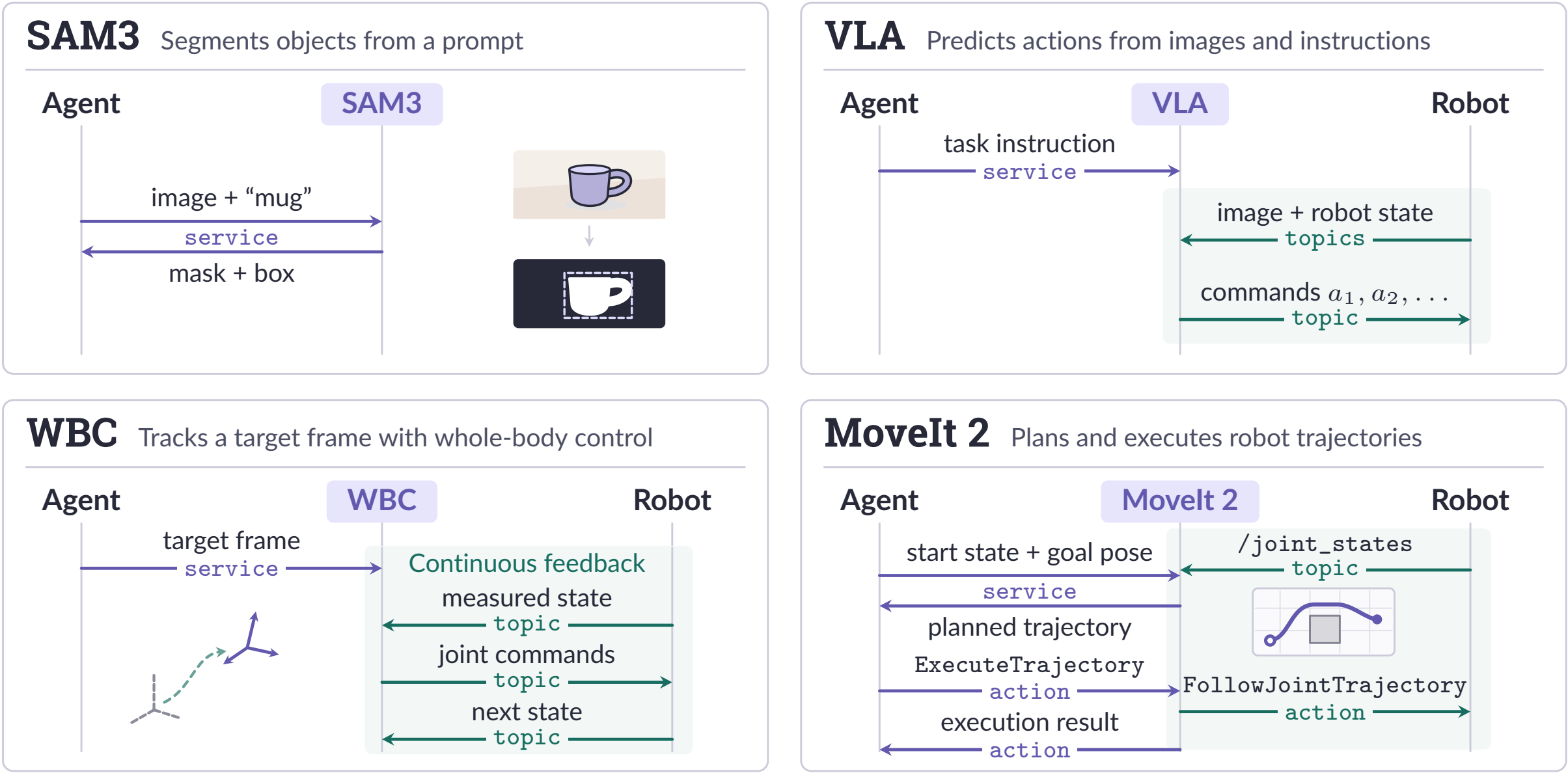
\begin{figure}[!t]
\centering
\captionsetup{skip=4pt}
\resizebox{\linewidth}{!}{
\begin{tikzpicture}[x=1bp,y=-1bp,line cap=round,line join=round,
  every node/.style={inner sep=0pt,outer sep=0pt,text=sdInk},
  sd heading/.style={anchor=base west,font=\fontsize{11.7}{13}\kinexfigureheading},
  sd actor/.style={anchor=base,font=\fontfamily{lato-TLF}\bfseries\fontsize{8.5}{9}\selectfont},
  sd text/.style={anchor=base,font=\fontfamily{lato-TLF}\mdseries\fontsize{7.4}{8}\selectfont},
  sd transport/.style={font=\ttfamily\mdseries\fontsize{7.4}{8.3}\selectfont,
    fill=white,inner xsep=2bp,text=sdViolet},
  sd life/.style={draw=sdRule,line width=.55bp},
  sd arrow/.style={line width=.9bp,-{Stealth[length=3.5bp,width=3.6bp]}},
  sd agent/.style={sd arrow,draw=sdViolet},
  sd peer/.style={sd arrow,draw=sdTeal},
  sd direct/.style={rounded corners=2bp,fill=sdTeal!5}]
\definecolor{sdInk}{HTML}{272938}
\definecolor{sdText}{HTML}{4C4E63}
\definecolor{sdRule}{HTML}{CDCBD9}
\definecolor{sdViolet}{HTML}{6258AE}
\definecolor{sdLilac}{HTML}{DBD8FA}
\definecolor{sdTeal}{HTML}{176D60}
\definecolor{sdOchre}{HTML}{A97748}
\path[use as bounding box] (0,0) rectangle (453,223);

\newcommand{\sdPanel}[2]{%
  \path[rounded corners=3bp,draw=sdRule,line width=.55bp] (.3,.3) rectangle (221.7,107.7);
  \node[sd heading] (sdtitle) at (7,13.8) {#1};
  \node[sd text,anchor=base west,text=sdText] at ([xshift=6bp]sdtitle.base east) {#2};
  \draw[sd life] (7,19.7) -- (215,19.7);
  \node[sd actor] at (23,32.2) {Agent};
  \node[sd actor,text=sdViolet,fill=sdLilac!66,rounded corners=2bp,
    inner xsep=6bp,inner ysep=2.4bp,text height=6.2bp,text depth=1.2bp] at (110,32.2) {#1};
  \draw[sd life] (23,36) -- (23,102) (110,36) -- (110,102);}
\newcommand{\sdRobot}[2][194]{%
  \node[sd actor] at (#1,32.2) {#2};
  \draw[sd life] (#1,36) -- (#1,102);}
\newcommand{\sdAgentMsg}[5]{%
  \draw[sd agent] (#1,#3) -- node[sd transport]{#4} (#2,#3);
  \node[sd text] at ({(#1+#2)/2},#3-5.5) {#5};}
\newcommand{\sdServicePair}[3]{%
  \draw[sd agent] (23,#1-4.4) -- (110,#1-4.4);
  \draw[sd agent] (110,#1+4.4) -- (23,#1+4.4);
  \node[sd transport] at (66.5,#1) {service};
  \node[sd text] at (66.5,#1-8.7) {#2};
  \node[sd text] at (66.5,#1+13) {#3};}
\newcommand{\sdPeerMsg}[5]{%
  \draw[sd peer] (#1,#3) -- node[sd transport,text=sdTeal,fill=sdTeal!5]{#4} (#2,#3);
  \node[sd text] at ({(#1+#2)/2},#3-5.5) {#5};}

\newcommand{\sdMug}[2]{%
  \draw[draw=#2,line width=2.8bp] (5,-2.7) .. controls (13,-5.2) and (13,2.1) .. (5.1,2.3);
  \draw[draw=#1,line width=1.45bp] (5,-2.7) .. controls (13,-5.2) and (13,2.1) .. (5.1,2.3);
  \path[draw=#2,fill=#1,line width=.65bp] (-5.8,-4.4) -- (6,-4.4) -- (5.3,3.4)
    .. controls (4.8,7) and (-4.3,7) .. (-5.1,3.4) -- cycle;}

\begin{scope}
  \sdPanel{SAM3}{Segments objects from a prompt}
  \sdServicePair{68}{image + \textquotedblleft mug\textquotedblright}{mask + box}
  \begin{scope}[shift={(170,53)}]
    \path[fill=sdOchre!12,rounded corners=1.5bp] (-22,-10) rectangle (22,10);
    \path[fill=sdOchre!21] (-22,1) -- (22,-2) -- (22,9.8) -- (-22,9.8) -- cycle;
    \fill[sdInk!14] (2,5.8) ellipse (9bp and 1.6bp);
    \sdMug{sdViolet!48}{sdInk}
    \path[draw=sdInk,fill=sdLilac,line width=.6bp] (.1,-4.4) ellipse (5.9bp and 1.3bp);
  \end{scope}
  \draw[sd life,-{Stealth[length=2.9bp,width=2.8bp]}] (170,65) -- (170,71);
  \begin{scope}[shift={(170,84.5)}]
    \path[fill=sdInk,rounded corners=1.5bp] (-22,-10) rectangle (22,10);
    \sdMug{white}{white}
    \draw[sdLilac,line width=.65bp,dash pattern=on 1.6bp off 1bp] (-7.2,-6) rectangle (12.3,7);
  \end{scope}
\end{scope}

\begin{scope}[shift={(231,0)}]
  \sdPanel{VLA}{Predicts actions from images and instructions}
  \sdRobot{Robot}
  \sdAgentMsg{23}{110}{49}{service}{task instruction}
  \path[sd direct] (105,54) rectangle (200,99);
  \draw[sd life] (110,54) -- (110,99) (194,54) -- (194,99);
  \sdPeerMsg{194}{110}{69}{topics}{image + robot state}
  \sdPeerMsg{110}{194}{92}{topic}{commands $a_1, a_2, \ldots$}
\end{scope}

\begin{scope}[shift={(0,115)}]
  \sdPanel{WBC}{Tracks a target frame with whole-body control}
  \sdRobot{Robot}
  \path[sd direct] (105,42.5) rectangle (200,102.8);
  \draw[sd life] (110,43) -- (110,102) (194,43) -- (194,102);
  \node[sd text,text=sdTeal] at (152,50) {Continuous feedback};
  \sdPeerMsg{194}{110}{65.5}{topic}{measured state}
  \sdPeerMsg{110}{194}{82}{topic}{joint commands}
  \sdPeerMsg{194}{110}{98.5}{topic}{next state}
  \sdAgentMsg{23}{110}{49}{service}{target frame}
  \begin{scope}[shift={(44,90)},draw=sdText!65,line width=.8bp,dash pattern=on 1.8bp off 1bp]
    \draw (0,0) -- (0,-10) (0,0) -- (-7,4) (0,0) -- (8,2.5);
  \end{scope}
  \draw[sdTeal!65,line width=.8bp,dash pattern=on 1.9bp off 1.7bp,
        -{Stealth[length=3bp,width=3.1bp]}] (47,87.8) .. controls (55,84) and (56,74) .. (65,73);
  \begin{scope}[shift={(71,72)},draw=sdViolet,line width=.92bp,-{Stealth[length=2.8bp,width=2.7bp]}]
    \draw (0,0) -- (2.5,-10.5);
    \draw (0,0) -- (-7,4.8);
    \draw (0,0) -- (9.2,2);
  \end{scope}
\end{scope}

\begin{scope}[shift={(231,115)}]
  \sdPanel{MoveIt 2}{Plans and executes robot trajectories}
  \sdRobot{Robot}
  \path[sd direct] (106,37.5) rectangle (200,101.5);
  \draw[sd life] (110,37.5) -- (110,101.5) (194,37.5) -- (194,101.5);
  \sdPeerMsg{194}{110}{49.5}{topic}{\texttt{/joint\_states}}
  \sdServicePair{55.5}{start state + goal pose}{planned trajectory}
  \begin{scope}[shift={(131,54.8)},scale=.72]
    \path[draw=sdRule,fill=sdViolet!3,rounded corners=1.5bp,line width=.55bp] (0,0) rectangle (57,27);
    \foreach \gx in {11,23,35,47} \draw[sdRule!60,line width=.35bp] (\gx,1) -- (\gx,26);
    \foreach \gy in {8,17} \draw[sdRule!60,line width=.35bp] (1,\gy) -- (56,\gy);
    \path[draw=sdText!70,fill=sdText!22,line width=.55bp] (23,11) rectangle (35,22);
    \draw[sdViolet,line width=1.2bp] (7,21) .. controls (15,20) and (15,6.5) .. (25,6.5)
      -- (34,6.5) .. controls (40,6.5) and (46,12.5) .. (50,12.5);
    \draw[fill=white,draw=sdViolet,line width=.95bp] (7,21) circle (1.8bp);
    \fill[sdViolet] (50,12.5) circle (2bp);
  \end{scope}
  \sdAgentMsg{23}{110}{84.5}{action}{\texttt{ExecuteTrajectory}}
  \sdPeerMsg{110}{194}{90.5}{action}{\texttt{FollowJointTrajectory}}
  \sdAgentMsg{110}{23}{101.5}{action}{execution result}
\end{scope}
\end{tikzpicture}}
\caption{\textbf{Distributed communication with software devices.}
Time runs from top to bottom in each panel. Purple arrows connect the agent to a device; green arrows show direct peer-to-peer ROS~2 communication between devices that can run on separate hosts.}
\label{fig:software-devices}
\end{figure}

\paragraph{Serving neural models and ROS~2 packages as devices.}
Beyond physical hardware, \kinex exposes neural models and software services as standalone ROS~2 devices (Figure~\ref{fig:software-devices}), accommodating their isolated dependencies, dedicated compute requirements, and substantial inference latency.
Perception models such as SAM3, vision-language-action (VLA) policies, world-action models (WAMs), and whole-body controllers all operate under this uniform abstraction, allowing the agent to invoke them while they exchange observations and commands directly with the robot.
Because \kinex adheres to standard ROS~2 message types, ecosystem packages including MoveIt~2~\citep{coleman2014moveit}, Nav2~\citep{macenski2020nav2}, and SLAM Toolbox~\citep{macenski2021slamtoolbox} also integrate natively as devices.

\subsection{The Execution Layer: Asynchronous Device Composition}
\label{sec:graph}

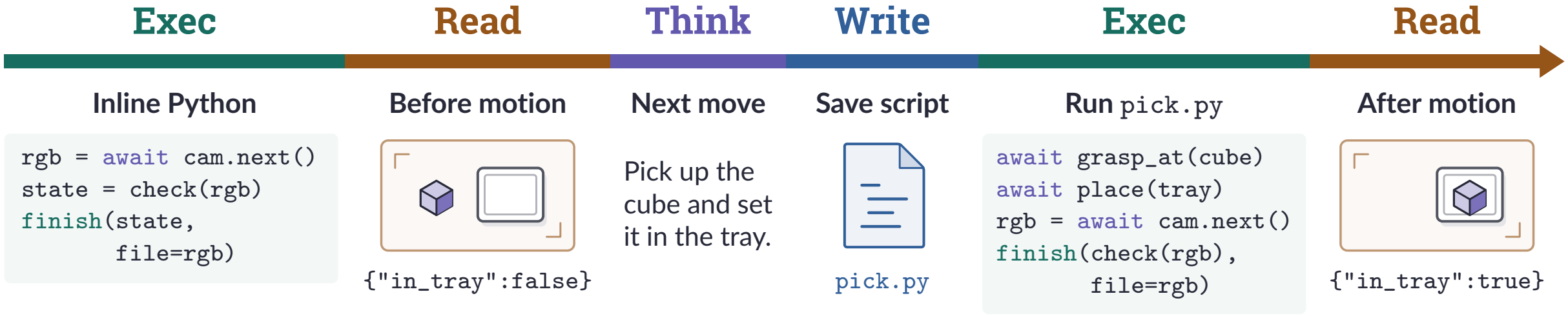
\begin{figure}[!htb]
\centering
\captionsetup{skip=4pt}
\begin{tikzpicture}[x=1bp,y=-1bp,line cap=round,line join=round,
  every node/.style={inner sep=0pt,outer sep=0pt,text=loopInk},
  stage/.style={anchor=base,font=\fontsize{10.8}{12}\kinexfigureheading},
  subject/.style={anchor=base,font=\fontfamily{lato-TLF}\bfseries\fontsize{8.1}{9}\selectfont},
  detail/.style={align=left,font=\fontfamily{lato-TLF}\mdseries\fontsize{7.8}{9.5}\selectfont},
  source/.style={anchor=base west,font=\ttfamily\mdseries\fontsize{7.4}{9.2}\selectfont},
  data/.style={anchor=base,font=\ttfamily\mdseries\fontsize{7.4}{9}\selectfont}
]
\definecolor{loopInk}{HTML}{272938}
\definecolor{loopExec}{HTML}{176D60}
\definecolor{loopRead}{HTML}{955418}
\definecolor{loopThink}{HTML}{6258AE}
\definecolor{loopWrite}{HTML}{315F99}
\path[use as bounding box] (0,0) rectangle (453,94);

\foreach \xstart/\xend/\event/\hue/\verbname in {
  0/99/probe/loopExec/Exec,
  99/176/before/loopRead/Read,
  176/227/plan/loopThink/Think,
  227/283/save/loopWrite/Write,
  283/379/run/loopExec/Exec,
  379/453/after/loopRead/Read}{
  \pgfmathsetmacro{\midpoint}{(\xstart+\xend)/2}
  \coordinate (\event) at (\midpoint,0);
  \node[stage,text=\hue] at (\midpoint,11) {\verbname};
  \path[fill=\hue] (\xstart,17) rectangle ({min(\xend,446)},21);
}
\fill[loopRead] (445.8,14.2) -- (453,19) -- (445.8,23.8) -- cycle;

\foreach \event/\titletext in {probe/Inline Python,before/Before motion,plan/Next move,
                               save/Save script,run/{Run \textnormal{\ttfamily pick.py}},after/After motion}{
  \node[subject] at ([yshift=-34bp]\event) {\titletext};
}

\newcommand{\loopAwait}{\textcolor{loopThink}{await}}
\newcommand{\loopFinish}{\textcolor{loopExec}{finish}}
\path[fill=loopExec!5,rounded corners=1.8bp] (0,40) rectangle (97,83.5);
\path[fill=loopExec!5,rounded corners=1.8bp] (284,40) rectangle (378,92.5);
\begin{scope}[source]
  \node at (5,49) {rgb = \loopAwait\ cam.next()};
  \node at (5,58.3) {state = check(rgb)};
  \node at (5,67.6) {\loopFinish(state,};
  \node at (5,76.9) {\hphantom{finish(}file=rgb)};
  \node at (288,49) {\loopAwait\ grasp\_at(cube)};
  \node at (288,58.3) {\loopAwait\ place(tray)};
  \node at (288,67.6) {rgb = \loopAwait\ cam.next()};
  \node at (288,76.9) {\loopFinish(check(rgb),};
  \node at (288,86.2) {\hphantom{finish(}file=rgb)};
\end{scope}

\newcommand{\loopObservation}[3]{%
  \begin{scope}[shift={(#1)},shift={(0,58)}]
    \path[fill=loopRead!4,draw=loopRead!60,line width=.65bp,rounded corners=2bp]
      (-28,-16) rectangle (28,16);
    \draw[loopRead!65,line width=.55bp] (-24,-8) -- (-24,-12) -- (-20,-12)
      (20,12) -- (24,12) -- (24,8);
    \path[fill=loopInk!12,rounded corners=1.6bp] (1,-6.5) rectangle (20,9);
    \path[fill=white,draw=loopInk!80,line width=.75bp,rounded corners=1.6bp]
      (0,-8) rectangle (19,7.5);
    \draw[loopInk!35,line width=.55bp,rounded corners=.8bp] (2,-6) rectangle (17,5.5);
    \begin{scope}[shift={(#2,0)}]
      \path[fill=loopThink!32,draw=loopInk,line width=.6bp]
        (-4.6,-1.6) -- (0,-4.3) -- (4.6,-1.6) -- (4.6,3) -- (0,5.7) -- (-4.6,3) -- cycle;
      \path[fill=loopThink!85] (0,1.1) -- (4.6,-1.6) -- (4.6,3) -- (0,5.7) -- cycle;
      \draw[loopInk,line width=.55bp] (-4.6,-1.6) -- (0,1.1) -- (4.6,-1.6) (0,1.1) -- (0,5.7);
    \end{scope}
    \node[data] at (0,27) {\char123"in\_tray":#3\char125};
  \end{scope}%
}
\loopObservation{before}{-12}{false}
\loopObservation{after}{9.5}{true}

\node[detail] at ([yshift=-61bp]plan) {Pick up the\\cube and set\\it in the tray.};

\begin{scope}[shift={(save)},shift={(0,58)}]
  \path[fill=loopWrite!8,draw=loopWrite,line width=.75bp,rounded corners=.7bp]
    (-11,-15) -- (5,-15) -- (12,-8) -- (12,15) -- (-11,15) -- cycle;
  \path[fill=loopWrite!23,draw=loopWrite,line width=.55bp] (5,-15) -- (5,-8) -- (12,-8) -- cycle;
  \draw[loopWrite,line width=.85bp] (-6,-3) -- (-1,-3) (-4,1) -- (7,1)
    (-4,5) -- (3,5) (-6,9) -- (5,9);
  \node[data,text=loopWrite] at (0,27) {pick.py};
\end{scope}
\end{tikzpicture}
\caption{\textbf{Agentic loop for placing a cube in a tray.}
The first \code{exec} call executes inline Python and returns a camera frame alongside a JSON summary. After inspecting these observations, the agent writes \code{pick.py}; the second \code{exec} call runs the saved script and returns an updated observation for verification.}
\label{fig:graph-workflow}
\end{figure}

The \emph{Execution} layer enables coding agents to compose device operations into asynchronous Python workflows through a single \code{exec} tool (Figure~\ref{fig:graph-workflow}).
Analogous to \code{bash} in conventional coding agents, \code{exec} runs inline code or saved scripts against an \code{rclpy}-backed \code{asyncio} interface that exposes ROS~2 topics, services, and actions as asynchronous primitives.
Because all operations share a non-blocking event loop, programs can natively overlap sensing with actuation, enforce timeouts and cancellation, and coordinate concurrent devices using constructs such as background tasks and \code{asyncio.gather}.
As shown in Example~\ref{lst:exec}, a single call can chain camera reads, transform lookups, segmentation, and parallel arm motions before returning a JSON summary alongside fresh observations via \code{finish}.
Note that \kinex does not require a single program to complete an entire task; instead, the agent chooses its own execution boundary and can execute a small motion before stopping to observe.

This program-based workflow offers two key advantages.
(i)~\emph{Concurrent multi-device composition.} Combining device decomposition with \code{asyncio} enables the agent to compose sensors and actuators in parallel, producing coordinated and efficient control workflows.
(ii)~\emph{Flexible execution boundaries.} Because \kinex imposes no fixed per-turn scope, the agent decides how much control logic to run and which observations to return, naturally spanning \emph{open-loop} multi-step scripts and tightly \emph{closed-loop} routines.

\paragraph{The persistent \kinex runtime.}
Beneath \code{exec}, \kinex maintains a persistent runtime that keeps devices active across turns, allowing each short-lived script to attach and detach cleanly without repeated startup overhead (Appendix~\ref{app:implementation}).
More importantly, this runtime tracks unified spatio-temporal relationships across all devices via a time-indexed 3D \code{tf2} transform tree~\citep{foote2013tf} anchored to a shared world time (Section~\ref{sec:world-time}).
By combining static mounts with live joint states, it enables any program to query the exact relative pose between frames at any timestamp, such as a camera's world pose when an image was captured (Example~\ref{lst:exec}).

\begin{kinexcode}[float=htbp, basicstyle=\ttfamily\footnotesize, aboveskip=0.35\baselineskip, belowskip=0.15\baselineskip, caption={\textbf{Concurrent multi-device execution in \kinex.}
An \code{exec} program reads a camera stream, queries \code{tf2} transforms, invokes \code{sam3} segmentation, coordinates two arms in parallel via \code{asyncio.gather}, and returns a JSON summary with a fresh frame through \code{finish}.}, label={lst:exec}]
import asyncio
from kinex import device, finish, lib
async def main():
    cam = device("head_cam").topic("rgb")
    rgb = await cam.next()
    T = await lib.frames.lookup_transform("world", "head_cam", rgb)
    seg = await device("sam3").service("detect")(image=rgb, prompt="cube")
    left = device("left_arm").action("move")(position=T.apply(seg.point))
    right = device("right_arm").action("move")(position=[0.4, -0.3, 0.5])
    await asyncio.gather(left, right)
    finish({"status": left.status}, file=[await cam.next()])
asyncio.run(main())
\end{kinexcode}

\subsection{The Skill Layer: Progressively Disclosed Procedural Guidance}
\label{sec:skills-integration}

Following modern coding-agent conventions, the \emph{Skill} layer stores reusable procedural experience as structured Markdown files (\code{SKILL.md}) under \code{.kinex/skills/}.
Rather than injecting all instructions upfront, \kinex loads skills via progressive disclosure, exposing only each skill's name and brief description until the agent retrieves the full guide on demand.
Through this lightweight format, operators can encode domain knowledge, safety rules, or site-specific procedures in plain text without modifying control code, while agents can document when and how to apply \emph{Execution}-layer libraries to preserve strategies discovered during self-improvement (Section~\ref{sec:selfimprove}).

\section{Real-Sim Alignment}
\label{sec:realsim}

Given the cost and safety risks of physical experimentation, embodied agents are largely developed and evaluated in simulation, making alignment between simulated and real-world execution critical for transfer.
Below, we present our multi-simulator ROS~2 suite (\kinexsim), agent-guided hardware onboarding, and a unified world time abstraction that allows identical programs to execute unchanged across both domains.

\subsection{\kinexsim: Managed Multi-Simulator ROS~2 Suite}
\label{sec:kinex-sim}

\kinexsim packages eight public robotics benchmarks, spanning 14 robot embodiments and 892 base tasks across MuJoCo~\citep{todorov2012mujoco}, SAPIEN~\citep{xiang2020sapien}, and Isaac-family engines~\citep{mittal2025isaaclab}, as native ROS~2 \kinex workspaces (Table~\ref{tab:simulators} in Appendix~\ref{app:kinex-sim}).
Each benchmark launches as standard \kinex devices with calibrated profiles inside an isolated Python/ROS~2 runtime and dedicated ROS domain, enabling reproducible parallel rollouts while keeping the original task evaluators unmodified for scoring.

\paragraph{Execution modes.}
Every simulator in \kinexsim supports two execution modes: \emph{real-time} mode, where physics advances continuously while the agent deliberates, and \emph{stepped} mode, where physics pauses during agent reasoning and advances only while waiting or executing actions.
This allows researchers to evaluate latency sensitivity under real-time execution while retaining deterministic, budget-controlled benchmarking in stepped mode.

\subsection{Real-World Setup and Onboarding}
\label{sec:onboarding}

Bringing a physical robot workspace online typically requires extensive manual driver setup, frame alignment, and sensor calibration.
\kinex streamlines this process into an agent-assisted workflow spanning onboarding and calibration (Appendix~\ref{app:onboarding}).
Guided by the \code{/onboarding} skill alongside typed device schemas and hardware templates (Figure~\ref{fig:device-decomposition}), the agent translates a workspace description, target tasks, and vendor URDFs or SDKs into validated device definitions, consulting online documentation whenever specifications are missing.
Once these devices are active, the agent follows the \code{/calibrate} skill to run built-in calibration routines via \code{exec} for camera intrinsics, hand-eye and mounting extrinsics, and tool-center offsets.
For each routine, it collects settled sensor readings, verifies estimation accuracy, and writes the resulting parameters into each device's \code{profile.yaml}.

\subsection{Unified World Time Abstraction}
\label{sec:world-time}

\begin{figure}[htbp]
\centering
\resizebox{\linewidth}{!}{
\begin{tikzpicture}[x=1bp,y=-1bp,line cap=round,line join=round,
  every node/.style={inner sep=0pt,outer sep=0pt,text=wtInk},
  wt heading/.style={anchor=base west,font=\fontsize{11.7}{13}\kinexfigureheading},
  wt name/.style={anchor=base west,font=\fontfamily{lato-TLF}\bfseries\fontsize{8.5}{9}\selectfont},
  wt note/.style={anchor=base west,font=\fontfamily{lato-TLF}\mdseries\fontsize{7.4}{8}\selectfont,text=wtText},
  wt code/.style={anchor=base west,font=\ttfamily\mdseries\fontsize{7.8}{8.8}\selectfont},
  wt arrow/.style={-{Stealth[length=3.1bp,width=3.1bp]}}]
\definecolor{wtInk}{HTML}{272938}
\definecolor{wtText}{HTML}{4C4E63}
\definecolor{wtMuted}{HTML}{87869B}
\definecolor{wtRule}{HTML}{D6D4E0}
\definecolor{wtViolet}{HTML}{6258AE}
\definecolor{wtTeal}{HTML}{176D60}
\path[use as bounding box] (0,0) rectangle (453,135);
\path[fill=wtViolet!5,rounded corners=4bp] (252,0) rectangle (453,104);
\node[wt heading] at (0,13) {Wall time};
\node[wt heading] at (261,13) {World time};
\node[wt note,anchor=base east,text=wtViolet] at (445,13) {via {\ttfamily\mdseries\fontsize{7.8}{8.8}\selectfont world} device};
\newcommand{\wtOrigin}[2]{\draw[draw=wtMuted,fill=white,line width=.9bp] (#1,#2) circle (1.8bp);}
\newcommand{\wtFrame}[2]{\path[draw=wtTeal,fill=white,line width=1.1bp]
  (#1,#2-2.7) -- (#1+2.7,#2) -- (#1,#2+2.7) -- (#1-2.7,#2) -- cycle;}
\newcommand{\wtDeadline}[2]{\fill[wtViolet] (#1,#2) circle (2.6bp);}
\foreach \x/\ticklabel in {86/0,135/100,184/200\,ms}{
  \node[wt note,anchor=base] at (\x,29) {\ticklabel};
  \draw[wtRule,line width=.55bp] (\x,33) -- (\x,98);
}
\foreach \row/\name/\duration/\capture in {
  45/Physical hardware/200/100,
  68/Real-time simulation/240/120,
  91/Stepped simulation/80/40}{
  \node[wt name] at (0,\row+2.8) {\name};
  \draw[wtText,line width=1.1bp] (86,\row) -- (86+.49*\duration,\row);
  \wtOrigin{86}{\row}
  \wtFrame{86+.49*\capture}{\row}
  \wtDeadline{86+.49*\duration}{\row}
  \node[wt note,text=wtViolet] at (91+.49*\duration,\row+2.5) {\duration\,ms};
  \draw[wtMuted,line width=.8bp,wt arrow] (239,\row) -- (248,\row);
}
\foreach \tick in {30,60,90,150,180,210}
  \draw[wtText,line width=.75bp] (86+.49*\tick,65.9) -- ++(0,4.2);
\foreach \tick in {10,20,30,50,60,70}
  \draw[wtText,line width=.75bp] (86+.49*\tick,88.9) -- ++(0,4.2);
\foreach \x/\ticklabel/\hue in {268/0/wtText,350/{+100\,ms}/wtTeal,432/{+200\,ms}/wtViolet}{
  \node[wt name,anchor=base,text=\hue] at (\x,29) {\ticklabel};
}
\draw[wtRule,line width=.65bp] (268,33) -- (268,98);
\draw[wtTeal!65,line width=.65bp,dash pattern=on 1.8bp off 1.8bp] (350,33) -- (350,109);
\draw[wtViolet,line width=.85bp] (432,33) -- (432,109);
\foreach \row in {45,68,91}{
  \draw[wtViolet!58,line width=1.05bp] (268,\row) -- (432,\row);
  \wtOrigin{268}{\row}
  \wtFrame{350}{\row}
  \wtDeadline{432}{\row}
}
\foreach \row in {68,91}{
  \foreach \tick in {25,50,75,125,150,175}
    \draw[wtViolet!72,line width=.65bp] (268+.82*\tick,\row-1.9) -- ++(0,3.8);
}
\node[wt name] at (0,122) {Agent program};
\path[fill=wtInk!5,rounded corners=2bp] (82,109) rectangle (183,128);
\node[wt code] at (87,121.5) {\textcolor{wtViolet}{await} world.wait(0.2)};
\draw[wtMuted,line width=.7bp,rounded corners=3bp,wt arrow]
  (185,118.5) -- (268,118.5) -- (268,98);
\begin{scope}[shift={(335,117)}]
  \path[draw=wtTeal,fill=wtTeal!4,rounded corners=1bp,line width=.8bp] (-8,-6) rectangle (8,6);
  \path[draw=wtTeal,fill=wtTeal!17,line width=.6bp] (-4,-1) -- (0,-3) -- (4,-1) -- (0,1) -- cycle;
  \draw[wtTeal,line width=.65bp] (-4,-1) -- (-4,2) -- (0,4) -- (4,2) -- (4,-1) (0,1) -- (0,4);
\end{scope}
\draw[wtTeal,line width=.7bp,wt arrow] (347,117) -- (355,117);
\begin{scope}[shift={(365,117)},draw=wtTeal,line width=.8bp,wt arrow]
  \draw (0,1) -- (0,-6);
  \draw (0,1) -- (6,3.3);
  \draw (0,1) -- (-4.8,5);
\end{scope}
\node[wt note,anchor=base,text=wtTeal] at (350,133) {Snapshot at image time};
\path[fill=wtViolet] (428.7,111.7) -- (435.8,116.1) -- (428.7,120.5) -- cycle;
\node[wt note,anchor=base,text=wtViolet] at (432,133) {Wait returns};
\end{tikzpicture}}
\captionsetup{skip=4pt}
\caption{\textbf{Wall time versus unified world time.}
The same \code{await world.wait(0.2)} spans varying wall-time durations across backends (left), whereas the \code{world} device aligns image timestamps (diamond) and wait returns (dot) onto one shared world clock (right).}
\label{fig:world-time}
\end{figure}
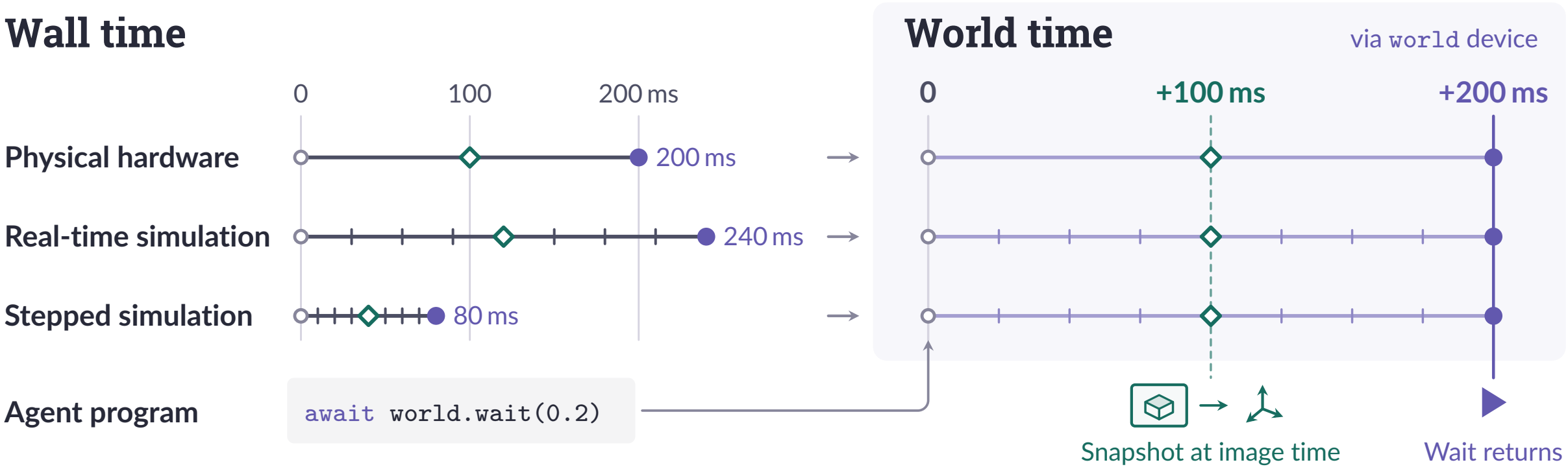

Aligning ROS~2 interfaces alone is insufficient for sim-to-real transfer because \emph{wall time} (the host's real-world clock) and \emph{world time} (the clock advancing with environment dynamics) do not always coincide.
On physical hardware, the two match because physical dynamics unfold continuously with wall time.
In simulation, however, they diverge across the two modes of Section~\ref{sec:kinex-sim} (Figure~\ref{fig:world-time}, left).
Under \emph{real-time} execution, physics or rendering load can cause world time to lag behind wall time; under \emph{stepped} execution, the simulator pauses during agent reasoning and fast-forwards physics on demand.
Programs relying on raw wall-time timers such as \code{asyncio.sleep} or host timestamps therefore fall out of sync when moved between simulation and hardware.

\kinex eliminates this mismatch by abstracting time behind a dedicated \code{world} device present in every workspace.
This device publishes the authoritative world clock and exposes a backend-agnostic timing interface (\code{world.now()}, \code{world.wait(dt)}, and \code{world.rate(hz)}), anchoring waits and sensor timestamps to shared world time across hardware and both simulation modes (Figure~\ref{fig:world-time}, right; Appendix~\ref{app:world-clock}).
Together with uniform device interfaces, this timing abstraction allows identical \code{asyncio} programs, libraries, and skills to transfer unchanged between simulation and physical hardware.

\section{Self-Improving Embodied Harness}
\label{sec:selfimprove}

Static harnesses cap agent performance at zero-shot reasoning over hand-engineered tools.
Because \kinex provides a composable infrastructure for expressing basic device operations, agents can practice tasks, learn from objective outcomes, and consolidate their experience back into the harness through two complementary paradigms: \emph{Code-as-Policy} and \emph{Code-as-Skill} (Appendix~\ref{app:self-improve}).

\subsection{Code-as-Policy}
\label{sec:code-as-policy}

\emph{Code-as-Policy} synthesizes a standalone \emph{task program} (\code{.kinex/programs/}) that solves a fixed task end to end \textbf{without} an agent in the loop.
Removing agent reasoning from deployment eliminates inference overhead, allowing the resulting Python \code{asyncio} script to execute rapidly.
Although it operates without an agent, the program still generalizes across variations of the same task, combining live perception, actuation, and closed-loop recovery to handle changes in object layout, shape, and lighting.

\begin{figure}[tbp]
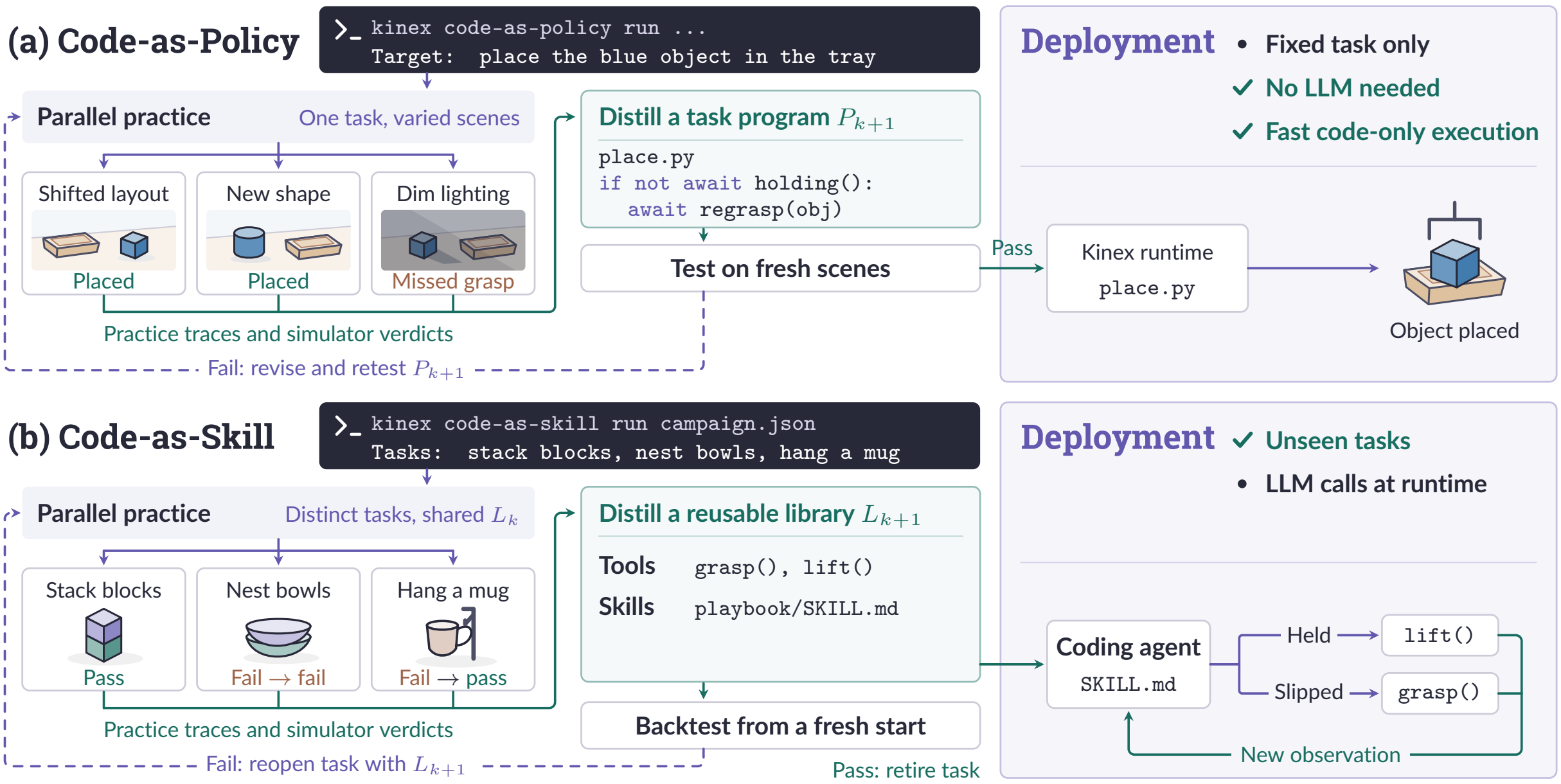

\centering
\captionsetup[subfigure]{hypcap=true}
\begin{subfigure}{\linewidth}
  \phantomsubcaption\label{fig:code-as-policy}%
  \resizebox{\linewidth}{!}{\begingroup
\input{figures/practice-layout.tikz}%
\begin{tikzpicture}[practice panel]
\definecolor{cpBlue}{HTML}{427CAF}
\definecolor{cpTray}{HTML}{D3AD7E}
\practicePanel{(a) Code-as-Policy}{One task, varied scenes}{Distill a task program $P_{k+1}$}
  {kinex code-as-policy run ...}{Target: place the blue object in the tray}{68}
\deploymentPoint{8}{dot}{prInk}{Fixed task only}
\deploymentPoint{23}{check}{prTeal}{No LLM needed}
\deploymentPoint{38}{check}{prTeal}{Fast code-only execution}
\foreach \x/\scene in {35/Shifted layout,95/New shape,155/Dim lighting}
  \node[anchor=base] at (\x,59) {\scene};
\newcommand{\cpTrayAt}[2]{%
  \begin{scope}[shift={(#1,#2)},line width=.65bp]
    \path[draw=prText,fill=cpTray!75] (-12,-3) -- (6,-5.3) -- (12,-1) -- (11,2.8) -- (-6.2,5.1) -- (-11.5,1) -- cycle;
    \path[draw=prText,fill=cpTray!27] (-12,-3) -- (6,-5.3) -- (12,-1) -- (-6,1.3) -- cycle;
    \path[draw=prClay!80,fill=cpTray!48,line width=.42bp]
      (-8.7,-2.7) -- (5.4,-4.4) -- (8.8,-1.6) -- (-5.2,.1) -- cycle;
    \draw[prText] (-6,1.3) -- (-6.2,5.1);
  \end{scope}}
\newcommand{\cpCubeAt}[2]{%
  \begin{scope}[shift={(#1,#2)},line width=.65bp]
    \path[draw=prInk,fill=cpBlue!42] (-5.6,-1.4) -- (-.5,-4.2) -- (5.7,-2.1) -- (.5,.8) -- cycle;
    \path[draw=prInk,fill=cpBlue!79] (-5.6,-1.4) -- (.5,.8) -- (.5,7.1) -- (-5.6,4.8) -- cycle;
    \path[draw=prInk,fill=cpBlue] (.5,.8) -- (5.7,-2.1) -- (5.7,4.2) -- (.5,7.1) -- cycle;
  \end{scope}}
\foreach \x in {35,95,155}{
  \begin{scope}[shift={(\x,62)},scale=.80]
    \clip[rounded corners=1.5bp] (-31,0) rectangle (31,26);
    \fill[cpBlue!6] (-31,0) rectangle (31,26);
    \path[fill=cpTray!16] (-31,12) -- (31,7) -- (31,26) -- (-31,26) -- cycle;
    \draw[prLine,line width=.45bp] (-31,12) -- (31,7);
    \ifnum\x=35
      \fill[prInk!10] (14,20.5) ellipse (8bp and 1.7bp);
      \cpTrayAt{-14}{15.2}\cpCubeAt{13}{13.7}
    \else
      \cpTrayAt{15}{16}
      \ifnum\x=95
        \fill[prInk!12] (-11.8,21) ellipse (8.7bp and 1.7bp);
        \path[draw=prInk,fill=cpBlue!85,line width=.65bp] (-19,9.8) -- (-19,17.8)
          .. controls (-19,21.4) and (-6.2,21.4) .. (-6.2,17.8) -- (-6.2,9.8) -- cycle;
        \path[draw=prInk,fill=cpBlue!43,line width=.65bp] (-12.6,9.8) ellipse (6.4bp and 2.4bp);
      \else
        \path[fill=prInk!32] (-18,18) -- (-8,16) -- (4,22.5) -- (-4,23.2) -- cycle;
        \cpCubeAt{-13}{13.7}
        \fill[prInk,opacity=.36] (-31,0) rectangle (31,26);
        \path[fill=prInk,opacity=.12] (-31,0) -- (-18,0) -- (27,26) -- (-31,26) -- cycle;
      \fi
    \fi
  \end{scope}
}

\foreach \x/\outcome/\hue in {35/Placed/prTeal,95/Placed/prTeal,155/Missed grasp/prClay}
  \node[anchor=base,text=\hue] at (\x,89) {\outcome};
\node[code] at (205,46) {place.py};
\node[code] at (205,55) {\textcolor{prViolet}{if not await} holding():};
\node[code] at (215,64) {\textcolor{prViolet}{await} regrasp(obj)};
\draw[record,tip] (241,68.5) -- (241,73);
\path[card] (199,74) rectangle (336,90);
\node[name,anchor=base] at (267.5,85) {Test on fresh scenes};
\practiceRetry{Fail: revise and retest $P_{k+1}$}{90}
\begin{scope}[shift={(0,\deploymentLane)}]
  \draw[record,tip] (336,0) -- (358,0);
  \node[anchor=base,text=prTeal] at (347,-4.5) {Pass};
  \path[card] (359,-15) rectangle (428,15);
  \node[anchor=base] at (393.5,-3) {Kinex runtime};
  \node[code,anchor=base] at (393.5,9) {place.py};
  \draw[practice,tip] (428,0) -- (473,0);
  \begin{scope}[shift={(499,5)},scale=1.45]
    \cpTrayAt{0}{0}\cpCubeAt{0}{-6}
    \draw[prText,line width=1.2bp] (0,-19) -- (0,-15)
      (-6,-10.5) -- (-6,-15) -- (6,-15) -- (6,-10.5);
  \end{scope}
  \node[anchor=base] at (499,24) {Object placed};
\end{scope}
\end{tikzpicture}%
\endgroup}
\end{subfigure}\par\vspace{5pt}
\begin{subfigure}{\linewidth}
  \phantomsubcaption\label{fig:code-as-skill}%
  \resizebox{\linewidth}{!}{\begingroup
\input{figures/practice-layout.tikz}%
\begin{tikzpicture}[practice panel]
\practicePanel{(b) Code-as-Skill}{Distinct tasks, shared $L_k$}{Distill a reusable library $L_{k+1}$}
  {kinex code-as-skill run campaign.json}{Tasks: stack blocks, nest bowls, hang a mug}{88}
\deploymentPoint{8}{check}{prTeal}{Unseen tasks}
\deploymentPoint{23}{dot}{prInk}{LLM calls at runtime}
\foreach \x/\task in {35/Stack blocks,95/Nest bowls,155/Hang a mug}
  \node[anchor=base] at (\x,59) {\task};
\newcommand{\csCube}[3]{%
  \begin{scope}[shift={(#1,#2)},draw=prInk,line width=.65bp]
    \path[draw,fill=#3!22] (-6,0) -- (0,-3.1) -- (6,0) -- (0,3.1) -- cycle;
    \path[draw,fill=#3!45] (-6,0) -- (0,3.1) -- (0,9.1) -- (-6,6) -- cycle;
    \path[draw,fill=#3!72] (0,3.1) -- (6,0) -- (6,6) -- (0,9.1) -- cycle;
  \end{scope}}
\fill[prInk!7] (35.5,80) ellipse (13bp and 2.4bp);
\csCube{35}{72}{prTeal}
\csCube{35}{66}{prViolet}
\begin{scope}[shift={(95,72)},draw=prInk,line width=.7bp]
  \fill[prInk!7] (1,7.8) ellipse (13bp and 2.1bp);
  \foreach \dy/\tint in {1.6/prTeal,-2.1/prViolet}{
    \begin{scope}[shift={(0,\dy)}]
      \path[draw,fill=\tint!38] (-11,-1) .. controls (-9,8) and (8,8) .. (11,-1) -- cycle;
      \path[draw,fill=\tint!15] (0,-1) ellipse (11bp and 2.5bp);
    \end{scope}
  }
\end{scope}
\begin{scope}[shift={(155,72)},line width=.8bp]
  \fill[prInk!7] (1,9) ellipse (14bp and 2.1bp);
  \draw[draw=prText,line width=1.5bp] (7,8) -- (7,-9) -- (3.5,-9);
  \path[draw=prInk,fill=prClay!32] (-9,-3.4) -- (-8.2,4.6)
    .. controls (-6,8) and (-0.8,7.5) .. (1,4.5) -- (1.6,-3.4) -- cycle;
  \path[draw=prInk,fill=prClay!10] (-3.7,-3.4) ellipse (5.3bp and 1.5bp);
  \draw[prInk] (1.6,-2.1) .. controls (8,-5.8) and (7.7,3.4) .. (1,3.5);
  \draw[prText,line width=1.4bp] (7,-7.1) -- (4.1,-3.8) -- (4.1,-5.1);
\end{scope}

\node[anchor=base,text=prTeal] at (35,89) {Pass};
\node[anchor=base,text=prClay] at (95,89) {Fail $\to$ fail};
\node[anchor=base] at (155,89) {\textcolor{prClay}{Fail} $\to$ \textcolor{prTeal}{pass}};
\node[name] at (205,51) {Tools};
\node[code] at (238,51) {grasp(), lift()};
\node[name] at (205,65) {Skills};
\node[code] at (238,65) {playbook/SKILL.md};
\draw[record,tip] (241,88.5) -- (241,94);
\path[card] (199,95) rectangle (336,111);
\node[name,anchor=base] at (267.5,106) {Backtest from a fresh start};
\practiceRetry{Fail: reopen task with $L_{k+1}$}{111}
\node[anchor=base east,text=prTeal] at (336,121) {Pass: retire task};

\begin{scope}[shift={(0,\deploymentLane)}]
  \draw[record,tip] (336,0) -- (358,0);
  \path[card] (359,-15) rectangle (415,15);
  \node[name,anchor=base] at (387,-3) {Coding agent};
  \node[code,anchor=base] at (387,9) {SKILL.md};
  \draw[practice] (415,0) -- (425,0);
  \foreach \y/\state/\call in {-10/Held/lift(),10/Slipped/grasp()}{
    \draw[practice,tip,rounded corners=1bp] (425,0) -- (425,\y) -- (473,\y);
    \node[anchor=center,fill=prViolet!6,inner xsep=2bp] at (449,\y) {\state};
    \path[card] (474,\y-7) rectangle (514,\y+7);
    \node[code,anchor=center] at (494,\y) {\call};
  }
  \draw[record,rounded corners=2bp] (514,-10) -- (522,-10) -- (522,10);
  \draw[record] (514,10) -- (522,10);
  \draw[record,rounded corners=2bp,tip] (522,10) -- (522,31) -- (387,31) -- (387,16);
  \node[anchor=center,fill=prViolet!6,inner xsep=3bp,text=prTeal] at (453,31) {New observation};
\end{scope}
\end{tikzpicture}%
\endgroup}
\end{subfigure}
\captionsetup{skip=4pt}
\caption{\textbf{Practice and deployment in Code-as-Policy and Code-as-Skill.}
(a) Practice across scenes produces a program for one task. At deployment, the program itself checks the grasp and retries when needed, with no agent calls.
(b) Practice across tasks produces tools and a playbook. At deployment, the agent uses each new observation to choose its next tool call.}
\label{fig:practice-deployment}
\end{figure}

Figure~\ref{fig:code-as-policy} illustrates one round of this iterative synthesis process.
Starting from the current candidate program $P_k$, the \emph{orchestrator} dispatches a wave of parallel practice agents inside isolated containers to attempt the same task across diverse randomized scenes.
Each trial produces an execution trace, visual observations, and an independent pass/fail verdict.
Once the wave finishes, a separate \emph{distillation agent} compares these traces and verdicts across scenes to diagnose edge-case failures and distill an updated task program $P_{k+1}$, such as adding a grasp check and regrasp retry for dim-lighting failures.
The revised program $P_{k+1}$ then returns to the orchestrator for evaluation on fresh scenes in the next wave.
Once it succeeds reliably across scene variations, the distilled program is deployed directly on the task to run end to end without agent involvement.

\subsection{Code-as-Skill}
\label{sec:code-as-skill}

In contrast, \emph{Code-as-Skill} builds a reusable \emph{tool library} (\code{.kinex/lib/}) and \emph{skill library} (\code{.kinex/skills/}) designed to operate \textbf{with} an agent in the loop.
The tool library packages Python \code{asyncio} utilities composed from basic device operations, while the skill library captures general-purpose procedural guidance for the robot and domain rather than per-task recipes.
Because both libraries remain \textbf{task-agnostic} and reusable across the environment, the deployed agent can load relevant skills, reason over live observations, and compose learned tools to tackle diverse and unseen tasks on the same embodiment.

Figure~\ref{fig:code-as-skill} illustrates one round of this iterative evolution process.
Starting from the current library $L_k$ (initially empty $L_0$), the \emph{orchestrator} dispatches a wave of parallel practice agents inside isolated containers to attempt distinct tasks across a training suite, such as stacking blocks, nesting bowls, and hanging a mug.
Each trial uses $L_k$ and produces an execution trace, visual observations, and an independent pass/fail verdict.
Once the wave finishes, a separate \emph{distillation agent} compares these traces and verdicts across tasks to diagnose recurring failures, extract reusable manipulation patterns, and produce an updated library $L_{k+1}$ of Python functions and Markdown skills.
With backtesting enabled, a worker retries each task that succeeded in practice using the published $L_{k+1}$, allowing one episode from a new starting state. The orchestrator reopens a task if this backtest fails and retires it from practice if it passes.
At deployment, a coding agent pairs the distilled library with online reasoning, loading relevant skills and choosing which learned tools to call as observations unfold.

\FloatBarrier

\section{Experiments}
\label{sec:experiments}

We evaluate \kinex along four axes: (i)~zero-shot control on manipulation benchmarks (Section~\ref{sec:exp-interactive}), (ii)~autonomous self-improvement via \emph{Code-as-Skill} across multi-wave practice (Section~\ref{sec:exp-selfimprove}), (iii)~test-time compute scaling and efficiency (Section~\ref{sec:exp-analysis}), and (iv)~real-world onboarding, interactive deployment, and sim-to-real transfer (Section~\ref{sec:exp-realworld}).
Appendix~\ref{app:step-limit} examines episodes that reached the control-step limit.

\subsection{Zero-Shot Control}
\label{sec:exp-interactive}

\paragraph{Benchmark and protocol.}
We evaluate on RoboDojo~\citep{chen2026robodojo} across all 42 bimanual Dual ARX~X5 tasks in Isaac~Sim, totaling 84 episodes per configuration (two layouts per task, seed~0).
All RUA harnesses run under stepped execution with native instructions, scoring rubrics, and step limits, without privileged state or verifier feedback, and are scored by the official evaluator.
We report mean per-episode API cost (USD) and Success Rate (SR, \%) overall and across five axes (Generalization, Memory, Precision, Long-Horizon, and Instruction Following).

\paragraph{Baselines.}
We compare \kinex against two baseline families on RoboDojo.
First, we include four end-to-end VLA and WAM policies from the official leaderboard~\citep{chen2026robodojo}, namely $\pi_{0.5}$~\citep{black2025pi05}, Xiaomi-Robotics-1~\citep{guo2026xiaomirobotics1}, VPP2~\citep{guo2026vpp2}, and WALL-OSS-1.0-lite~\citep{zhai2025walloss}.
Second, we evaluate four interactive RUA harnesses on the same layouts with GPT-6.2~Astra at \code{medium} and \code{xhigh} effort.
OpenRUA~\citep{chu2026openrua} controls robots through ROS~2 shell and motion tools, while \code{uni-robot-agent}~\citep{yuan2026openrua} exposes step-capped motion and observation tools.
ORA~\citep{yang2026ora} pairs Python code mode with curated motion and perception tools, and Robo-Harness~K1~\citep{li2026roboharness} combines single-step motion tools with 3D perception and tracking (evaluated at \code{medium} effort).
To match RoboDojo's default setup, OpenRUA (with depth disabled) and \code{uni-robot-agent} use RGB-only inputs, whereas ORA and Robo-Harness~K1 retain their native RGB-D protocols with external vision tools, namely SAM3~\citep{carion2026sam3} and Contact-GraspNet~\citep{sundermeyer2021contact} for ORA, and TAPNext++~\citep{jung2026tapnextpp} for K1.

\begin{table}[!t]
\centering
\caption{\textbf{Zero-shot control on RoboDojo.}
Average API cost per episode (USD) and overall / per-axis Success Rate (SR, \%) over 84 episodes (42 tasks $\times$ 2 layouts). Best results within each reasoning effort level are in \textbf{bold}.}
\label{tab:exp-robodojo}
\scriptsize
\setlength{\tabcolsep}{6pt}
\begin{tabularx}{\linewidth}{>{\raggedright\arraybackslash}X *{7}{c}}
\toprule
& & & \multicolumn{5}{c}{\textbf{Per-Axis SR (\%)$\uparrow$}} \\
\cmidrule(lr){4-8}
\textbf{Method / Harness} & \textbf{Cost (\$)$\downarrow$} & \textbf{SR (\%)$\uparrow$} & \textbf{Gen.} & \textbf{Mem.} & \textbf{Prec.} & \textbf{Long-H.} & \textbf{Instr.} \\
\midrule
\multicolumn{8}{l}{\emph{End-to-end generalist policies}\textsuperscript{*}} \\
$\pi_{0.5}$ & -- & 6.93 & 8.17 & 4.67 & 5.50 & 14.67 & 1.67 \\
Xiaomi-Robotics-1 & -- & 13.93 & 17.00 & 6.56 & 18.83 & 23.67 & 3.58 \\
VPP2 & -- & 32.26 & 29.50 & 55.56 & 35.17 & 37.00 & 4.08 \\
WALL-OSS-1.0-lite & -- & 34.97 & 37.94 & 56.00 & 29.08 & 32.25 & 19.58 \\
\midrule
\multicolumn{8}{l}{\emph{Interactive RUA harnesses (GPT-6.2~Astra, \code{medium} reasoning effort)}} \\
OpenRUA & 1.59 & 52.38 & 33.33 & 66.67 & 62.50 & 50.00 & 62.50 \\
ORA\textsuperscript{$\dagger$} & 1.17 & 44.05 & 41.67 & 83.33 & 31.25 & 25.00 & 50.00 \\
Robo-Harness~K1\textsuperscript{$\dagger$} & 7.06 & 42.86 & 37.50 & 83.33 & 12.50 & 31.25 & 62.50 \\
\code{uni-robot-agent} & 5.08 & \textbf{71.43} & 45.83 & \textbf{91.67} & \textbf{81.25} & \textbf{81.25} & \textbf{75.00} \\
\oursrow \kinex (Basic) & \textbf{0.96} & 47.62 & 37.50 & 58.33 & 43.75 & 37.50 & 68.75 \\
\oursrow \kinex (Code-as-Skill) & 1.24 & 70.24 & \textbf{75.00} & \textbf{91.67} & 56.25 & 62.50 & 68.75 \\
\midrule
\multicolumn{8}{l}{\emph{Interactive RUA harnesses (GPT-6.2~Astra, \code{xhigh} reasoning effort)}} \\
OpenRUA & 2.72 & 75.00 & 58.33 & \textbf{100.00} & 75.00 & 68.75 & \textbf{87.50} \\
ORA\textsuperscript{$\dagger$} & 2.15 & 53.57 & 54.17 & 91.67 & 37.50 & 25.00 & 68.75 \\
\code{uni-robot-agent} & 5.31 & 73.81 & 62.50 & 83.33 & 75.00 & \textbf{87.50} & 68.75 \\
\oursrow \kinex (Basic) & \textbf{1.11} & 77.38 & \textbf{79.17} & 91.67 & \textbf{87.50} & 56.25 & 75.00 \\
\oursrow \kinex (Code-as-Skill) & 1.55 & \textbf{79.76} & \textbf{79.17} & 91.67 & 81.25 & 75.00 & 75.00 \\
\bottomrule
\end{tabularx}
\par\vspace{3pt}
\raggedright\scriptsize
\textsuperscript{*}Success rates taken from the official RoboDojo-Sim leaderboard~\citep{chen2026robodojo}.\\
\textsuperscript{$\dagger$}Uses additional RGB-D depth and/or external perception models (SAM3, Contact-GraspNet, or TAPNext++); Robo-Harness~K1 is evaluated only at \code{medium} effort.
\end{table}

\paragraph{Device and tool setup.}
Matching RoboDojo's default sensors, both \kinex configurations receive RGB-only camera streams without depth or external perception models, leaving visual grounding and control entirely to the coding agent.
We evaluate two workspace configurations over the same minimal device layer:
\begin{itemize}
  \item \textbf{Basic.} Exposes only raw ROS~2 topics for open-loop arm and gripper joint targets alongside RGB streams with an empty workspace library, requiring the agent to compose low-level control and closed-loop visual verification from scratch inside \code{exec} (Appendix~\ref{app:robodojo-tool-comparison}).
  \item \textbf{Code-as-Skill.} Keeps the identical \emph{Basic} RGB-only device interface and adds a reusable workspace evolved autonomously via \emph{Code-as-Skill} (Section~\ref{sec:code-as-skill}) across RoboDojo tasks, comprising 16 Python modules for multi-view RGB geometry, dual-arm kinematics, and staged execution together with seven procedural Markdown skills (including a tabletop playbook, visual registration, and precision fitting).
\end{itemize}

\paragraph{Results.}
Table~\ref{tab:exp-robodojo} shows that interactive RUA harnesses outperform end-to-end policies by a wide margin, more than doubling the strongest VLA/WAM baseline from RGB observations alone.
At \code{medium} effort, minimal \kinex (\emph{Basic}) trails RGB baselines equipped with hand-designed motion tools such as \code{uni-robot-agent} and OpenRUA, since moderate reasoning benefits from ready-made abstractions.
Meanwhile, harnesses built around complex perception and motion tool suites, such as ORA and Robo-Harness~K1, still lag behind even with depth and external vision models.
At \code{xhigh} effort, however, \kinex (\emph{Basic}) climbs to 77.38\% SR (87.50\% on \emph{Precision} and 79.17\% on \emph{Generalization}), surpassing every hand-designed baseline while cutting API cost by more than 2.4$\times$ versus OpenRUA (\$1.11 vs.\ \$2.72) and nearly 5$\times$ versus \code{uni-robot-agent} (\$1.11 vs.\ \$5.31).
Across both budgets, composing multi-step control inside \code{exec} gives \emph{Basic} the lowest API cost and confirms that stronger reasoning scales best over clean primitives without wrapper ceilings.
Building on the same minimal interface, \kinex (\emph{Code-as-Skill}) closes the low-effort gap to 70.24\% at \code{medium}---nearly matching \code{uni-robot-agent} (71.43\%) at over 4$\times$ lower cost (\$1.24 vs.\ \$5.08) while beating all other baselines by over 17\,pp---and achieves an overall best 79.76\% at \code{xhigh} (lifting \emph{Long-Horizon} by +18.75\,pp over \emph{Basic}) at low cost (\$1.55).
Together, these gains demonstrate that a minimal composable runtime provides the right foundation and that autonomous self-improvement consistently matches or outperforms hand-crafted tool suites at a fraction of the cost.

\subsection{Self-Improvement via Code-as-Skill}
\label{sec:exp-selfimprove}

\begin{figure}[htbp]
\centering
\resizebox{\linewidth}{!}{
\begin{tikzpicture}[x=1bp,y=1bp,line join=round,line cap=round,
  every node/.style={inner sep=0pt,outer sep=0pt,text=evInk},
  ev text/.style={font=\fontfamily{lato-TLF}\mdseries\fontsize{7.4}{8.2}\selectfont},
  ev tick/.style={ev text,text=evText},
  ev grid/.style={draw=evGrid,line width=.4bp},
  ev axis/.style={draw=evAxis,line width=.55bp},
  ev line/.style={line width=1.45bp}]
\definecolor{evInk}{HTML}{272938}
\definecolor{evText}{HTML}{4C4E63}
\definecolor{evGrid}{HTML}{DDDDE8}
\definecolor{evAxis}{HTML}{9B9CB1}
\definecolor{evViolet}{HTML}{6258AE}
\definecolor{evTeal}{HTML}{217268}
\definecolor{evMint}{HTML}{B8DCD3}
\path[use as bounding box] (0,12) rectangle (453,114);

\def\evData{0/41/0/0,1/50/1007/318,2/60/1392/419,3/75/1483/405,4/76/1642/482,%
             6/72/1751/579,8/81/1780/599,10/82/1786/601}
\def\evCalls{0/59.36/0.00,1/51.84/88.38,2/46.91/82.37,3/41.41/72.84,%
              4/40.26/75.41,6/39.18/76.56,8/42.28/81.57,10/41.34/78.05}
\newcommand{\evAxes}[3]{%
  \foreach \val/\ticktext in {#3}{
    \draw[ev grid] (#1,{25+74*(\val/#2)}) -- ++(120,0);
    \node[ev tick,anchor=east] at ({#1-4},{25+74*(\val/#2)}) {\ticktext};}
  \draw[ev axis] (#1,25) -- ++(120,0);
  \foreach \version in {0,1,2,3,4,6,8,10}{
    \draw[ev axis] ({#1+12*\version},25) -- ++(0,-2.5);
    \node[ev tick,anchor=north] at ({#1+12*\version},20) {$L_{\version}$};}}

\node[ev text,anchor=base] at (82,106) {(a) Overall success rate};
\node[ev text,anchor=base] at (235,106) {(b) Library complexity};
\node[ev text,anchor=base] at (386,106) {(c) Turns and calls per episode};

\evAxes{22}{100}{0/0\%,25/25\%,50/50\%,75/75\%,100/100\%}
\evAxes{175}{2500}{0/0,500/500,1000/1k,1500/1.5k,2000/2k,2500/2.5k}
\evAxes{326}{100}{0/0,25/25,50/50,75/75,100/100}

\foreach \v/\sr/\loc/\skills in \evData {
  \coordinate (success\v) at ({22+12*\v},{25+.74*\sr});
  \ifnum\v>0
    \fill[evViolet] ({175+12*\v-3.7},25)
      rectangle ({175+12*\v+3.7},{25+.0296*\loc});
    \fill[evMint] ({175+12*\v-3.7},{25+.0296*\loc})
      rectangle ({175+12*\v+3.7},{25+.0296*(\loc+\skills)});
    \draw[evTeal,line width=.65bp] ({175+12*\v-3.7},{25+.0296*(\loc+\skills)})
      -- ++(7.4,0);
  \fi}
\draw[ev line,evViolet] (success0) -- (success1) -- (success2) -- (success3) -- (success4)
  -- (success6) -- (success8) -- (success10);
\foreach \v in {0,1,2,3,4,6,8,10}{\fill[evViolet] (success\v) circle[radius=1.65bp];}
\node[ev text,text=evViolet,anchor=north west] at ([yshift=-3.5bp]success0) {41\%};
\node[ev text,text=evViolet,anchor=south east] at ([yshift=4bp]success10) {82\%};

\begin{scope}[shift={(178,94)}]
  \fill[white] (-1,-12.5) rectangle (40,4);
  \fill[evMint] (0,-2.5) rectangle (7,2.5);
  \draw[evTeal,line width=.65bp] (0,2.5) -- (7,2.5);
  \node[ev text,anchor=west] at (10,0) {Skill lines};
  \fill[evViolet] (0,-11.5) rectangle (7,-6.5);
  \node[ev text,anchor=west] at (10,-9) {Tool LOC};
\end{scope}

\tikzset{logged/.style={evTeal,ev line,dash pattern=on 2.6bp off 1.5bp}}
\newcommand{\evDiamond}[1]{\draw[evTeal,fill=white,line width=.9bp]
  (#1) ++(0,2bp) -- ++(2bp,-2bp) -- ++(-2bp,-2bp) -- ++(-2bp,2bp) -- cycle;}
\begin{scope}[shift={(370,42)}]
  \fill[white] (-2,-13) rectangle (75,4);
  \draw[logged] (0,0) -- (11,0);
  \coordinate (legendlib) at (5.5,0);
  \evDiamond{legendlib}
  \node[ev text,anchor=west] at (14,0) {Logged library calls};
  \draw[evInk,ev line] (0,-9) -- (11,-9);
  \fill[evInk] (5.5,-9) circle[radius=1.55bp];
  \node[ev text,anchor=west] at (14,-9) {Agent turns};
\end{scope}

\foreach \v/\turns/\lib in \evCalls {
  \coordinate (agent\v) at ({326+12*\v},{25+.74*\turns});
  \coordinate (lib\v) at ({326+12*\v},{25+.74*\lib});}
\foreach \metric/\style in {agent/evInk,lib/logged}{
  \draw[ev line,\style] (\metric0) -- (\metric1) -- (\metric2) -- (\metric3)
    -- (\metric4) -- (\metric6) -- (\metric8) -- (\metric10);}
\foreach \v/\turns/\lib in \evCalls {
  \fill[evInk] (agent\v) circle[radius=1.65bp];
  \evDiamond{lib\v}}
\end{tikzpicture}}
\captionsetup{skip=4pt}
\caption{\textbf{Code-as-Skill evolution on RoboCasa.} Each checkpoint evaluates GPT-6.2~Astra at \code{xhigh} effort on the same 50 tasks and two seeds (100 episodes).
\textbf{(a)}~Overall success rate.
\textbf{(b)}~Lines of Python tool code and Markdown skill text, stacked by version.
\textbf{(c)}~Mean agent turns and logged library calls per episode, including failed episodes.}
\label{fig:exp-evolve}
\end{figure}
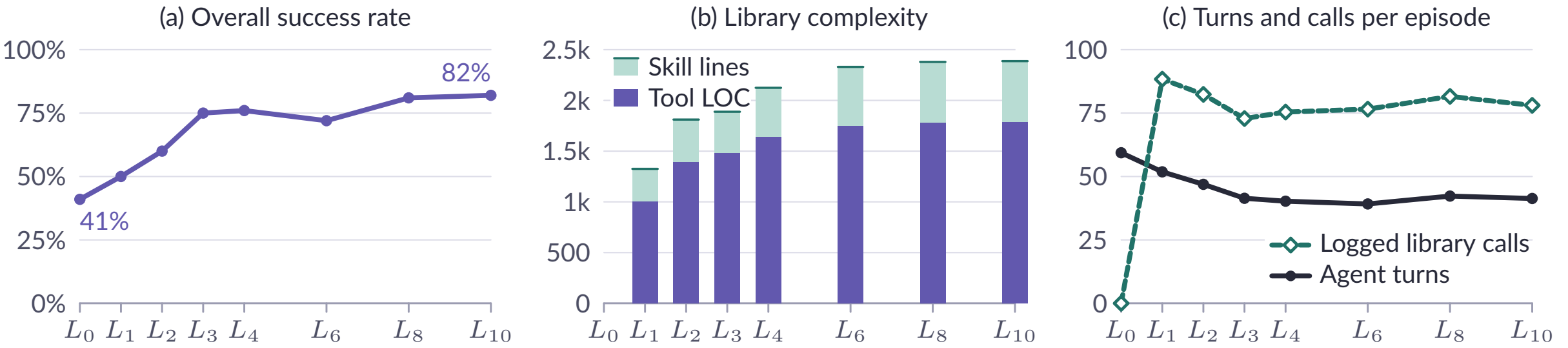

\paragraph{Setup.}
We evaluate \emph{Code-as-Skill} (Section~\ref{sec:code-as-skill}) on RoboCasa~\citep{nasiriany2024robocasa} through \kinexsim on the PandaOmron mobile manipulator, strictly following the official leaderboard protocol.
We choose RoboCasa because it defines 365 interconnected tasks within a shared kitchen domain, where reusable skills learned on one task naturally transfer across related tasks (Appendix~\ref{app:robocasa-structure}).
Evolution starts from the minimal \emph{Basic} setup ($L_0$), exposing raw ROS~2 joint, gripper, base, and \mbox{RGB-D} interfaces with an empty library.
\kinex runs ten practice-and-distillation waves with Claude~Opus~5.5 on the \code{pretrain} split over a disjoint seed set to evolve a \textbf{single shared library} of general-purpose Python tools and \textbf{task-agnostic} Markdown skills, rather than per-task recipes.
Each frozen library ($L_0$ through $L_{10}$) is then evaluated zero-shot across all 50 tasks on the \code{target} split over unseen seeds (seeds~20--21, 100 episodes per version), testing novel scenes, objects, and layouts.
All checkpoint evaluations in Figure~\ref{fig:exp-evolve} run GPT-6.2~Astra at \code{xhigh} effort without privileged state or verifier feedback.

\paragraph{Evolution trajectory.}
Figure~\ref{fig:exp-evolve} evaluates each frozen library ($L_0$ through $L_{10}$) by loading it into a \textbf{fresh} agent with no memory of the evolution process across all 50 target tasks.
Zero-shot success doubles from 41\% with the empty library ($L_0$) to 82\% with the final library ($L_{10}$).
Most of this gain comes in the first few rounds, when the agent builds reusable routines for locating and manipulating objects across tasks.
Later revisions add little to the size of the library but make those routines more reliable, for example checking that an object is supported before opening the gripper.
With these routines in place, the agent can combine several operations in a single turn, needing about 30\% fewer turns per episode by $L_{10}$ than with $L_0$.

\begin{figure}[htbp]
\centering
\resizebox{\linewidth}{!}{
\begin{tikzpicture}[x=1bp,y=-1bp,line join=round,line cap=round,
  every node/.style={inner sep=0pt,outer sep=0pt,text=ktInk},
  api/.style={font=\ttfamily\mdseries\fontsize{8.4}{9.4}\selectfont},
  label text/.style={font=\fontfamily{lato-TLF}\mdseries\fontsize{7.4}{8.4}\selectfont},
  move/.style={draw=ktPurple,line width=1bp,-{Stealth[length=3.4bp,width=3.4bp]}},
  rim/.style={draw=ktInk,line width=.85bp}]
\definecolor{ktInk}{HTML}{272938}
\definecolor{ktPurple}{HTML}{6258AE}
\definecolor{ktFill}{HTML}{DBD8FA}
\definecolor{ktGhost}{HTML}{C1C0CE}
\definecolor{ktRule}{HTML}{E0DFE9}
\definecolor{ktTeal}{HTML}{217268}
\definecolor{ktMint}{HTML}{D8ECE7}
\path[use as bounding box] (0,0) rectangle (453,153);
\draw[ktRule,line width=.5bp] (4,75) -- (449,75);
\foreach \x in {151,302}{\draw[ktRule,line width=.5bp] (\x,2) -- (\x,70) (\x,80) -- (\x,150);}

\newcommand{\ktHand}[5]{\begin{scope}[shift={(#1,#2)},rotate=#3]
  \draw[#5,line width=2bp] (-5,-4) -- (5,-4);
  \draw[#5,line width=1.4bp] (-3.5,-4) -- (-#4,-1) -- (-#4,4)
    (3.5,-4) -- (#4,-1) -- (#4,4);
\end{scope}}
\newcommand{\ktLinks}[4]{%
  \draw[#4,line width=3.7bp] (#1) -- (#2) -- (#3);
  \draw[white,line width=1.35bp] (#1) -- (#2) -- (#3);
  \draw[#4,fill=white,line width=.8bp] (#2) circle[radius=2.3bp];}
\newcommand{\ktPlatform}[1]{%
  \path[draw=#1,fill=white,rounded corners=1.6bp,line width=.85bp]
    (-8,-5.5) rectangle (8,5.5);
  \draw[#1,line width=1.7bp] (-4,-6.5) -- (4,-6.5) (-4,6.5) -- (4,6.5);}
\newcommand{\ktDoor}{%
  \draw[ktGhost,line width=2.6bp] (32,23) -- (78,23);
  \draw[ktTeal,line width=2.6bp] (32,23) -- (71.84,46);
  \draw[ktTeal,fill=white,line width=1bp] (32,23) circle[radius=2.1bp];}

\begin{scope}
  \node[api] at (75,7) {objects\_on};
  \path[draw=ktGhost,fill=ktRule!32] (19,64) -- (93,64) -- (131,43) -- (57,43) -- cycle;
  \draw[ktGhost,dashed] (32,59) -- (88,59) -- (117,46) -- (61,46) -- cycle;
  \foreach \x/\y in {43/55,52/58,71/57,82/55,92/51,75/50,101/48}{
    \fill[ktGhost] (\x,\y) circle[radius=.7bp];}
  \foreach \x/\y in {52/46,54/42,58/40,62/41,65/44,63/48,59/50,55/49,58/45,61/46,57/43}{
    \fill[ktPurple] (\x,\y) circle[radius=1.15bp];}
  \foreach \x/\y in {80/45,81/41,85/39,89/38,94/39,97/42,94/45,90/47,85/48,85/43,90/42}{
    \draw[ktTeal,line width=.7bp] (\x,\y) circle[radius=1bp];}
  \node[label text] at (74,25) {Object clusters};
  \draw[ktGhost,line width=.55bp] (62,30) -- (58,36) (83,30) -- (88,35);
\end{scope}
\begin{scope}[shift={(151,0)}]
  \node[api] at (75,7) {clearance};
  \ktLinks{25,59}{47,28}{82,38}{ktInk}
  \ktHand{82}{42}{0}{4}{ktInk}
  \path[rim,fill=ktFill] (17,60) rectangle (33,65);
  \path[fill=ktMint] (76,54) rectangle (115,66);
  \foreach \x in {76,81,86,91,96,101,106,111,115}{
    \fill[ktTeal] (\x,54) circle[radius=.9bp];}
  \foreach \y in {58,62,66}{\fill[ktTeal] (76,\y) circle[radius=.85bp];}
  \draw[ktPurple,line width=.85bp] (86,47) -- (86,53) (84,47) -- (88,47) (84,53) -- (88,53);
  \node[label text,anchor=west] at (93,44) {Min. gap};
  \draw[ktGhost,line width=.5bp] (92,47) -- (88,50);
\end{scope}
\begin{scope}[shift={(302,0)}]
  \node[api] at (75,7) {held\_pixels};
  \draw[ktInk,line width=3bp] (37,20) -- (44,29) -- (44,34);
  \ktHand{44}{39}{0}{7}{ktInk}
  \path[rim,fill=ktFill,rounded corners=1bp] (38,40) rectangle (50,51);
  \draw[ktTeal,fill=ktMint] (49,31) circle[radius=2bp];
  \draw[ktTeal,densely dotted] (49,33) -- (39,44) (49,33) -- (50,44);
  \draw[ktGhost,line width=.55bp] (53,32) -- (80,23) (53,36) -- (80,51);
  \path[draw=ktGhost,fill=white] (80,22) rectangle (116,52);
  \foreach \row/\start/\end in {0/1/1,1/1/1,0/4/4,1/4/4,2/1/4,3/1/4,4/2/3}{
    \foreach \col in {\start,...,\end}
      \fill[ktTeal] ({80.5+6*\col},{22.5+6*\row}) rectangle ++(5,5);}
  \node[label text] at (88,63) {Near-depth pixels};
\end{scope}

\begin{scope}[shift={(0,79)}]
  \node[api] at (75,6) {rotate\_about};
  \ktDoor
  \ktLinks{109,51}{100,24}{78,23}{ktGhost}
  \ktLinks{109,51}{92,66}{71.84,46}{ktInk}
  \begin{scope}[shift={(109,51)}]\ktPlatform{ktInk}\end{scope}
  \draw[move] (81,27) .. controls (80,35) and (77,40) .. (74,43);
  \node[label text,anchor=east] at (62,62) {Fixed base};
  \draw[ktGhost,line width=.55bp] (66,62) -- (77,69) -- (107,58);
\end{scope}
\begin{scope}[shift={(151,79)}]
  \node[api] at (75,6) {orbit\_about};
  \ktDoor
  \begin{scope}[shift={(32,23)}]
    \foreach \angle/\tone in {0/ktGhost,-30/ktInk}{
      \begin{scope}[rotate=\angle]
        \ktLinks{75,2}{59,-4}{46,0}{\tone}
        \begin{scope}[shift={(75,2)}]\ktPlatform{\tone}\end{scope}
      \end{scope}}
  \end{scope}
  \draw[move] (117,31) .. controls (116,43) and (111,55) .. (106,60);
  \node[label text] at (48,64) {Arm posture held};
\end{scope}
\begin{scope}[shift={(302,79)}]
  \node[api] at (75,6) {place\_down};
  \ktHand{45}{30}{0}{5}{ktInk}
  \path[rim,fill=ktFill] (40,34) rectangle (50,44);
  \draw[ktGhost,densely dotted] (30,54) -- (60,54);
  \ktHand{106}{34}{0}{8}{ktInk}
  \path[rim,fill=ktFill] (101,44) rectangle (111,54);
  \draw[ktTeal,line width=1.5bp] (91,55) -- (121,55);
  \node[label text] at (45,66) {Keep grip};
  \node[label text] at (106,66) {Release};
\end{scope}
\end{tikzpicture}}
\captionsetup{skip=4pt}
\caption{\textbf{Representative tools in the final RoboCasa library.}
The top row shows how the agent senses objects, clearance, and grasp retention. The bottom row shows hinge motion and guarded release.}
\label{fig:kitchen-tool-behavior}
\end{figure}
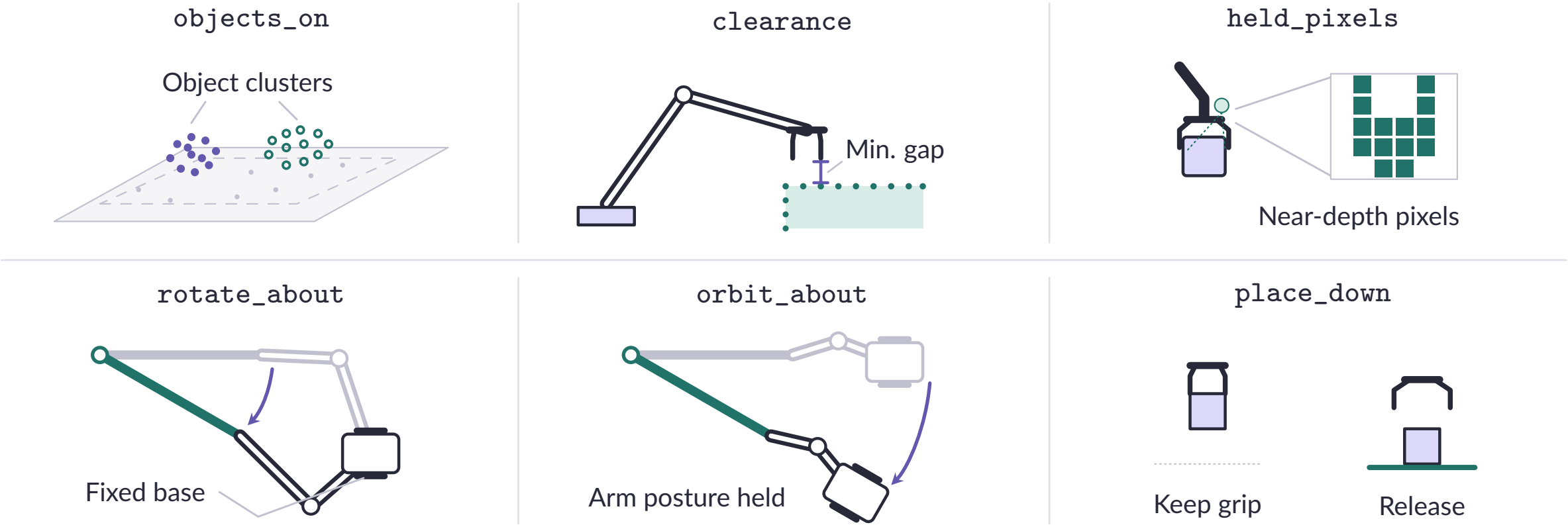

\paragraph{Inside the final tool and skill library.}
By $L_{10}$, the evolved workspace converges to 82 public Python functions and seven procedural skill guides, with representative primitives shown in Figure~\ref{fig:kitchen-tool-behavior}.
For perception and verification (top row), \code{objects\_on} clusters candidate objects on a counter, \code{clearance} checks minimum obstacle separation along a planned arm motion, and \code{held\_pixels} monitors near-range wrist depth to detect grasp slips during transport.
For actuation (bottom row), \code{rotate\_about} swings a hinged door from a fixed base, \code{orbit\_about} arcs the mobile base around a hinge while holding arm posture fixed, and \code{place\_down} keeps the gripper closed whenever depth shows no supporting surface beneath the object.
Together, these utilities and playbooks turn raw joint and camera streams into a reliable, fault-tolerant kitchen control interface.

\FloatBarrier
\subsection{Analysis}
\label{sec:exp-analysis}

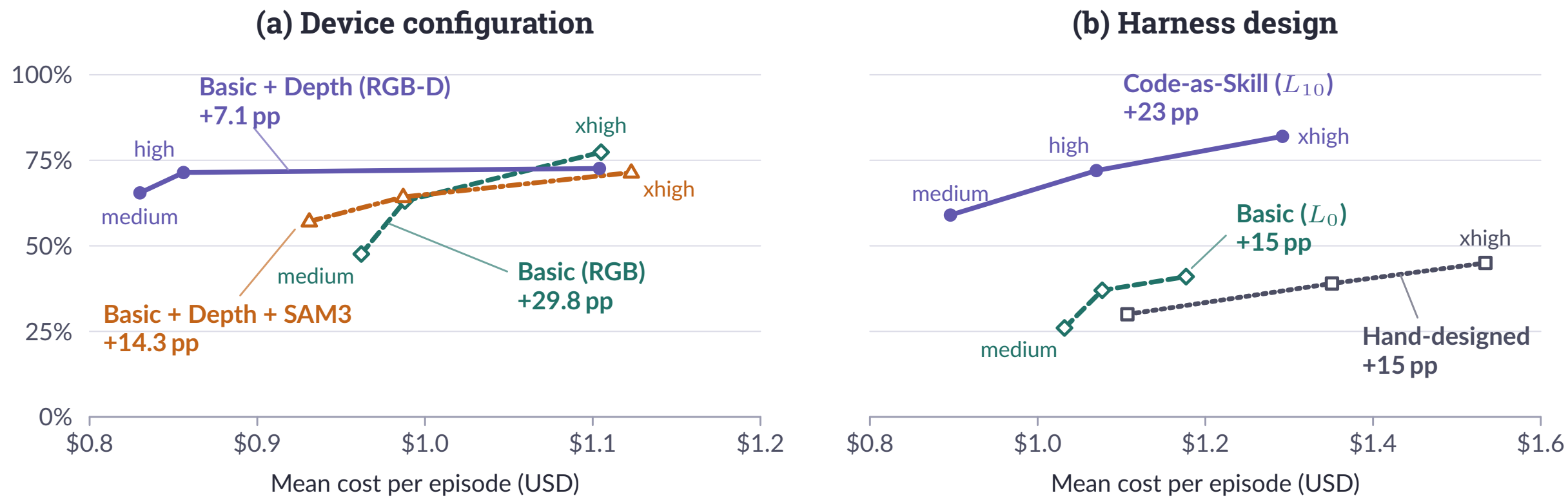
\begin{figure}[!htb]
\centering
\resizebox{\linewidth}{!}{
\begin{tikzpicture}[x=1bp,y=1bp,line join=round,line cap=round,
  every node/.style={inner sep=0pt,outer sep=0pt,text=tcInk},
  tc heading/.style={anchor=base,font=\fontsize{8.8}{10}\kinexfigureheading},
  tc bold/.style={font=\fontfamily{lato-TLF}\bfseries\fontsize{7.3}{8.4}\selectfont},
  tc text/.style={font=\fontfamily{lato-TLF}\mdseries\fontsize{7.1}{8.0}\selectfont},
  tc tick/.style={tc text,text=tcText},
  tc small/.style={font=\fontfamily{lato-TLF}\mdseries\fontsize{6.4}{7.2}\selectfont},
  tc grid/.style={draw=tcGrid,line width=.4bp},
  tc axis/.style={draw=tcAxis,line width=.55bp},
  tc series/.style={line width=1.4bp},
  tc solid/.style={tc series,tcViolet},
  tc dashed/.style={tc series,tcTeal,dash pattern=on 3.2bp off 1.8bp},
  tc dashdot/.style={tc series,tcAmber,dash pattern=on 3.5bp off 1.5bp on 0.9bp off 1.5bp},
  tc dotted/.style={tc series,tcText,dash pattern=on 1.0bp off 1.5bp},
  tc label/.style={tc bold,align=left,anchor=west}]
\definecolor{tcInk}{HTML}{272938}
\definecolor{tcText}{HTML}{4C4E63}
\definecolor{tcGrid}{HTML}{DDDDE8}
\definecolor{tcAxis}{HTML}{9B9CB1}
\definecolor{tcViolet}{HTML}{6258AE}
\definecolor{tcTeal}{HTML}{217268}
\definecolor{tcAmber}{HTML}{C26318}
\path[use as bounding box] (0,-26) rectangle (453,124);

\foreach \rate in {0,25,50,75,100}{
  \node[tc tick,anchor=east] at (21,\rate) {\rate\%};}

\newcommand{\tcCircle}[1]{\fill[tcViolet] (#1) circle[radius=1.95bp];}
\newcommand{\tcDiamond}[1]{\draw[tcTeal,fill=white,line width=.9bp]
  (#1) ++(0,2.15bp) -- ++(2.15bp,-2.15bp) -- ++(-2.15bp,-2.15bp) -- ++(-2.15bp,2.15bp) -- cycle;}
\newcommand{\tcTriangle}[1]{\draw[tcAmber,fill=white,line width=.9bp]
  (#1) ++(0,2.25bp) -- ++(2.1bp,-3.6bp) -- ++(-4.2bp,0) -- cycle;}
\newcommand{\tcSquare}[1]{\draw[tcText,fill=white,line width=.9bp]
  (#1) ++(-1.65bp,-1.65bp) rectangle ++(3.3bp,3.3bp);}

\newcommand{\tcEffort}[5]{%
  \node[tc small,text=#3,anchor=#4] at ([shift={#5}]#1-#2) {#2};}

\begin{scope}[shift={(26,0)}]
  \node[tc heading] at (98,112) {(a) Device configuration};
  \foreach \rate in {0,25,50,75,100}{\draw[tc grid] (0,\rate) -- (196,\rate);}
  \draw[tc axis] (0,0) -- (196,0);
  \foreach \cost/\labeltext in {.8/0.8,.9/0.9,1.0/1.0,1.1/1.1,1.2/1.2}{
    \draw[tc axis] ({490*(\cost-.8)},0) -- ++(0,-2.4);
    \node[tc tick,anchor=north] at ({490*(\cost-.8)},-4.5) {\$\labeltext};}
  \node[tc text,anchor=north] at (98,-16.5) {Mean cost per episode (USD)};

  \foreach \effort/\cost/\rate in {medium/.962/47.62,high/.988/63.10,xhigh/1.105/77.38}
    \coordinate (rgb-\effort) at ({490*(\cost-.8)},\rate);
  \draw[tc dashed] (rgb-medium) -- (rgb-high) -- (rgb-xhigh);
  \foreach \effort in {medium,high,xhigh}{\tcDiamond{rgb-\effort}}

  \foreach \effort/\cost/\rate in {medium/.931/57.14,high/.987/64.29,xhigh/1.123/71.43}
    \coordinate (sam-\effort) at ({490*(\cost-.8)},\rate);
  \draw[tc dashdot] (sam-medium) -- (sam-high) -- (sam-xhigh);
  \foreach \effort in {medium,high,xhigh}{\tcTriangle{sam-\effort}}

  \foreach \effort/\cost/\rate in {medium/.830/65.48,high/.856/71.43,xhigh/1.104/72.62}
    \coordinate (depth-\effort) at ({490*(\cost-.8)},\rate);
  \draw[tc solid] (depth-medium) -- (depth-high) -- (depth-xhigh);
  \foreach \effort in {medium,high,xhigh}{\tcCircle{depth-\effort}}

  \tcEffort{depth}{medium}{tcViolet}{north}{(0,-4.5)}
  \tcEffort{depth}{high}{tcViolet}{south east}{(-2.5,3.5)}
  \tcEffort{rgb}{medium}{tcTeal}{north east}{(-2,-4.0)}
  \tcEffort{rgb}{xhigh}{tcTeal}{south}{(0,4.5)}
  \tcEffort{sam}{xhigh}{tcAmber}{north west}{(3.5,-2.5)}

  \draw[tcViolet!65,line width=.55bp] (58,72.3) -- (48,84.5);
  \node[tc label,text=tcViolet,anchor=west] at (32,92) {Basic + Depth (RGB-D)\\+7.1\,pp};

  \draw[tcAmber!65,line width=.55bp] (60,54.8) -- (44,35.5);
  \node[tc label,text=tcAmber,anchor=north west] at (4,33) {Basic + Depth + SAM3\\+14.3\,pp};

  \draw[tcTeal!65,line width=.55bp] (87.5,56.5) -- (122,42.5);
  \node[tc label,text=tcTeal,anchor=north west] at (125,45.5) {Basic (RGB)\\+29.8\,pp};
\end{scope}

\begin{scope}[shift={(254,0)}]
  \node[tc heading] at (98,112) {(b) Harness design};
  \foreach \rate in {0,25,50,75,100}{\draw[tc grid] (0,\rate) -- (196,\rate);}
  \draw[tc axis] (0,0) -- (196,0);
  \foreach \cost/\labeltext in {.8/0.8,1.0/1.0,1.2/1.2,1.4/1.4,1.6/1.6}{
    \draw[tc axis] ({245*(\cost-.8)},0) -- ++(0,-2.4);
    \node[tc tick,anchor=north] at ({245*(\cost-.8)},-4.5) {\$\labeltext};}
  \node[tc text,anchor=north] at (98,-16.5) {Mean cost per episode (USD)};

  \foreach \effort/\cost/\rate in {medium/1.107/30,high/1.351/39,xhigh/1.534/45}
    \coordinate (hand-\effort) at ({245*(\cost-.8)},\rate);
  \draw[tc dotted] (hand-medium) -- (hand-high) -- (hand-xhigh);
  \foreach \effort in {medium,high,xhigh}{\tcSquare{hand-\effort}}

  \foreach \effort/\cost/\rate in {medium/1.032/26,high/1.077/37,xhigh/1.177/41}
    \coordinate (basic-\effort) at ({245*(\cost-.8)},\rate);
  \draw[tc dashed] (basic-medium) -- (basic-high) -- (basic-xhigh);
  \foreach \effort in {medium,high,xhigh}{\tcDiamond{basic-\effort}}

  \foreach \effort/\cost/\rate in {medium/.896/59,high/1.070/72,xhigh/1.292/82}
    \coordinate (cas-\effort) at ({245*(\cost-.8)},\rate);
  \draw[tc solid] (cas-medium) -- (cas-high) -- (cas-xhigh);
  \foreach \effort in {medium,high,xhigh}{\tcCircle{cas-\effort}}

  \tcEffort{cas}{medium}{tcViolet}{south}{(0,4.0)}
  \tcEffort{cas}{high}{tcViolet}{south east}{(-2,4.0)}
  \tcEffort{cas}{xhigh}{tcViolet}{west}{(4.5,-0.5)}
  \tcEffort{basic}{medium}{tcTeal}{north east}{(-2,-3.8)}
  \tcEffort{hand}{xhigh}{tcText}{south}{(0,4.0)}

  \node[tc label,text=tcViolet,anchor=west] at (74,93) {Code-as-Skill ($L_{10}$)\\+23\,pp};
  \draw[tcTeal!65,line width=.55bp] (94,43.5) -- (104,53);
  \node[tc label,text=tcTeal] at (107,55) {Basic ($L_0$)\\+15\,pp};
  \draw[tcText!65,line width=.55bp] (155,41.5) -- (160,29);
  \node[tc label,text=tcText,anchor=north east] at (193,26.5) {Hand-designed\\+15\,pp};
\end{scope}
\end{tikzpicture}}
\captionsetup{skip=4pt}
\caption{\textbf{Effects of device configuration and harness design on test-time compute scaling.}
\textbf{(a)}~RGB-only \emph{Basic}, \emph{Basic + Depth} (RGB-D), and \emph{Basic + Depth + SAM3} on 42 RoboDojo tasks (2 layouts, 84 episodes) for GPT-6.2~Astra across \code{medium}, \code{high}, and \code{xhigh} effort.
\textbf{(b)}~Three harnesses on 50 RoboCasa target tasks (seeds~20--21, 100 episodes) across the same efforts; gains mark \code{medium}-to-\code{xhigh} changes.}
\label{fig:exp-ttc}
\end{figure}

\paragraph{Device and sensor configuration shapes agent behavior.}
Because \kinex exposes sensors, actuators, and neural models as modular ROS~2 devices, perception stacks can be varied without altering the agent loop.
Figure~\ref{fig:exp-ttc}(a) compares RGB-only \emph{Basic}, \emph{Basic + Depth} (adding calibrated depth streams), and \emph{Basic + Depth + SAM3} (further adding a SAM3 segmentation service returning masks and 3D points) across \code{medium}, \code{high}, and \code{xhigh} effort on RoboDojo.
Adding metric depth, with or without SAM3, lowers API cost and boosts success at \code{medium} effort (65.5\% and 57.1\% vs.\ 47.6\%), since direct 3D measurements simplify object localization.
At \code{xhigh} effort, however, costs converge (\$1.10--\$1.12) and these auxiliary devices yield smaller gains, whereas RGB-only \emph{Basic} scales steeply (+29.8\,pp) to reach 77.4\% and surpass both RGB-D setups by triangulating object poses directly from multi-view images and kinematics.
Thus, richer perception devices cut cost and help at moderate budgets, while stronger reasoning compensates by composing basic device operations.

\paragraph{Harness design shapes test-time compute scaling.}
To examine how harness design shapes test-time compute scaling, Figure~\ref{fig:exp-ttc}(b) sweeps GPT-6.2~Astra across \code{medium}, \code{high}, and \code{xhigh} effort on RoboCasa under \emph{Basic} ($L_0$), \emph{Code-as-Skill} ($L_{10}$), and a \emph{Hand-designed} baseline with pre-engineered actions (\code{move}, \code{grasp}) and 3D perception utilities.
Despite using the same model, the three harnesses produce distinct scaling trends.
Both \emph{Basic} and \emph{Code-as-Skill} exhibit steeper performance--cost curves than \emph{Hand-designed}, which requires substantially higher cost per gain.
\emph{Basic} matches \emph{Hand-designed}'s +15\,pp improvement at much lower cost, while \emph{Code-as-Skill} achieves the largest gain (+23\,pp) and beats both baselines' \code{xhigh} accuracy even at \code{medium} effort.
With the evolved library handling low-level control, extra test-time compute lets the agent reason over the available skills and tools, choosing the right routines for the current scene and recovering from failures.

\begin{wrapfigure}{R}{0.52\linewidth}
\vspace{-10pt}
\centering
\resizebox{\linewidth}{!}{
\begin{tikzpicture}[x=1bp,y=1bp,line join=round,line cap=round,
  every node/.style={inner sep=0pt,outer sep=0pt,text=cmInk},
  cm bold/.style={font=\fontfamily{lato-TLF}\bfseries\fontsize{6.5}{7.3}\selectfont},
  cm inbar/.style={font=\fontfamily{lato-TLF}\bfseries\fontsize{5.9}{6.6}\selectfont,text=white},
  cm text/.style={font=\fontfamily{lato-TLF}\mdseries\fontsize{6.4}{7.2}\selectfont},
  cm tick/.style={cm text,text=cmText},
  cm small/.style={font=\fontfamily{lato-TLF}\mdseries\fontsize{5.8}{6.6}\selectfont},
  cm grid/.style={draw=cmGrid,line width=.4bp},
  cm axis/.style={draw=cmAxis,line width=.55bp}]
\definecolor{cmInk}{HTML}{272938}
\definecolor{cmText}{HTML}{4C4E63}
\definecolor{cmGrid}{HTML}{DDDDE8}
\definecolor{cmAxis}{HTML}{9B9CB1}
\definecolor{cmViolet}{HTML}{6258AE}
\definecolor{cmTeal}{HTML}{217268}
\path[use as bounding box] (0,-21) rectangle (236,105);

\foreach \rate in {0,25,50,75,100}{
  \draw[cm grid] (23,{0.92*\rate}) -- (234,{0.92*\rate});
  \node[cm tick,anchor=east] at (19.5,{0.92*\rate}) {\rate\%};}
\draw[cm axis] (23,0) -- (234,0);

\draw[cmAxis!70,line width=.5bp,dash pattern=on 1.2bp off 1.8bp] (62,0) -- (62,96);

\draw[cmViolet!65,line width=.65bp,dash pattern=on 2.5bp off 2.0bp]
  (49,{0.92*83}) -- (234,{0.92*83});

\filldraw[fill=cmViolet!82,draw=cmViolet,line width=.65bp] (36,0) rectangle (49,{0.92*83});
\node[cm inbar,anchor=north] at (42.5,{0.92*83-3.0}) {83};
\node[cm small,text=cmViolet,anchor=south] at (42.5,{0.92*83+2.5}) {\itshape source};
\node[cm tick,anchor=north,align=center] at (42.5,-4.0) {Claude\\Opus 5.5};

\foreach \xc/\bval/\vval/\bstr/\vstr/\delta/\dy/\mname in {
  85/41/82/41/82/+41\,pp/3.4/{GPT-6.2\\Astra},
  128/43/70/43/70/+27\,pp/2.2/{GPT-6.2\\Sol},
  171/4/34/4/34/+30\,pp/2.2/{Kimi\\K3.1 Pro},
  214/3/17/3/17/+14\,pp/2.2/{DeepSeek\\V4.1 Flash}}{
  \filldraw[fill=cmTeal!20,draw=cmTeal,line width=.65bp] ({\xc-12.5},0) rectangle ({\xc-1},{0.92*\bval});
  \filldraw[fill=cmViolet,draw=cmViolet,line width=.65bp] ({\xc+1},0) rectangle ({\xc+12.5},{0.92*\vval});
  \node[cm small,text=cmTeal,anchor=south] at ({\xc-6.75},{0.92*\bval+2.0}) {\bstr};
  \node[cm inbar,anchor=north] at ({\xc+6.75},{0.92*\vval-3.0}) {\vstr};
  \node[cm bold,text=cmViolet,anchor=south] at ({\xc+6.75},{0.92*\vval+\dy}) {\delta};
  \node[cm tick,anchor=north,align=center] at (\xc,-4.0) {\mname};
}

\filldraw[fill=cmTeal!20,draw=cmTeal,line width=.6bp] (166,59) rectangle (173,63.5);
\node[cm small,text=cmInk,anchor=west] at (176,61.25) {Basic ($L_0$)};
\filldraw[fill=cmViolet,draw=cmViolet,line width=.6bp] (166,50) rectangle (173,54.5);
\node[cm small,text=cmInk,anchor=west] at (176,52.25) {CaS ($L_{10}$)};
\end{tikzpicture}}
\captionsetup{skip=4pt}
\caption{\textbf{Cross-model library transfer on RoboCasa.}
Deploying the \emph{Code-as-Skill} library ($L_{10}$) evolved by Claude~Opus~5.5 (source, dashed line) onto four unseen models without tuning.}
\label{fig:exp-transfer}
\vspace{-6pt}
\end{wrapfigure}
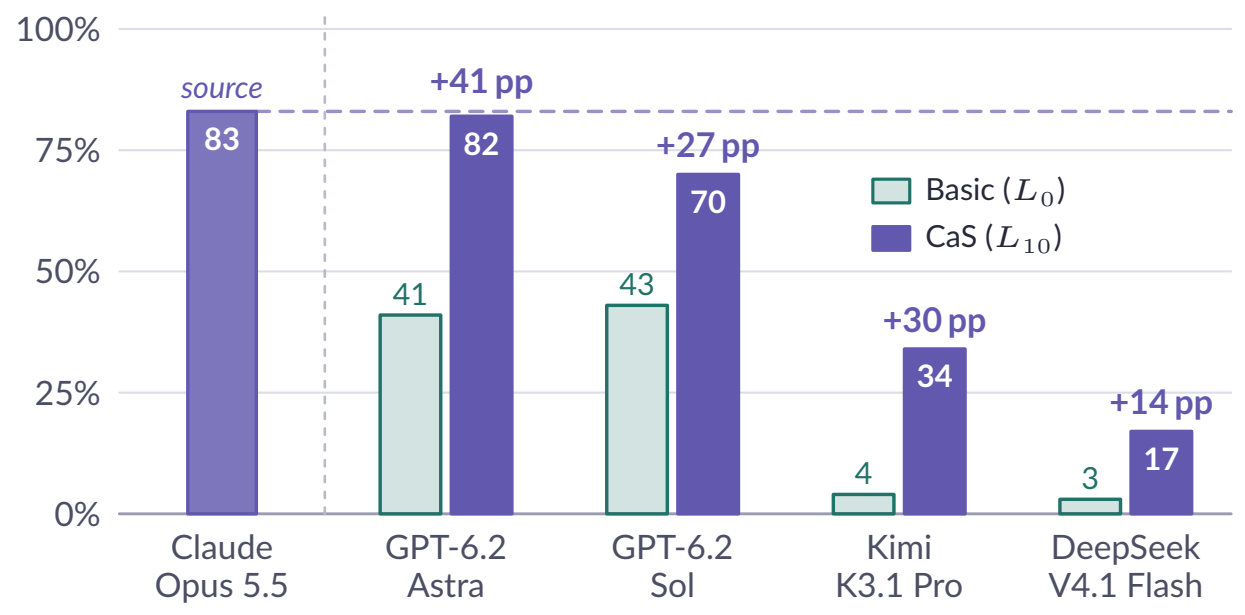

\paragraph{Distilled tool and skill libraries transfer across models.}
Because \emph{Code-as-Skill} encodes learned experience as readable Python utilities and Markdown skills rather than model weights, a library evolved by one model can be deployed directly with others.
Figure~\ref{fig:exp-transfer} evaluates cross-model transfer on RoboCasa by installing the frozen $L_{10}$ library evolved by Claude~Opus~5.5 (83\% source accuracy) onto four unseen models across capability tiers without tuning, namely GPT-6.2~Astra, GPT-6.2~Sol, Kimi~K3.1~Pro, and DeepSeek~V4.1~Flash.
Every transferred model gains substantially over its own \emph{Basic} ($L_0$) baseline.
GPT-6.2~Astra doubles from 41\% to 82\% to nearly match the source model, GPT-6.2~Sol rises by 27\,pp while slightly reducing episode cost and wall time, and Kimi~K3.1~Pro and DeepSeek~V4.1~Flash jump by 8.5$\times$ and 5.7$\times$, unlocking multi-step composite tasks where both had near-zero success.
These results show that \emph{Code-as-Skill} captures reusable domain competence in a portable, model-agnostic form that transfers seamlessly across model families.

\begin{figure}[!htb]
\centering
\resizebox{\linewidth}{!}{\input{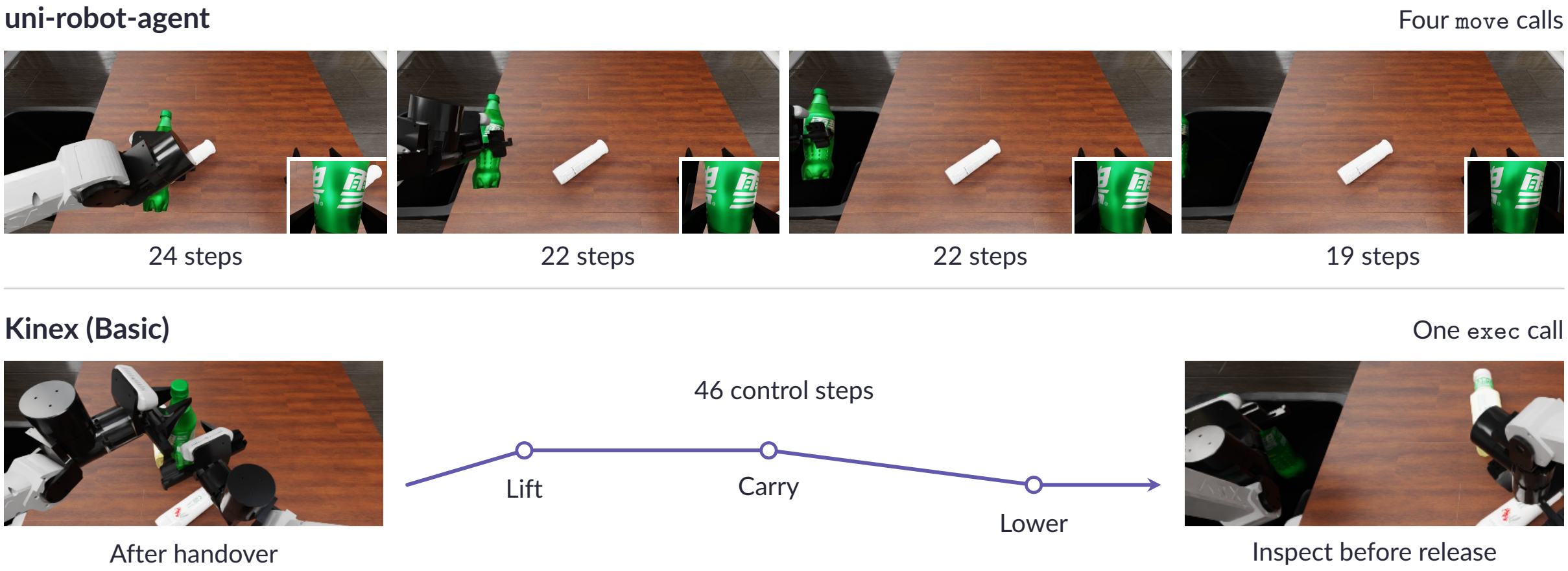}}
\captionsetup{skip=4pt}
\caption{\textbf{Fixed action chunks versus agent-chosen observation boundaries.}
Matched RoboDojo bottle-transfer runs comparing four step-capped \code{move} turns in \code{uni-robot-agent} against a single \kinex \code{exec} call.}
\label{fig:robodojo-decisions}
\end{figure}

\paragraph{Flexible execution boundaries cut latency and cost.}
Figure~\ref{fig:robodojo-decisions} compares two successful \code{xhigh} runs on the same RoboDojo bottle-transfer layout to show why \kinex runs far faster and cheaper than step-capped tool loops.
Because \code{uni-robot-agent} caps each \code{move} call at 24 steps (Appendix~\ref{app:robodojo-tool-comparison}), carrying the grasped bottle across the table forces four separate model turns with redundant image returns.
In \kinex (\emph{Basic}), the agent chooses its own observation checkpoints, chaining the entire lift, carry, and lower trajectory inside one \code{exec} call between handover and pre-release checks.
Across all 84 RoboDojo episodes at \code{xhigh}, avoiding these forced intermediate turns cuts mean wall time by over 3$\times$ (6.6 vs.\ 22.1\,min) and API cost by nearly 5$\times$ (\$1.11 vs.\ \$5.31) while outperforming \code{uni-robot-agent}.

\subsection{Real-World Experiments}
\label{sec:exp-realworld}

\begin{figure}[!htb]
\centering
\includegraphics[width=\linewidth]{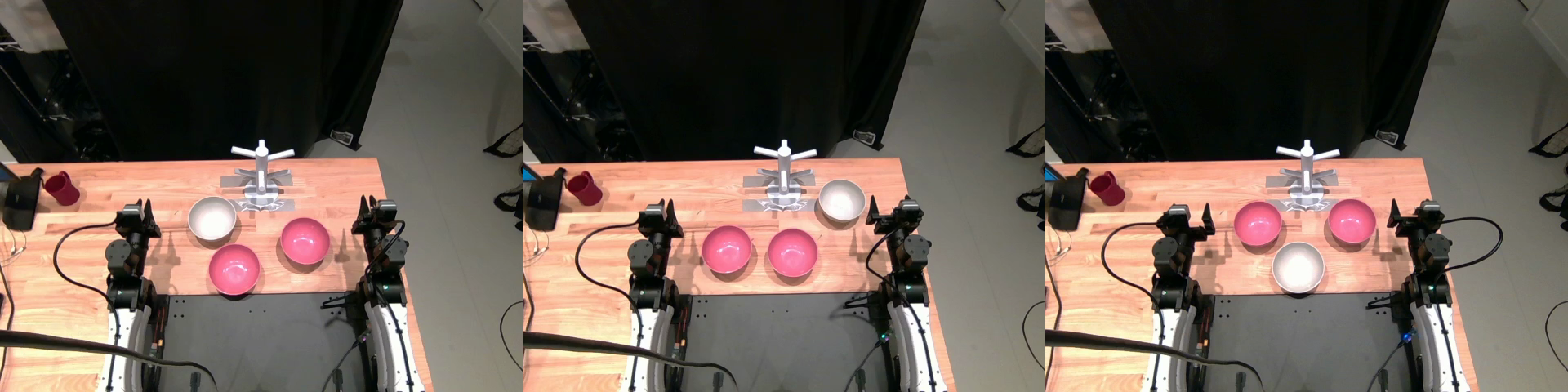}
\includegraphics[width=\linewidth]{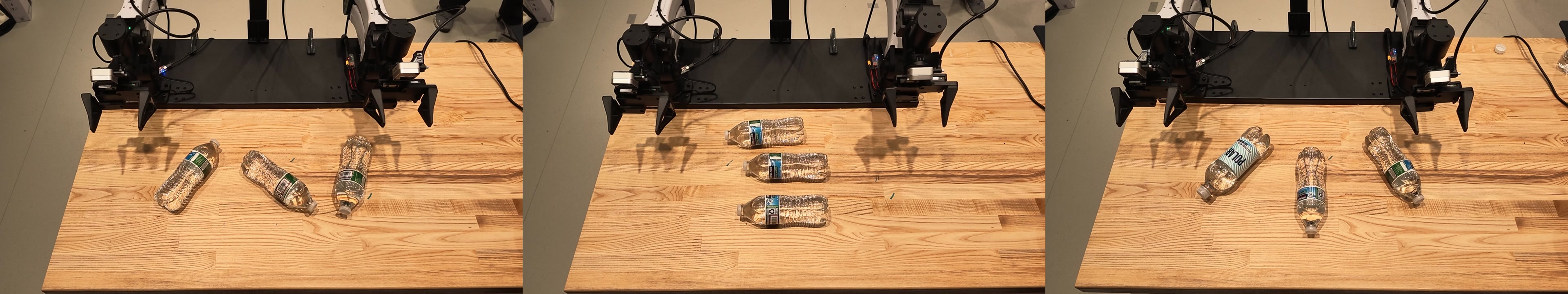}
\captionsetup{skip=4pt}
\caption{\textbf{Real-world bimanual bowl stacking and bottle standing.} Three initial layouts per task on the physical I2RT YAM robot.}
\label{fig:stack_bowl_real}
\end{figure}

\paragraph{Hardware setup and interactive control.}
We conduct real-world evaluations on a bimanual I2RT YAM robot onboarded and calibrated through \kinex, testing bowl stacking and bottle standing across three initial layouts each (Figure~\ref{fig:stack_bowl_real}, Table~\ref{tab:exp-realworld}).
For zero-shot interactive control using GPT-6.2~Astra at \code{medium} effort (bowl stacking) and \code{high} effort (bottle standing), \kinex (\emph{Basic}) matches the 3/3 reliability of OpenRUA~\citep{chu2026openrua} on both tasks while reducing total wall time by 32\% and 31\%, robot motion time by 50\% and 47\%, and API cost by 46\% and 51\%.

\begin{figure}[!htb]
\centering
\includegraphics[width=0.62\linewidth]{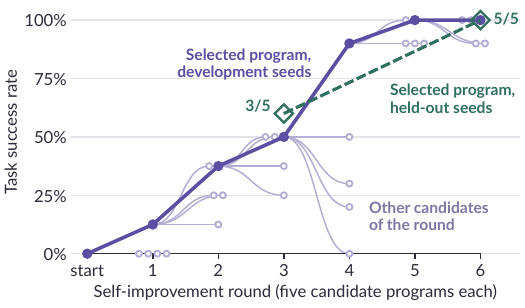}
\captionsetup{skip=4pt}
\caption{\textbf{Code-as-Policy program evolution in simulation for bowl stacking.}
Across six self-improvement rounds with five candidate programs each, the selected program reaches 100\% on development seeds and climbs from 3/5 to 5/5 on held-out seeds prior to zero-shot hardware deployment.}
\label{fig:cap-evolution}
\end{figure}

\paragraph{Sim-to-real transfer via Code-as-Policy.}
To evaluate simulation-to-real transfer of \emph{Code-as-Policy} (Section~\ref{sec:code-as-policy}), we distill a standalone task program in simulation for each task; Figure~\ref{fig:cap-evolution} shows the evolution trajectory for bowl stacking across six self-improvement rounds with five candidate programs per round, where the selected program climbs from 0\% to 100\% success on the development seeds and improves from 3/5 at round~3 to 5/5 (100\%) at round~6 on held-out simulation seeds.
Deployed zero-shot on the physical robot without modifying any code, these standalone programs solve all three real-world layouts on both tasks in 69.3\,s (bowl stacking) and 122.6\,s (bottle standing) on average, running over $3\times$ faster than interactive \kinex (\emph{Basic}) and over $4.6\times$ faster than OpenRUA while eliminating runtime LLM inference cost entirely (Table~\ref{tab:exp-realworld}).

\begin{table}[!htb]
\centering
\caption{\textbf{Real-world bimanual manipulation.}
Mean $\pm$ SD over three initial layouts per task on the physical I2RT YAM robot with GPT-6.2~Astra at \code{medium} (bowl stacking) and \code{high} (bottle standing) effort. Best values per task are in \textbf{bold}.}
\label{tab:exp-realworld}
\scriptsize
\setlength{\tabcolsep}{6pt}
\begin{tabularx}{0.88\linewidth}{>{\raggedright\arraybackslash}X *{4}{c}}
\toprule
& & \multicolumn{2}{c}{\textbf{Time (s)$\downarrow$}} & \\
\cmidrule(lr){3-4}
\textbf{Method / Harness} & \textbf{SR$\uparrow$} & \textbf{Wall} & \textbf{Motion} & \textbf{API (\$)$\downarrow$} \\
\midrule
\multicolumn{5}{l}{\emph{Bowl stacking}} \\
OpenRUA~\citep{chu2026openrua} & \textbf{3/3} & $319.1 \pm 26.3$ & $85.3 \pm 5.2$ & $1.23 \pm 0.16$ \\
\oursrow \kinex (\emph{Basic}) & \textbf{3/3} & $217.0 \pm 7.9$ & $\mathbf{42.6 \pm 2.9}$ & $\mathbf{0.66 \pm 0.03}$ \\
\oursrow \kinex (\emph{Code-as-Policy}) & \textbf{3/3} & $\mathbf{69.3 \pm 2.5}$ & $69.3 \pm 2.5$ & -- \\
\midrule
\multicolumn{5}{l}{\emph{Bottle standing}} \\
OpenRUA~\citep{chu2026openrua} & \textbf{3/3} & $574.5 \pm 8.9$ & $183.5 \pm 12.9$ & $2.71 \pm 0.22$ \\
\oursrow \kinex (\emph{Basic}) & \textbf{3/3} & $396.0 \pm 60.2$ & $\mathbf{96.9 \pm 15.1}$ & $\mathbf{1.33 \pm 0.26}$ \\
\oursrow \kinex (\emph{Code-as-Policy}) & \textbf{3/3} & $\mathbf{122.6 \pm 19.2}$ & $122.6 \pm 19.2$ & -- \\
\bottomrule
\end{tabularx}
\end{table}

\FloatBarrier

\section{Related Work}
\label{sec:related}

\paragraph{Foundation models for robotic control.}
Early work connecting large language models to robotics mapped instructions onto fixed skill libraries via zero-shot task decomposition~\citep{huang2022zero}, affordance grounding~\citep{ahn2022saycan}, closed-loop language feedback~\citep{huang2022inner}, and multimodal conditioning~\citep{driess2023palme}.
Subsequent methods shifted to executable program synthesis: ProgPrompt~\citep{singh2023progprompt}, Code as Policies~\citep{liang2023code}, and CaP-X~\citep{fu2026capx} generate and improve policy code over perception and control primitives, while VoxPoser~\citep{huang2023voxposer} and ReKep~\citep{huang2024rekep} synthesize 3D value maps and keypoint constraints for motion optimization.
Beyond open-loop synthesis, AdaPlanner~\citep{sun2023adaplanner} adaptively refines code plans from environment feedback, Eureka~\citep{ma2024eureka} evolves reinforcement-learning reward code from simulator feedback, and Voyager~\citep{wang2024voyager} accumulates verified code skills in a growing library.
In parallel, end-to-end vision-language-action (VLA) models such as RT-2~\citep{brohan2023rt2}, OpenVLA~\citep{kim2024openvla}, and $\pi_0$~\citep{black2025pi0} map observations directly to low-level actions without programmatic planning.
While code planners rely on hand-crafted, benchmark-specific APIs and VLAs require task- or embodiment-specific data for novel compositions, \kinex takes a complementary approach, serving hardware, ROS~2 packages, and learned policies as uniform devices for dynamic agentic composition.

\paragraph{Robot-use agents and harnesses.}
Building on executable code actions and general software- or computer-use agents~\citep{wang2024codeact,yang2024sweagent,xie2024osworld}, as well as earlier ROS tool and MCP integrations~\citep{mower2026rosllm,royce2025rosa,fu2025rosbagmcp}, recent \emph{robot-use agents} (RUAs) connect coding agents directly to robots.
On the zero-shot front, OpenRUA~\citep{chu2026openrua} shows that giving off-the-shelf coding agents direct terminal access to raw ROS~2 workspaces yields strong visuomotor control, while \code{uni-robot-agent}~\citep{yuan2026openrua} and ORA~\citep{yang2026ora} build unified harnesses for open-weight models, with ORA pairing curated perception and collision-aware motion tools with multi-action Python code mode.
Other harnesses target specialized components such as scene-graph context, 3D perception augmentation, dexterous coding workflows, and empirical harness design~\citep{wang2026thea,li2026roboharness,shen2026embodiedswe,lai2026harnessstudy}.
Moving beyond static tool suites, ASPIRE~\citep{lu2026aspire} combines multimodal failure traces with evolutionary search to compound validated code fixes into an expanding skill library; Graph-as-Policy (GaP)~\citep{chen2026gap} synthesizes directed computation graphs over modular skill nodes and refines them via parallel simulation rehearsal; and RAX~\citep{huang2026rax} scales online exploration across embodiments to compile successful trajectories into modular perception-planning-control programs.
Concurrent systems likewise explore stateful code policies, evidence-gated updates, and lesson distillation for recursive self-improvement~\citep{hu2026etm,wang2026regenharness,li2026embodiedevo}.
Rather than forcing a choice between raw ROS~2 shells and bespoke wrapper APIs, \kinex provides a shared ROS~2 runtime with persistent \code{asyncio} orchestration and native self-improvement. 

\paragraph{Robot middleware and benchmarks.}
Production robotics relies heavily on ROS~2~\citep{macenski2022ros2} and its DDS transport, supported by mature ecosystem packages for time-indexed coordinate transforms (\code{tf}/\code{tf2})~\citep{foote2013tf}, motion planning (MoveIt)~\citep{coleman2014moveit}, autonomous navigation (Nav2)~\citep{macenski2020nav2}, and mapping (SLAM Toolbox)~\citep{macenski2021slamtoolbox}.
In the robot-learning community, toolkits such as LeRobot~\citep{cadene2026lerobot} standardize datasets, hardware interfaces, and end-to-end policy training, yet leave a structural divide between synchronous Python evaluation loops and distributed, asynchronous ROS~2 deployments.
On the simulation side, physics engines including MuJoCo~\citep{todorov2012mujoco}, SAPIEN~\citep{xiang2020sapien}, and GPU-accelerated frameworks such as Isaac Lab~\citep{mittal2025isaaclab} and ManiSkill3~\citep{tao2025maniskill3} underpin a diverse suite of manipulation benchmarks.
Representative benchmarks span tabletop and language-conditioned manipulation in robosuite~\citep{zhu2020robosuite}, RLBench~\citep{james2020rlbench}, CALVIN~\citep{mees2022calvin}, and LIBERO~\citep{liu2023libero}; long-horizon household mobile manipulation in BEHAVIOR-1K~\citep{li2022behavior1k} and RoboCasa~\citep{nasiriany2024robocasa}; bimanual and high-DoF dexterous manipulation in RoboTwin~2.0~\citep{chen2026robotwin2}, ABC~\citep{allshire2026abc}, RoboDojo~\citep{chen2026robodojo}, HandsOn~\citep{luo2026handson}, and BiDex-100~\citep{wang2026bidex100}; and real-to-sim evaluation alignment in SIMPLER~\citep{li2024simpler}.
However, each benchmark ships its own synchronous \code{step(action)} API, incompatible Python runtime, and simulator-specific clock semantics that differ fundamentally from real ROS~2 hardware.
\kinexsim bridges this fragmentation by wrapping eight heterogeneous benchmarks across MuJoCo, SAPIEN, and Isaac-family engines as isolated, native ROS~2 \kinex workspaces supporting both real-time and stepped execution, while \kinex's world time abstraction and unified \code{tf2} tree let identical agent-authored programs and libraries run unchanged across simulators and physical robots.

\section{Conclusion}
\label{sec:conclusion}

We have presented \kinex, a flexible, extensible, and self-improving robotics infrastructure for coding agents.
By unifying typed ROS~2 device decomposition (\emph{Device}), persistent Python \code{asyncio} orchestration (\emph{Execution}), and progressively disclosed Markdown guidance (\emph{Skill}) with \kinexsim, agent-guided physical onboarding, and a shared world time abstraction, \kinex aligns control across simulation and hardware while enabling autonomous experience accumulation via \emph{Code-as-Policy} and \emph{Code-as-Skill}.

\paragraph{Limitations.}
Two key limitations remain.
First, \kinex targets online execution, simulation alignment, and harness self-improvement, leaving several upstream and downstream components of a full robotics stack outside its current scope, notably native \emph{real-to-sim} scene and dynamics reconstruction, end-to-end policy training, formal safety verification, and fleet monitoring.
Second, \kinex currently evaluates general-purpose coding agents without harness-specific model adaptation, leaving performance bounded by zero-shot spatial reasoning and code reliability rather than dedicated \emph{agent training} for \kinex.

\paragraph{Future work.}
Correspondingly, we plan to expand \kinex along two directions.
First, we aim to extend across the upstream and downstream robotics stack, starting with integrated real-to-sim pipelines that convert onboarded physical cells into matched simulators for closed-loop real-to-sim-to-real practice, alongside stronger safety monitoring and multi-robot support.
Second, we plan to use \kinexsim's isolated parallel execution and \kinex's interaction traces to train specialized open-weight agents natively inside the \kinex harness via fine-tuning and reinforcement learning, co-evolving model weights with workspace programs, tools, and skills.

\section*{Acknowledgments}

We thank Feiyang Wu and Professors Anqi Wu and Ye Zhao at Georgia Tech, together with Saba Zerefa at Harvard University, for using \kinex in real-world applications and providing valuable feedback.
We also thank Ognjen Lukic at Harvard University and Yixin Zhang at the University of Washington for many helpful discussions throughout this work.

\bibliographystyle{abbrvnat}
\bibliography{references}

\begin{thebibliography}{64}
\providecommand{\natexlab}[1]{#1}
\providecommand{\url}[1]{\texttt{#1}}
\expandafter\ifx\csname urlstyle\endcsname\relax
  \providecommand{\doi}[1]{doi: #1}\else
  \providecommand{\doi}{doi: \begingroup \urlstyle{rm}\Url}\fi

\bibitem[Ahn et~al.(2022)Ahn, Brohan, Brown, Chebotar, Cortes, David, Finn, Fu, Gopalakrishnan, Hausman, Herzog, Ho, Hsu, Ibarz, Ichter, Irpan, Jang, Ruano, Jeffrey, Jesmonth, Joshi, Julian, Kalashnikov, Kuang, Lee, Levine, Lu, Luu, Parada, Pastor, Quiambao, Rao, Rettinghouse, Reyes, Sermanet, Sievers, Tan, Toshev, Vanhoucke, Xia, Xiao, Xu, Xu, Yan, and Zeng]{ahn2022saycan}
M.~Ahn, A.~Brohan, N.~Brown, Y.~Chebotar, O.~Cortes, B.~David, C.~Finn, C.~Fu, K.~Gopalakrishnan, K.~Hausman, A.~Herzog, D.~Ho, J.~Hsu, J.~Ibarz, B.~Ichter, A.~Irpan, E.~Jang, R.~J. Ruano, K.~Jeffrey, S.~Jesmonth, N.~J. Joshi, R.~Julian, D.~Kalashnikov, Y.~Kuang, K.-H. Lee, S.~Levine, Y.~Lu, L.~Luu, C.~Parada, P.~Pastor, J.~Quiambao, K.~Rao, J.~Rettinghouse, D.~Reyes, P.~Sermanet, N.~Sievers, C.~Tan, A.~Toshev, V.~Vanhoucke, F.~Xia, T.~Xiao, P.~Xu, S.~Xu, M.~Yan, and A.~Zeng.
\newblock Do as {I} can, not as {I} say: Grounding language in robotic affordances.
\newblock arXiv:2204.01691, 2022.
\newblock URL \url{https://arxiv.org/abs/2204.01691}.

\bibitem[Allshire et~al.(2026)Allshire, Singh, Singh, Rashid, Choi, McAllister, Yu, Chen, Huang, Abbeel, Chen, Duan, Isola, Malik, Shentu, Shi, Wu, and Kanazawa]{allshire2026abc}
A.~Allshire, H.~G. Singh, R.~Singh, A.~Rashid, H.~Choi, D.~McAllister, J.~Yu, Y.~Chen, H.~Huang, P.~Abbeel, X.~Chen, R.~Duan, P.~Isola, J.~Malik, F.~Shentu, G.~Shi, P.~Wu, and A.~Kanazawa.
\newblock Scalable behavior cloning with open data, training, and evaluation.
\newblock arXiv:2606.27375, 2026.
\newblock URL \url{https://arxiv.org/abs/2606.27375}.

\bibitem[Black et~al.(2025{\natexlab{a}})Black, Brown, Darpinian, Dhabalia, Driess, Esmail, Equi, Finn, Fusai, Galliker, Ghosh, Groom, Hausman, Ichter, Jakubczak, Jones, Ke, LeBlanc, Levine, Li-Bell, Mothukuri, Nair, Pertsch, Ren, Shi, Smith, Springenberg, Stachowicz, Tanner, Vuong, Walke, Walling, Wang, Yu, and Zhilinsky]{black2025pi05}
K.~Black, N.~Brown, J.~Darpinian, K.~Dhabalia, D.~Driess, A.~Esmail, M.~Equi, C.~Finn, N.~Fusai, M.~Y. Galliker, D.~Ghosh, L.~Groom, K.~Hausman, B.~Ichter, S.~Jakubczak, T.~Jones, L.~Ke, D.~LeBlanc, S.~Levine, A.~Li-Bell, M.~Mothukuri, S.~Nair, K.~Pertsch, A.~Z. Ren, L.~X. Shi, L.~Smith, J.~T. Springenberg, K.~Stachowicz, J.~Tanner, Q.~Vuong, H.~Walke, A.~Walling, H.~Wang, L.~Yu, and U.~Zhilinsky.
\newblock $\pi_{0.5}$: A vision-language-action model with open-world generalization.
\newblock In \emph{Conference on Robot Learning (CoRL)}, 2025{\natexlab{a}}.
\newblock URL \url{https://proceedings.mlr.press/v305/black25a.html}.

\bibitem[Black et~al.(2025{\natexlab{b}})Black, Brown, Driess, Esmail, Equi, Finn, Fusai, Groom, Hausman, Ichter, Jakubczak, Jones, Ke, Levine, Li-Bell, Mothukuri, Nair, Pertsch, Shi, Smith, Tanner, Vuong, Walling, Wang, and Zhilinsky]{black2025pi0}
K.~Black, N.~Brown, D.~Driess, A.~Esmail, M.~R. Equi, C.~Finn, N.~Fusai, L.~Groom, K.~Hausman, B.~Ichter, S.~Jakubczak, T.~Jones, L.~Ke, S.~Levine, A.~Li-Bell, M.~Mothukuri, S.~Nair, K.~Pertsch, L.~X. Shi, L.~Smith, J.~Tanner, Q.~Vuong, A.~Walling, H.~Wang, and U.~Zhilinsky.
\newblock $\pi_0$: A vision-language-action flow model for general robot control.
\newblock In \emph{Robotics: Science and Systems (RSS)}, 2025{\natexlab{b}}.
\newblock URL \url{https://doi.org/10.15607/RSS.2025.XXI.010}.

\bibitem[Brohan et~al.(2023)Brohan, Brown, Carbajal, Chebotar, Chen, Choromanski, Ding, Driess, Dubey, Finn, Florence, Fu, {Gonzalez Arenas}, Gopalakrishnan, Han, Hausman, Herzog, Hsu, Ichter, Irpan, Joshi, Julian, Kalashnikov, Kuang, Leal, Lee, Lee, Levine, Lu, Michalewski, Mordatch, Pertsch, Rao, Reymann, Ryoo, Salazar, Sanketi, Sermanet, Singh, Singh, Soricut, Tran, Vanhoucke, Vuong, Wahid, Welker, Wohlhart, Wu, Xia, Xiao, Xu, Xu, Yu, and Zitkovich]{brohan2023rt2}
A.~Brohan, N.~Brown, J.~Carbajal, Y.~Chebotar, X.~Chen, K.~Choromanski, T.~Ding, D.~Driess, A.~Dubey, C.~Finn, P.~Florence, C.~Fu, M.~{Gonzalez Arenas}, K.~Gopalakrishnan, K.~Han, K.~Hausman, A.~Herzog, J.~Hsu, B.~Ichter, A.~Irpan, N.~Joshi, R.~Julian, D.~Kalashnikov, Y.~Kuang, I.~Leal, L.~Lee, T.-W.~E. Lee, S.~Levine, Y.~Lu, H.~Michalewski, I.~Mordatch, K.~Pertsch, K.~Rao, K.~Reymann, M.~Ryoo, G.~Salazar, P.~Sanketi, P.~Sermanet, J.~Singh, A.~Singh, R.~Soricut, H.~Tran, V.~Vanhoucke, Q.~Vuong, A.~Wahid, S.~Welker, P.~Wohlhart, J.~Wu, F.~Xia, T.~Xiao, P.~Xu, S.~Xu, T.~Yu, and B.~Zitkovich.
\newblock {RT-2}: Vision-language-action models transfer web knowledge to robotic control.
\newblock arXiv:2307.15818, 2023.
\newblock URL \url{https://arxiv.org/abs/2307.15818}.

\bibitem[Cadene et~al.(2026)Cadene, Alibert, Capuano, Aractingi, Zouitine, Kooijmans, Choghari, Russi, Pascal, Palma, Shukor, Moss, Soare, Aubakirova, Lhoest, Gallou{\'e}dec, and Wolf]{cadene2026lerobot}
R.~Cadene, S.~Alibert, F.~Capuano, M.~Aractingi, A.~Zouitine, P.~Kooijmans, J.~Choghari, M.~Russi, C.~Pascal, S.~Palma, M.~Shukor, J.~Moss, A.~Soare, D.~Aubakirova, Q.~Lhoest, Q.~Gallou{\'e}dec, and T.~Wolf.
\newblock {LeRobot}: An open-source library for end-to-end robot learning.
\newblock In \emph{International Conference on Learning Representations (ICLR)}, 2026.
\newblock URL \url{https://openreview.net/forum?id=CiZMMAFQR3}.

\bibitem[Carion et~al.(2026)Carion, Gustafson, Hu, Debnath, Hu, Suris, Ryali, Alwala, Khedr, Huang, Lei, Ma, Guo, Kalla, Marks, Greer, Wang, Sun, R{\"a}dle, Afouras, Mavroudi, Xu, Wu, Zhou, Momeni, Hazra, Ding, Vaze, Porcher, Li, Li, Kamath, Cheng, Doll{\'a}r, Ravi, Saenko, Zhang, and Feichtenhofer]{carion2026sam3}
N.~Carion, L.~Gustafson, Y.-T. Hu, S.~Debnath, R.~Hu, D.~Suris, C.~Ryali, K.~V. Alwala, H.~Khedr, A.~Huang, J.~Lei, T.~Ma, B.~Guo, A.~Kalla, M.~Marks, J.~Greer, M.~Wang, P.~Sun, R.~R{\"a}dle, T.~Afouras, E.~Mavroudi, K.~Xu, T.-H. Wu, Y.~Zhou, L.~Momeni, R.~Hazra, S.~Ding, S.~Vaze, F.~Porcher, F.~Li, S.~Li, A.~Kamath, H.~K. Cheng, P.~Doll{\'a}r, N.~Ravi, K.~Saenko, P.~Zhang, and C.~Feichtenhofer.
\newblock {SAM 3}: Segment anything with concepts.
\newblock In \emph{International Conference on Learning Representations (ICLR)}, 2026.
\newblock URL \url{https://openreview.net/forum?id=r35clVtGzw}.

\bibitem[Chen et~al.(2026{\natexlab{a}})Chen, Xie, Fu, Yu, Pacini, Bajamahal, Kim, Drake, Kim, Xue, Francis, Juette, Schaldenbrand, Seker, Wickramarachchi, Yoo, Wang, Murali, Sundaralingam, Sastry, Huang, Zhu, Fan, and Goldberg]{chen2026gap}
K.~Chen, S.~Xie, L.~Fu, J.~Yu, W.~Pacini, S.~Bajamahal, H.~Kim, J.~Drake, D.~Kim, H.~Xue, J.~Francis, C.~Juette, P.~Schaldenbrand, M.~Y. Seker, R.~Wickramarachchi, U.~Yoo, G.~Wang, A.~Murali, B.~Sundaralingam, S.~S. Sastry, S.~Huang, Y.~Zhu, L.~Fan, and K.~Goldberg.
\newblock {GaP}: A graph-as-policy multi-agent self-learning harness for variational automation tasks.
\newblock In \emph{Conference on Robot Learning (CoRL)}, 2026{\natexlab{a}}.
\newblock URL \url{https://graph-robots.github.io/gap/}.

\bibitem[Chen et~al.(2026{\natexlab{b}})Chen, Chen, Li, Tang, Su, Lu, Wan, Chen, Liu, Yan, Su, Dou, Wang, Zhang, Liu, Qin, Liang, Wu, Lin, Lin, Wang, He, Wu, Wu, Zhou, Lei, Yu, Ji, Jin, Lin, Li, Xiong, Xu, Li, Chai, Xie, Wang, Mu, Dong, Matusik, Ding, Ding, Luo, and Tomizuka]{chen2026robodojo}
T.~Chen, Y.~Chen, Z.~Li, J.~Tang, K.~Su, H.~Lu, W.~Wan, B.~Chen, S.~Liu, H.~Yan, H.~Su, Z.~Dou, K.~Wang, D.~Zhang, Y.~Liu, Y.~Qin, Q.~Liang, Q.~Wu, Z.~Lin, W.~Lin, Y.~Wang, M.~He, T.~Wu, R.~Wu, J.~Zhou, K.-C. Lei, H.~Yu, Y.~Ji, W.~Jin, G.~Lin, X.~Li, Q.~Xiong, R.~Xu, Z.~Li, W.~Chai, E.~Xie, Z.~Wang, Y.~Mu, H.~Dong, W.~Matusik, M.~Ding, W.~Ding, P.~Luo, and M.~Tomizuka.
\newblock {RoboDojo}: A unified sim-and-real benchmark for comprehensive evaluation of generalist robot manipulation policies.
\newblock \emph{arXiv preprint arXiv:2607.04434}, 2026{\natexlab{b}}.
\newblock URL \url{https://arxiv.org/abs/2607.04434}.

\bibitem[Chen et~al.(2026{\natexlab{c}})Chen, Chen, Chen, Cai, Liu, Li, Liang, Lin, Ge, Gu, Deng, Guo, Nian, Xie, Chen, Su, Xu, Liu, Hu, Gao, Wang, Liang, Qin, Yang, Luo, and Mu]{chen2026robotwin2}
T.~Chen, Z.~Chen, B.~Chen, Z.~Cai, Y.~Liu, Z.~Li, Q.~Liang, X.~Lin, Y.~Ge, Z.~Gu, W.~Deng, Y.~Guo, T.~Nian, X.~Xie, Q.~Chen, K.~Su, T.~Xu, G.~Liu, M.~Hu, H.-A. Gao, K.~Wang, Z.~Liang, Y.~Qin, X.~Yang, P.~Luo, and Y.~Mu.
\newblock {RoboTwin 2.0}: A scalable data generator and benchmark with strong domain randomization for robust bimanual robotic manipulation.
\newblock In \emph{International Conference on Machine Learning (ICML)}, 2026{\natexlab{c}}.
\newblock URL \url{https://proceedings.mlr.press/v306/chen26j.html}.

\bibitem[Chu et~al.(2026)Chu, Barr, Le~Goues, O'Hearn, Harman, Sarro, and Ye]{chu2026openrua}
Z.~Chu, E.~T. Barr, C.~Le~Goues, P.~O'Hearn, M.~Harman, F.~Sarro, and H.~Ye.
\newblock {OpenRUA}: Robot-use agents are zero-shot visuomotor policies.
\newblock \emph{arXiv preprint arXiv:2610.02459}, 2026.
\newblock URL \url{https://arxiv.org/abs/2610.02459}.

\bibitem[Coleman et~al.(2014)Coleman, {\textcommabelow S}ucan, Chitta, and Correll]{coleman2014moveit}
D.~Coleman, I.~A. {\textcommabelow S}ucan, S.~Chitta, and N.~Correll.
\newblock Reducing the barrier to entry of complex robotic software: A {MoveIt!} case study.
\newblock \emph{Journal of Software Engineering for Robotics}, 5\penalty0 (1):\penalty0 3--16, 2014.
\newblock URL \url{https://doi.org/10.6092/JOSER_2014_05_01_p3}.

\bibitem[Driess et~al.(2023)Driess, Xia, Sajjadi, Lynch, Chowdhery, Ichter, Wahid, Tompson, Vuong, Yu, Huang, Chebotar, Sermanet, Duckworth, Levine, Vanhoucke, Hausman, Toussaint, Greff, Zeng, Mordatch, and Florence]{driess2023palme}
D.~Driess, F.~Xia, M.~S.~M. Sajjadi, C.~Lynch, A.~Chowdhery, B.~Ichter, A.~Wahid, J.~Tompson, Q.~Vuong, T.~Yu, W.~Huang, Y.~Chebotar, P.~Sermanet, D.~Duckworth, S.~Levine, V.~Vanhoucke, K.~Hausman, M.~Toussaint, K.~Greff, A.~Zeng, I.~Mordatch, and P.~Florence.
\newblock {PaLM-E}: An embodied multimodal language model.
\newblock In \emph{International Conference on Machine Learning (ICML)}, 2023.
\newblock URL \url{https://proceedings.mlr.press/v202/driess23a.html}.

\bibitem[Foote(2013)]{foote2013tf}
T.~Foote.
\newblock {tf}: The transform library.
\newblock In \emph{IEEE International Conference on Technologies for Practical Robot Applications (TePRA)}, 2013.
\newblock URL \url{https://doi.org/10.1109/TePRA.2013.6556373}.

\bibitem[Fu et~al.(2025)Fu, Salimpour, Militano, Edelman, Pe{\~n}a~Queralta, and Toffetti]{fu2025rosbagmcp}
L.~Fu, S.~Salimpour, L.~Militano, H.~Edelman, J.~Pe{\~n}a~Queralta, and G.~Toffetti.
\newblock {ROSBag MCP Server}: Analyzing robot data with {LLMs} for agentic embodied {AI} applications.
\newblock In \emph{International Conference on Robotic Computing and Communication (RoboticCC)}, 2025.
\newblock URL \url{https://doi.org/10.1109/RoboticCC68732.2025.00025}.

\bibitem[Fu et~al.(2026)Fu, Yu, El-Refai, Kou, Xue, Huang, Xiao, Wang, Niu, Fei-Fei, Shi, Wu, Sastry, Zhu, Goldberg, and Fan]{fu2026capx}
L.~Fu, J.~Yu, K.~El-Refai, E.~Kou, H.~Xue, H.~Huang, W.~Xiao, G.~Wang, D.~Niu, L.~Fei-Fei, G.~Shi, J.~Wu, S.~S. Sastry, Y.~Zhu, K.~Goldberg, and L.~Fan.
\newblock {CaP-X}: A framework for benchmarking and improving coding agents for robot manipulation.
\newblock In \emph{International Conference on Machine Learning (ICML)}, 2026.
\newblock URL \url{https://proceedings.mlr.press/v306/fu26u.html}.

\bibitem[Guo et~al.(2026)Guo, Yan, Zhong, Zhang, Yang, Lu, Chen, Wang, Deng, Yang, Yuan, Liu, Ban, Zhu, Liu, Feng, Li, and Chen]{guo2026vpp2}
Y.~Guo, H.~Yan, Z.~Zhong, Z.~Zhang, Q.~Yang, Q.~Lu, X.~Chen, Y.-J. Wang, S.~Deng, C.~Yang, P.~Yuan, C.~Liu, T.~Ban, X.~Zhu, Y.~Liu, K.~Feng, H.~Li, and J.~Chen.
\newblock Video prediction policy 2: Predict better, act better.
\newblock \emph{arXiv preprint arXiv:2610.10270}, 2026.
\newblock URL \url{https://arxiv.org/abs/2610.10270}.

\bibitem[Hu et~al.(2026)Hu, Hu, Hong, Chen, and Liu]{hu2026etm}
K.~Hu, S.~Hu, F.~Hong, Z.~Chen, and Z.~Liu.
\newblock Embodied {Turing} machines: Stateful code for robot recursive self-improvement.
\newblock \emph{arXiv preprint arXiv:2610.12369}, 2026.
\newblock URL \url{https://arxiv.org/abs/2610.12369}.

\bibitem[Huang et~al.(2026)Huang, Zhang, Chen, Li, Wang, Lyu, Ye, Hong, Wang, Su, Xiong, Wu, Xie, Manderson, Ermon, Abbeel, Torralba, Song, Ye, and Du]{huang2026rax}
R.~Huang, X.~Zhang, H.~Chen, Y.~Li, Y.-J. Wang, B.~Lyu, H.~Ye, C.~Hong, Y.~Wang, C.~Su, H.~Xiong, Y.~Wu, E.~Xie, T.~Manderson, S.~Ermon, P.~Abbeel, A.~Torralba, D.~Song, W.~Ye, and Y.~Du.
\newblock Scaling online exploration for robot agents.
\newblock \emph{arXiv preprint arXiv:2610.22496}, 2026.
\newblock URL \url{https://arxiv.org/abs/2610.22496}.

\bibitem[Huang et~al.(2022{\natexlab{a}})Huang, Abbeel, Pathak, and Mordatch]{huang2022zero}
W.~Huang, P.~Abbeel, D.~Pathak, and I.~Mordatch.
\newblock Language models as zero-shot planners: Extracting actionable knowledge for embodied agents.
\newblock In \emph{International Conference on Machine Learning (ICML)}, 2022{\natexlab{a}}.
\newblock URL \url{https://proceedings.mlr.press/v162/huang22a.html}.

\bibitem[Huang et~al.(2022{\natexlab{b}})Huang, Xia, Xiao, Chan, Liang, Florence, Zeng, Tompson, Mordatch, Chebotar, Sermanet, Brown, Jackson, Luu, Levine, Hausman, and Ichter]{huang2022inner}
W.~Huang, F.~Xia, T.~Xiao, H.~Chan, J.~Liang, P.~Florence, A.~Zeng, J.~Tompson, I.~Mordatch, Y.~Chebotar, P.~Sermanet, N.~Brown, T.~Jackson, L.~Luu, S.~Levine, K.~Hausman, and B.~Ichter.
\newblock Inner monologue: Embodied reasoning through planning with language models.
\newblock In \emph{Conference on Robot Learning (CoRL)}, 2022{\natexlab{b}}.
\newblock URL \url{https://proceedings.mlr.press/v205/huang23c.html}.

\bibitem[Huang et~al.(2023)Huang, Wang, Zhang, Li, Wu, and Fei-Fei]{huang2023voxposer}
W.~Huang, C.~Wang, R.~Zhang, Y.~Li, J.~Wu, and L.~Fei-Fei.
\newblock {VoxPoser}: Composable {3D} value maps for robotic manipulation with language models.
\newblock In \emph{Conference on Robot Learning (CoRL)}, 2023.
\newblock URL \url{https://proceedings.mlr.press/v229/huang23b.html}.

\bibitem[Huang et~al.(2024)Huang, Wang, Li, Zhang, and Fei-Fei]{huang2024rekep}
W.~Huang, C.~Wang, Y.~Li, R.~Zhang, and L.~Fei-Fei.
\newblock {ReKep}: Spatio-temporal reasoning of relational keypoint constraints for robotic manipulation.
\newblock In \emph{Conference on Robot Learning (CoRL)}, 2024.
\newblock URL \url{https://proceedings.mlr.press/v270/huang25g.html}.

\bibitem[James et~al.(2020)James, Ma, Arrojo, and Davison]{james2020rlbench}
S.~James, Z.~Ma, D.~R. Arrojo, and A.~J. Davison.
\newblock {RLBench}: The robot learning benchmark \& learning environment.
\newblock \emph{IEEE Robotics and Automation Letters}, 5\penalty0 (2):\penalty0 3019--3026, 2020.
\newblock URL \url{https://doi.org/10.1109/LRA.2020.2974707}.

\bibitem[Jung et~al.(2026)Jung, Zholus, Sundermeyer, Doersch, Goroshin, Tan, Chandar, Triebel, and Tombari]{jung2026tapnextpp}
S.~Jung, A.~Zholus, M.~Sundermeyer, C.~Doersch, R.~Goroshin, D.~J. Tan, S.~Chandar, R.~Triebel, and F.~Tombari.
\newblock {TAPNext++}: What's next for tracking any point ({TAP})?
\newblock In \emph{IEEE/CVF Conference on Computer Vision and Pattern Recognition (CVPR) Findings}, 2026.
\newblock URL \url{https://arxiv.org/abs/2604.10582}.

\bibitem[Kim et~al.(2024)Kim, Pertsch, Karamcheti, Xiao, Balakrishna, Nair, Rafailov, Foster, Sanketi, Vuong, Kollar, Burchfiel, Tedrake, Sadigh, Levine, Liang, and Finn]{kim2024openvla}
M.~J. Kim, K.~Pertsch, S.~Karamcheti, T.~Xiao, A.~Balakrishna, S.~Nair, R.~Rafailov, E.~Foster, P.~Sanketi, Q.~Vuong, T.~Kollar, B.~Burchfiel, R.~Tedrake, D.~Sadigh, S.~Levine, P.~Liang, and C.~Finn.
\newblock {OpenVLA}: An open-source vision-language-action model.
\newblock In \emph{Conference on Robot Learning (CoRL)}, 2024.
\newblock URL \url{https://proceedings.mlr.press/v270/kim25c.html}.

\bibitem[Lai et~al.(2026)Lai, Zhong, Li, Wang, Liu, Tang, Li, Xiao, Yang, Zhao, Mai, and Fan]{lai2026harnessstudy}
Y.~Lai, J.~Zhong, Y.-J. Li, L.~Wang, C.~Liu, Y.~Tang, M.~Li, X.~Xiao, X.~Yang, L.~Zhao, Z.~Mai, and R.~Fan.
\newblock Toward agentic robotics: A large-scale study of harness design for robot-use agents.
\newblock \emph{arXiv preprint arXiv:2611.34778}, 2026.
\newblock URL \url{https://arxiv.org/abs/2611.34778}.

\bibitem[Li et~al.(2022)Li, Zhang, Wong, Gokmen, Srivastava, Mart{\'i}n-Mart{\'i}n, Wang, Levine, Lingelbach, Sun, Anvari, Hwang, Sharma, Aydin, Bansal, Hunter, Kim, Lou, Matthews, Villa-Renteria, Tang, Tang, Xia, Savarese, Gweon, Liu, Wu, and Fei-Fei]{li2022behavior1k}
C.~Li, R.~Zhang, J.~Wong, C.~Gokmen, S.~Srivastava, R.~Mart{\'i}n-Mart{\'i}n, C.~Wang, G.~Levine, M.~Lingelbach, J.~Sun, M.~Anvari, M.~Hwang, M.~Sharma, A.~Aydin, D.~Bansal, S.~Hunter, K.-Y. Kim, A.~Lou, C.~R. Matthews, I.~Villa-Renteria, J.~H. Tang, C.~Tang, F.~Xia, S.~Savarese, H.~Gweon, C.~K. Liu, J.~Wu, and L.~Fei-Fei.
\newblock {BEHAVIOR-1K}: A benchmark for embodied {AI} with 1,000 everyday activities and realistic simulation.
\newblock In \emph{Conference on Robot Learning (CoRL)}, 2022.
\newblock URL \url{https://proceedings.mlr.press/v205/li23a.html}.

\bibitem[Li et~al.(2026{\natexlab{a}})Li, Chi, Zheng, Liu, Wang, Gao, Jiang, Hong, Xiao, Yang, and Na]{li2026embodiedevo}
W.~Li, Y.~Chi, Y.~Zheng, C.~Liu, X.~Wang, M.~Gao, Z.~Jiang, D.~Hong, C.~Xiao, K.~Yang, and Q.~Na.
\newblock {EmbodiedEvo}: Self-evolving coding agent for physical intelligence.
\newblock \emph{arXiv preprint arXiv:2610.18867}, 2026{\natexlab{a}}.
\newblock URL \url{https://arxiv.org/abs/2610.18867}.

\bibitem[Li et~al.(2024)Li, Hsu, Gu, Pertsch, Mees, Walke, Fu, Lunawat, Sieh, Kirmani, Levine, Wu, Finn, Su, Vuong, and Xiao]{li2024simpler}
X.~Li, K.~Hsu, J.~Gu, K.~Pertsch, O.~Mees, H.~R. Walke, C.~Fu, I.~Lunawat, I.~Sieh, S.~Kirmani, S.~Levine, J.~Wu, C.~Finn, H.~Su, Q.~Vuong, and T.~Xiao.
\newblock Evaluating real-world robot manipulation policies in simulation.
\newblock In \emph{Conference on Robot Learning (CoRL)}, 2024.
\newblock URL \url{https://proceedings.mlr.press/v270/li25c.html}.

\bibitem[Li et~al.(2026{\natexlab{b}})Li, Zhang, Li, Huang, Wang, Zhang, Deng, Wei, Zhang, Gao, Xie, Zhou, Li, Zhou, Chang, Cheng, and Li]{li2026roboharness}
Z.~Li, Y.~Zhang, W.~Li, H.~Huang, C.~Wang, C.~Zhang, S.~Deng, Y.~Wei, T.~Zhang, R.~Gao, B.~Xie, B.~Zhou, J.~Li, K.~Zhou, Y.~Chang, J.~Cheng, and Y.~Li.
\newblock {Robo-Harness K1}: Harnessing robot-use agents via perception augmentation.
\newblock \emph{arXiv preprint arXiv:2609.29389}, 2026{\natexlab{b}}.
\newblock URL \url{https://arxiv.org/abs/2609.29389}.

\bibitem[Liang et~al.(2023)Liang, Huang, Xia, Xu, Hausman, Ichter, Florence, and Zeng]{liang2023code}
J.~Liang, W.~Huang, F.~Xia, P.~Xu, K.~Hausman, B.~Ichter, P.~Florence, and A.~Zeng.
\newblock Code as policies: Language model programs for embodied control.
\newblock In \emph{IEEE International Conference on Robotics and Automation (ICRA)}, 2023.
\newblock URL \url{https://doi.org/10.1109/ICRA48891.2023.10160591}.

\bibitem[Liu et~al.(2023)Liu, Zhu, Gao, Feng, Liu, Zhu, and Stone]{liu2023libero}
B.~Liu, Y.~Zhu, C.~Gao, Y.~Feng, Q.~Liu, Y.~Zhu, and P.~Stone.
\newblock {LIBERO}: Benchmarking knowledge transfer for lifelong robot learning.
\newblock In \emph{Advances in Neural Information Processing Systems (NeurIPS), Datasets and Benchmarks Track}, 2023.
\newblock URL \url{https://proceedings.neurips.cc/paper_files/paper/2023/hash/8c3c666820ea055a77726d66fc7d447f-Abstract-Datasets_and_Benchmarks.html}.

\bibitem[Lu et~al.(2026)Lu, Wu, Kou, Lin, Fu, Xiao, Mandlekar, Xu, Shi, Goldberg, Chen, Chowdhury, Kautz, Zhu, Fan, and Wang]{lu2026aspire}
R.~Lu, Y.~Wu, E.~Kou, H.~Lin, L.~Fu, W.~Xiao, A.~Mandlekar, Y.~Xu, G.~Shi, K.~Goldberg, A.~Chen, M.~Chowdhury, J.~Kautz, Y.~Zhu, L.~J. Fan, and G.~Wang.
\newblock {ASPIRE}: Agentic {/Skills} discovery for robotics.
\newblock arXiv:2607.00272, 2026.
\newblock URL \url{https://arxiv.org/abs/2607.00272}.

\bibitem[Luo et~al.(2026)Luo, He, Wu, Pan, Ren, Guo, Yang, Zuo, Kou, Yang, Lai, Ding, Yu, Zhang, Qiu, Li, and Ding]{luo2026handson}
T.~Luo, Y.~He, H.~Wu, T.~Pan, D.~Ren, H.~Guo, J.~Yang, Y.~Zuo, Z.~Kou, K.~Yang, Z.~Lai, Y.~Ding, J.~Yu, Y.~Zhang, Z.~Qiu, H.~Li, and N.~Ding.
\newblock {HandsOn}: A large-scale simulation benchmark for generalizable dexterous manipulation.
\newblock \emph{arXiv preprint arXiv:2610.26765}, 2026.
\newblock URL \url{https://arxiv.org/abs/2610.26765}.

\bibitem[Ma et~al.(2024)Ma, Liang, Wang, Huang, Bastani, Jayaraman, Zhu, Fan, and Anandkumar]{ma2024eureka}
Y.~J. Ma, W.~Liang, G.~Wang, D.-A. Huang, O.~Bastani, D.~Jayaraman, Y.~Zhu, L.~Fan, and A.~Anandkumar.
\newblock Eureka: Human-level reward design via coding large language models.
\newblock In \emph{International Conference on Learning Representations (ICLR)}, 2024.
\newblock URL \url{https://openreview.net/forum?id=IEduRUO55F}.

\bibitem[Macenski and Jambrecic(2021)]{macenski2021slamtoolbox}
S.~Macenski and I.~Jambrecic.
\newblock {SLAM Toolbox}: {SLAM} for the dynamic world.
\newblock \emph{Journal of Open Source Software}, 6\penalty0 (61):\penalty0 2783, 2021.
\newblock URL \url{https://doi.org/10.21105/joss.02783}.

\bibitem[Macenski et~al.(2020)Macenski, Mart{\'i}n, White, and Gin{\'e}s~Clavero]{macenski2020nav2}
S.~Macenski, F.~Mart{\'i}n, R.~White, and J.~Gin{\'e}s~Clavero.
\newblock The {Marathon 2}: A navigation system.
\newblock In \emph{IEEE/RSJ International Conference on Intelligent Robots and Systems (IROS)}, 2020.
\newblock URL \url{https://doi.org/10.1109/IROS45743.2020.9341207}.

\bibitem[Macenski et~al.(2022)Macenski, Foote, Gerkey, Lalancette, and Woodall]{macenski2022ros2}
S.~Macenski, T.~Foote, B.~Gerkey, C.~Lalancette, and W.~Woodall.
\newblock {Robot Operating System 2}: Design, architecture, and uses in the wild.
\newblock \emph{Science Robotics}, 7\penalty0 (66):\penalty0 eabm6074, 2022.
\newblock URL \url{https://doi.org/10.1126/scirobotics.abm6074}.

\bibitem[Mees et~al.(2022)Mees, Hermann, Rosete-Beas, and Burgard]{mees2022calvin}
O.~Mees, L.~Hermann, E.~Rosete-Beas, and W.~Burgard.
\newblock {CALVIN}: A benchmark for language-conditioned policy learning for long-horizon robot manipulation tasks.
\newblock \emph{IEEE Robotics and Automation Letters}, 7\penalty0 (3):\penalty0 7327--7334, 2022.
\newblock URL \url{https://doi.org/10.1109/LRA.2022.3180108}.

\bibitem[Mittal et~al.(2025)Mittal, Roth, Tigue, Richard, Zhang, Du, Serrano-Mu{\~n}oz, Yao, Zurbr{\"u}gg, Rudin, Wawrzyniak, Rakhsha, Denzler, Heiden, Borovicka, Ahmed, Akinola, Anwar, Carlson, Feng, Garg, Gasoto, Gulich, Guo, Gussert, Hansen, Kulkarni, Li, Liu, Makoviychuk, Malczyk, Mazhar, Moghani, Murali, Noseworthy, Poddubny, Ratliff, Rehberg, Schwarke, Singh, Smith, Tang, Thaker, Trepte, {Van Wyk}, Yu, Millane, Ramasamy, Steiner, Subramanian, Volk, Chen, Jawale, Kuruttukulam, Lin, Mandlekar, Patzwaldt, Welsh, Zhao, Anes, Lafleche, Mo{\"e}nne-Loccoz, Park, Stepinski, {Van Gelder}, Amevor, Carius, Chang, Chen, de~Heras~Ciechomski, Daviet, Mohajerani, von Muralt, Reutskyy, Sauter, Schirm, Shi, Terdiman, Vilella, Widmer, Yeoman, Chen, Grizan, Li, Li, Smith, Wiltz, Alexis, Chang, Chu, Fan, Farshidian, Handa, Huang, Hutter, Narang, Pouya, Sheng, Zhu, Macklin, Moravanszky, Reist, Guo, Hoeller, and State]{mittal2025isaaclab}
M.~Mittal, P.~Roth, J.~Tigue, A.~Richard, O.~Zhang, P.~Du, A.~Serrano-Mu{\~n}oz, X.~Yao, R.~Zurbr{\"u}gg, N.~Rudin, L.~Wawrzyniak, M.~Rakhsha, A.~Denzler, E.~Heiden, A.~Borovicka, O.~Ahmed, I.~Akinola, A.~Anwar, M.~T. Carlson, J.~Y. Feng, A.~Garg, R.~Gasoto, L.~Gulich, Y.~Guo, M.~Gussert, A.~Hansen, M.~Kulkarni, C.~Li, W.~Liu, V.~Makoviychuk, G.~Malczyk, H.~Mazhar, M.~Moghani, A.~Murali, M.~Noseworthy, A.~Poddubny, N.~Ratliff, W.~Rehberg, C.~Schwarke, R.~Singh, J.~L. Smith, B.~Tang, R.~Thaker, M.~Trepte, K.~{Van Wyk}, F.~Yu, A.~Millane, V.~Ramasamy, R.~Steiner, S.~Subramanian, C.~Volk, C.~Chen, N.~Jawale, A.~V. Kuruttukulam, M.~A. Lin, A.~Mandlekar, K.~Patzwaldt, J.~Welsh, H.~Zhao, F.~Anes, J.-F. Lafleche, N.~Mo{\"e}nne-Loccoz, S.~Park, R.~Stepinski, D.~{Van Gelder}, C.~Amevor, J.~Carius, J.~Chang, A.~H. Chen, P.~de~Heras~Ciechomski, G.~Daviet, M.~Mohajerani, J.~von Muralt, V.~Reutskyy, M.~Sauter, S.~Schirm, E.~L. Shi, P.~Terdiman, K.~Vilella, T.~Widmer, G.~Yeoman, T.~Chen, S.~Grizan, C.~Li, L.~Li, C.~Smith,
  R.~Wiltz, K.~Alexis, Y.~Chang, D.~Chu, L.~Fan, F.~Farshidian, A.~Handa, S.~Huang, M.~Hutter, Y.~Narang, S.~Pouya, S.~Sheng, Y.~Zhu, M.~Macklin, A.~Moravanszky, P.~Reist, Y.~Guo, D.~Hoeller, and G.~State.
\newblock {Isaac Lab}: A {GPU}-accelerated simulation framework for multi-modal robot learning.
\newblock \emph{arXiv preprint arXiv:2511.04831}, 2025.
\newblock URL \url{https://arxiv.org/abs/2511.04831}.

\bibitem[Mower et~al.(2026)Mower, Wan, Yu, Grosnit, Gonzalez-Billandon, Zimmer, Liu, Palenicek, Tateo, Peters, Qu, Zhang, Lan, Cramariuc, Cadena, Hutter, Tian, Zhuang, Shao, Quan, Hao, Wang, and Bou-Ammar]{mower2026rosllm}
C.~E. Mower, Y.~Wan, H.~Yu, A.~Grosnit, J.~Gonzalez-Billandon, M.~Zimmer, P.~Liu, D.~Palenicek, D.~Tateo, J.~Peters, K.~Qu, M.~Zhang, G.~Lan, A.~Cramariuc, C.~Cadena, M.~Hutter, G.~Tian, Y.~Zhuang, K.~Shao, X.~Quan, J.~Hao, J.~Wang, and H.~Bou-Ammar.
\newblock A robot operating system framework for using large language models in embodied {AI}.
\newblock \emph{Nature Machine Intelligence}, 8\penalty0 (3):\penalty0 313--325, 2026.
\newblock URL \url{https://doi.org/10.1038/s42256-026-01186-z}.

\bibitem[Nasiriany et~al.(2024)Nasiriany, Maddukuri, Zhang, Parikh, Lo, Joshi, Mandlekar, and Zhu]{nasiriany2024robocasa}
S.~Nasiriany, A.~Maddukuri, L.~Zhang, A.~Parikh, A.~Lo, A.~Joshi, A.~Mandlekar, and Y.~Zhu.
\newblock {RoboCasa}: Large-scale simulation of household tasks for generalist robots.
\newblock In \emph{Robotics: Science and Systems (RSS)}, 2024.
\newblock URL \url{https://doi.org/10.15607/RSS.2024.XX.050}.

\bibitem[Royce et~al.(2025)Royce, Kaufmann, Becktor, Moon, Carpenter, Pak, Towler, Thakker, and Khattak]{royce2025rosa}
R.~Royce, M.~Kaufmann, J.~Becktor, S.~Moon, K.~Carpenter, K.~Pak, A.~Towler, R.~Thakker, and S.~Khattak.
\newblock Enabling novel mission operations and interactions with {ROSA}: The robot operating system agent.
\newblock In \emph{IEEE Aerospace Conference}, 2025.
\newblock URL \url{https://doi.org/10.1109/AERO63441.2025.11068426}.

\bibitem[Shen et~al.(2026)Shen, You, Liu, Zheng, Zha, Yamazaki, Zhang, Huang, Sun, Chen, He, Liu, Chang, Fragkiadaki, Shah, Schwager, Henderson, Abraham, and Xu]{shen2026embodiedswe}
Z.~Shen, H.~You, Y.~Liu, Z.~Zheng, L.~Zha, K.~Yamazaki, M.~Zhang, S.~Huang, J.~Sun, Q.~Chen, L.~He, K.~Liu, H.~Chang, K.~Fragkiadaki, D.~Shah, M.~Schwager, P.~Henderson, I.~Abraham, and C.~Xu.
\newblock {EmbodiedSWE}: Coding agents for long horizon dexterous robotics.
\newblock arXiv:2609.27308, 2026.
\newblock URL \url{https://arxiv.org/abs/2609.27308}.

\bibitem[Singh et~al.(2023)Singh, Blukis, Mousavian, Goyal, Xu, Tremblay, Fox, Thomason, and Garg]{singh2023progprompt}
I.~Singh, V.~Blukis, A.~Mousavian, A.~Goyal, D.~Xu, J.~Tremblay, D.~Fox, J.~Thomason, and A.~Garg.
\newblock {ProgPrompt}: Generating situated robot task plans using large language models.
\newblock In \emph{IEEE International Conference on Robotics and Automation (ICRA)}, 2023.
\newblock URL \url{https://doi.org/10.1109/ICRA48891.2023.10161317}.

\bibitem[Sun et~al.(2023)Sun, Zhuang, Kong, Dai, and Zhang]{sun2023adaplanner}
H.~Sun, Y.~Zhuang, L.~Kong, B.~Dai, and C.~Zhang.
\newblock {AdaPlanner}: Adaptive planning from feedback with language models.
\newblock In \emph{Advances in Neural Information Processing Systems (NeurIPS)}, 2023.
\newblock URL \url{https://proceedings.neurips.cc/paper_files/paper/2023/hash/b5c8c1c117618267944b2617add0a766-Abstract-Conference.html}.

\bibitem[Sundaralingam et~al.(2023)Sundaralingam, Hari, Fishman, Garrett, {Van Wyk}, Blukis, Millane, Oleynikova, Handa, Ramos, Ratliff, and Fox]{sundaralingam2023curobo}
B.~Sundaralingam, S.~K.~S. Hari, A.~Fishman, C.~Garrett, K.~{Van Wyk}, V.~Blukis, A.~Millane, H.~Oleynikova, A.~Handa, F.~Ramos, N.~Ratliff, and D.~Fox.
\newblock {cuRobo}: Parallelized collision-free minimum-jerk robot motion generation.
\newblock \emph{arXiv preprint arXiv:2310.17274}, 2023.
\newblock URL \url{https://arxiv.org/abs/2310.17274}.

\bibitem[Sundermeyer et~al.(2021)Sundermeyer, Mousavian, Triebel, and Fox]{sundermeyer2021contact}
M.~Sundermeyer, A.~Mousavian, R.~Triebel, and D.~Fox.
\newblock {Contact-GraspNet}: Efficient {6-DoF} grasp generation in cluttered scenes.
\newblock In \emph{IEEE International Conference on Robotics and Automation (ICRA)}, 2021.
\newblock URL \url{https://doi.org/10.1109/ICRA48506.2021.9561877}.

\bibitem[Tao et~al.(2025)Tao, Xiang, Shukla, Qin, Hinrichsen, Yuan, Bao, Lin, Liu, kai Chan, Gao, Li, Mu, Xiao, Gurha, Rajesh, Choi, Chen, Huang, Calandra, Chen, Luo, and Su]{tao2025maniskill3}
S.~Tao, F.~Xiang, A.~Shukla, Y.~Qin, X.~Hinrichsen, X.~Yuan, C.~Bao, X.~Lin, Y.~Liu, T.~kai Chan, Y.~Gao, X.~Li, T.~Mu, N.~Xiao, A.~Gurha, V.~N. Rajesh, Y.~W. Choi, Y.-R. Chen, Z.~Huang, R.~Calandra, R.~Chen, S.~Luo, and H.~Su.
\newblock {ManiSkill3}: {GPU} parallelized robotics simulation and rendering for generalizable embodied {AI}.
\newblock arXiv:2410.00425, 2025.
\newblock URL \url{https://arxiv.org/abs/2410.00425}.

\bibitem[Todorov et~al.(2012)Todorov, Erez, and Tassa]{todorov2012mujoco}
E.~Todorov, T.~Erez, and Y.~Tassa.
\newblock {MuJoCo}: A physics engine for model-based control.
\newblock In \emph{IEEE/RSJ International Conference on Intelligent Robots and Systems (IROS)}, 2012.
\newblock URL \url{https://doi.org/10.1109/IROS.2012.6386109}.

\bibitem[Wang et~al.(2024{\natexlab{a}})Wang, Xie, Jiang, Mandlekar, Xiao, Zhu, Fan, and Anandkumar]{wang2024voyager}
G.~Wang, Y.~Xie, Y.~Jiang, A.~Mandlekar, C.~Xiao, Y.~Zhu, L.~Fan, and A.~Anandkumar.
\newblock Voyager: An open-ended embodied agent with large language models.
\newblock \emph{Transactions on Machine Learning Research (TMLR)}, 2024{\natexlab{a}}.
\newblock URL \url{https://openreview.net/forum?id=ehfRiF0R3a}.

\bibitem[Wang et~al.(2026{\natexlab{a}})Wang, Jie, Yan, Heng, and Li]{wang2026regenharness}
K.~Wang, H.~Jie, Y.~Yan, Z.~Heng, and Z.~Li.
\newblock {RegenHarness}: A robot agent harness with evidence-gated recursive self-improvement.
\newblock \emph{arXiv preprint arXiv:2609.27612}, 2026{\natexlab{a}}.
\newblock URL \url{https://arxiv.org/abs/2609.27612}.

\bibitem[Wang et~al.(2026{\natexlab{b}})Wang, Wang, Li, Ban, Chen, Ge, Qin, Li, and Zhu]{wang2026thea}
Q.~Wang, T.~Wang, C.~Li, S.~Ban, Y.~Chen, Y.~Ge, J.~Qin, C.~Li, and W.~Zhu.
\newblock Towards the harness of embodied agents.
\newblock \emph{arXiv preprint arXiv:2608.11246}, 2026{\natexlab{b}}.
\newblock URL \url{https://arxiv.org/abs/2608.11246}.

\bibitem[Wang et~al.(2024{\natexlab{b}})Wang, Chen, Yuan, Zhang, Li, Peng, and Ji]{wang2024codeact}
X.~Wang, Y.~Chen, L.~Yuan, Y.~Zhang, Y.~Li, H.~Peng, and H.~Ji.
\newblock Executable code actions elicit better {LLM} agents.
\newblock In \emph{International Conference on Machine Learning (ICML)}, 2024{\natexlab{b}}.
\newblock URL \url{https://proceedings.mlr.press/v235/wang24h.html}.

\bibitem[Wang et~al.(2026{\natexlab{c}})Wang, Zheng, Zhu, Xu, Shen, and Cai]{wang2026bidex100}
Y.~Wang, K.~Zheng, X.~Zhu, C.~Xu, Y.~Shen, and S.~Cai.
\newblock {BiDex-100}: A comprehensive benchmark for bimanual dexterous manipulation across 100+ simulation tasks.
\newblock \emph{arXiv preprint arXiv:2610.25459}, 2026{\natexlab{c}}.
\newblock URL \url{https://arxiv.org/abs/2610.25459}.

\bibitem[Xiang et~al.(2020)Xiang, Qin, Mo, Xia, Zhu, Liu, Liu, Jiang, Yuan, Wang, Yi, Chang, Guibas, and Su]{xiang2020sapien}
F.~Xiang, Y.~Qin, K.~Mo, Y.~Xia, H.~Zhu, F.~Liu, M.~Liu, H.~Jiang, Y.~Yuan, H.~Wang, L.~Yi, A.~X. Chang, L.~J. Guibas, and H.~Su.
\newblock {SAPIEN}: A {SimulAted} part-based interactive {ENvironment}.
\newblock In \emph{IEEE/CVF Conference on Computer Vision and Pattern Recognition (CVPR)}, 2020.
\newblock URL \url{https://doi.org/10.1109/CVPR42600.2020.01111}.

\bibitem[{Xiaomi Robotics Team} et~al.(2026){Xiaomi Robotics Team}, Guo, Jin, Li, Li, Li, Liu, Peng, Qin, Su, Sun, Sun, Suo, Wang, Wang, Wu, Xia, Zhang, Zhao, Chen, Chen, He, Li, Li, Li, Qu, Song, Xiang, Xie, Xu, Ye, Ye, Zhao, and Zhou]{guo2026xiaomirobotics1}
{Xiaomi Robotics Team}, J.~Guo, P.~Jin, J.~Li, P.~Li, Y.~Li, F.~Liu, W.~Peng, O.~Qin, Y.~Su, N.~Sun, Q.~Sun, R.~Suo, H.~Wang, Y.~Wang, R.~Wu, C.~Xia, L.~Zhang, J.~Zhao, G.~Chen, W.~Chen, X.~He, B.~Li, Q.~Li, Z.~Li, H.~Qu, W.~Song, D.~Xiang, Y.~Xie, P.~Xu, H.~Ye, W.~Ye, H.~Zhao, and Q.~Zhou.
\newblock {Xiaomi-Robotics-1}: Scaling vision-language-action models with over {100K} hours of real-world trajectories.
\newblock \emph{arXiv preprint arXiv:2607.15330}, 2026.
\newblock URL \url{https://arxiv.org/abs/2607.15330}.

\bibitem[Xie et~al.(2024)Xie, Zhang, Chen, Li, Zhao, Cao, Hua, Cheng, Shin, Lei, Liu, Xu, Zhou, Savarese, Xiong, Zhong, and Yu]{xie2024osworld}
T.~Xie, D.~Zhang, J.~Chen, X.~Li, S.~Zhao, R.~Cao, T.~J. Hua, Z.~Cheng, D.~Shin, F.~Lei, Y.~Liu, Y.~Xu, S.~Zhou, S.~Savarese, C.~Xiong, V.~Zhong, and T.~Yu.
\newblock {OSWorld}: Benchmarking multimodal agents for open-ended tasks in real computer environments.
\newblock In \emph{Advances in Neural Information Processing Systems (NeurIPS), Datasets and Benchmarks Track}, 2024.
\newblock URL \url{https://proceedings.neurips.cc/paper_files/paper/2024/hash/5d413e48f84dc61244b6be550f1cd8f5-Abstract-Datasets_and_Benchmarks_Track.html}.

\bibitem[Yang et~al.(2024)Yang, Jimenez, Wettig, Lieret, Yao, Narasimhan, and Press]{yang2024sweagent}
J.~Yang, C.~E. Jimenez, A.~Wettig, K.~Lieret, S.~Yao, K.~Narasimhan, and O.~Press.
\newblock {SWE-agent}: Agent-computer interfaces enable automated software engineering.
\newblock In \emph{Advances in Neural Information Processing Systems (NeurIPS)}, 2024.
\newblock URL \url{https://proceedings.neurips.cc/paper_files/paper/2024/hash/5a7c947568c1b1328ccc5230172e1e7c-Abstract-Conference.html}.

\bibitem[Yang et~al.(2026)Yang, Chen, Peng, Wu, Duan, and Zhang]{yang2026ora}
Y.~Yang, J.~Chen, Q.~Peng, Y.~Wu, S.~Duan, and H.~Zhang.
\newblock {ORA} v0.1: Robot-use agents now write code, move smoothly, and reach 40\% on {RoboDojo}.
\newblock FastRUA Blog, 2026.
\newblock URL \url{https://fastrua.ai/blog/2026-11-code-mode/}.

\bibitem[Yuan et~al.(2026)Yuan, Zuo, Huang, Zhang, Park, Yang, Zhang, Chen, Ouyang, He, Lv, Wu, Liu, Zhao, Luo, Li, Qian, Ge, Gao, Yang, Deng, Xu, Huang, Zhou, Xu, Liu, Abbeel, and Ding]{yuan2026openrua}
J.~Yuan, Y.~Zuo, X.~Huang, W.~Zhang, K.~Park, J.~Yang, T.~Zhang, R.~Chen, Y.~Ouyang, B.~He, X.~Lv, H.~Wu, J.~Liu, J.~Zhao, T.~Luo, H.~Li, C.~Qian, J.~Ge, H.-A. Gao, K.~Yang, J.~Deng, Q.~Xu, S.~Huang, B.~Zhou, M.~Xu, Z.~Liu, P.~Abbeel, and N.~Ding.
\newblock Democratizing robot-use agents: A unified harness with open models.
\newblock \emph{arXiv preprint arXiv:2611.01560}, 2026.
\newblock URL \url{https://arxiv.org/abs/2611.01560}.

\bibitem[Zhai et~al.(2025)Zhai, Liu, Fang, Cai, Ma, Yin, Wang, Zhou, Wang, Shi, Liang, Wang, Wang, Gan, Yu, Li, Liu, Chen, Chen, and Xu]{zhai2025walloss}
A.~Zhai, B.~Liu, B.~Fang, C.~Cai, E.~Ma, E.~Yin, H.~Wang, H.~Zhou, J.~Wang, L.~Shi, L.~Liang, M.~Wang, Q.~Wang, R.~Gan, R.~Yu, S.~Li, S.~Liu, S.~Chen, V.~Chen, and Z.~Xu.
\newblock Igniting {VLMs} toward the embodied space.
\newblock \emph{arXiv preprint arXiv:2509.11766}, 2025.
\newblock URL \url{https://arxiv.org/abs/2509.11766}.

\bibitem[Zhu et~al.(2020)Zhu, Wong, Mandlekar, Mart{\'i}n-Mart{\'i}n, Joshi, Lin, Maddukuri, Nasiriany, and Zhu]{zhu2020robosuite}
Y.~Zhu, J.~Wong, A.~Mandlekar, R.~Mart{\'i}n-Mart{\'i}n, A.~Joshi, K.~Lin, A.~Maddukuri, S.~Nasiriany, and Y.~Zhu.
\newblock {robosuite}: A modular simulation framework and benchmark for robot learning.
\newblock \emph{arXiv preprint arXiv:2009.12293}, 2020.
\newblock URL \url{https://arxiv.org/abs/2009.12293}.

\end{thebibliography}

\clearpage
\appendix

\section{\kinex System Architecture}
\label{app:implementation}

This appendix outlines the architectural details underlying Sections~\ref{sec:architecture}--\ref{sec:selfimprove}.

\subsection{Host Stack, Device Supervision, and Persistent Execution}
\label{app:stack}

\kinex separates its core robotics runtime from the agent frontend, allowing the same execution backend to serve both its standalone terminal client and external coding agents via MCP.
Each workspace runs inside an isolated Python and ROS~2 environment provisioned on demand, keeping hardware drivers, simulator bindings, and neural model dependencies decoupled from the host system and from one another.

Device lifecycle operations, including loading, unloading, and health monitoring, stay at the host supervision layer rather than inside \code{exec} scripts so transient agent code cannot alter hardware ownership.
Logical devices also decouple cleanly from OS process boundaries.
A single device can wrap one dedicated ROS~2 node (1:1), coordinate several cooperating nodes such as an arm driver and an inverse-kinematics solver (1:N), or bind disjoint endpoints on a shared external stack such as a multi-camera driver or simulator world process (N:1).
Unloading a device reclaims only the processes it owns while leaving shared stacks untouched.

Across turns, a persistent background bridge maintains the ROS~2 context, world-clock subscription, and transform buffer while short-lived \code{exec} scripts attach and detach cleanly.
To keep interactive control responsive, high-bandwidth sensors such as cameras are subscribed lazily on demand, incoming observations pass through bounded latest-value queues so control loops never read stale backlogs, and workspace libraries reload dynamically between turns without restarting devices.

\subsection{Spatiotemporal Management}
\label{app:world-clock}

\kinex centralizes spatial frame management in a shared ROS~2 \code{tf2} tree rather than delegating coordinate conventions to individual drivers.
Calibrated static mounts from device profiles are published as static transforms, while moving links are updated continuously from URDF kinematics and measured joint states.
The persistent runtime bridge subscribes to this tree and maintains a rolling transform buffer, allowing agent scripts to coordinate queries across any pair of device frames without custom frame bookkeeping.
Cameras with non-pinhole optics can likewise expose custom projection services behind the same camera interface.

On the temporal side, every sensor reading, joint state, and transform is stamped against the unified \code{world} clock (wall-clock time on physical hardware, or simulation time in \kinexsim).
Because all streams share a single time base, the runtime can align frames and observations by their exact acquisition timestamps, for example looking up the pose of a moving wrist camera at the exact instant an image was captured rather than mixing measurements across time.

\section{Real-World Onboarding and Calibration}
\label{app:onboarding}

\subsection{Cooperative Device Onboarding}
\label{app:onboarding-process}

Rather than requiring manual ROS~2 bring-up, \kinex provides an interactive \code{/onboarding} skill through which the agent and human operator cooperatively survey the physical cell and decide which devices need to be onboarded.
Working from this survey, the agent translates vendor SDKs, URDFs, and workspace details into schema-validated device definitions.

For each device type, \kinex supplies recommended profile templates, operation templates, and interface contracts.
For example, a robotic arm is recommended to implement standard operations such as \code{joint\_state} reporting and basic joint control.
These templates encourage standardized implementations across hardware without compromising flexibility.
If a vendor SDK exposes additional higher-level operations, such as Cartesian pose control or built-in planners, \kinex accepts them directly alongside the recommended contract rather than restricting hardware to a rigid wrapper.

\subsection{Calibration}
\label{app:calibration}

Once devices are online, the agent runs the \code{/calibrate} skill to align sensors, frames, and actuators through standard \code{exec} scripts.
Each routine collects settled measurements, solves for the target parameters, checks estimation residuals, and writes verified values back into the corresponding \code{profile.yaml}.
Table~\ref{tab:app-calibration} lists the built-in calibration routines in \kinex, the parameters each calibrates, and the method used.

\begin{table}[!htbp]
\centering
\caption{\textbf{Built-in calibration routines in \kinex.}
Each routine executes via \code{exec} and writes verified parameters back to the corresponding \code{profile.yaml}.}
\label{tab:app-calibration}
\scriptsize
\setlength{\tabcolsep}{4.5pt}
\begin{tabularx}{\linewidth}{@{} l >{\raggedright\arraybackslash}X >{\raggedright\arraybackslash}X @{}}
\toprule
\textbf{Calibration} & \textbf{Calibrated Parameters} & \textbf{Method} \\
\midrule
Camera intrinsics & Focal lengths, principal point, and distortion coefficients & Brown--Conrady pinhole and equidistant fisheye checkerboard calibration \\
\addlinespace[1.5pt]
Hand-eye \& stereo extrinsics & Eye-in-hand or eye-to-hand rigid transform and inter-camera baseline & Tsai--Lenz hand-eye ($AX = XB$) and joint multi-camera stereo optimization \\
\addlinespace[1.5pt]
Static workspace mounts & Rigid transform linking fixed cameras or fixtures to the robot base or world frame & SVD Kabsch point-set alignment \\
\addlinespace[1.5pt]
Tool-center point (TCP) & End-effector tip offset relative to the mounting flange & Multi-orientation pivot estimation \\
\addlinespace[1.5pt]
Sensor bias \& base checks & IMU and force--torque zero-bias offsets; mobile-base scale, heading, and stop response & Settled static averaging and commanded odometry displacement tests \\
\bottomrule
\end{tabularx}
\end{table}

\section{\kinexsim Benchmarks and Architecture}
\label{app:kinex-sim}

\subsection{Supported Benchmarks and Configurations}
\label{app:kinex-sim-benchmarks}

Table~\ref{tab:simulators} summarizes the eight public robotics benchmarks packaged in \kinexsim, covering 14 robot embodiments and 892 base tasks across MuJoCo, SAPIEN, and Isaac-family engines.
Rather than fixing a single control or sensing abstraction per benchmark, \kinexsim exposes multiple workspace configurations for each simulator without altering the underlying physics backend.
For example, users can switch LIBERO between joint-position and operational-space control, configure RoboCasa with operational-space RGB or joint-position RGB-D observations, or select raw joint topics, depth sensing, or motion-level actions in RoboDojo.
Each exported workspace also embeds exact simulator calibration, including custom lens projection models in HandsOn and per-seed randomized camera mounts in HandsOn and BiDex-100, and accepts \emph{Code-as-Skill} libraries through the same workspace layout as hand-authored presets.

\begin{table}[!htbp]
\centering
\caption{\textbf{Public robotics benchmarks supported by \kinexsim.}
Every simulator exports native \kinex workspaces, supports \code{realtime} and \code{stepped} execution, and uses the original benchmark evaluators for scoring.}
\label{tab:simulators}
\scriptsize
\setlength{\tabcolsep}{0pt}
\begin{tabular*}{\linewidth}{@{\extracolsep{\fill}} l l l c l @{}}
\toprule
\textbf{Simulator} & \textbf{Engine} & \textbf{Embodiment (DoF)} & \textbf{Tasks} & \textbf{Sensing \& Control} \\
\midrule
ABC~\citep{allshire2026abc} & MuJoCo 3.8 & Dual YAM + grippers (14) & 33 & 3$\times$ RGB-D; joint \& gripper targets \\
LIBERO~\citep{liu2023libero} & MuJoCo 3.2 & Franka Panda, 5 rigs (8) & 130 & 2$\times$ RGB; joint pos.\ or OSC pose \\
RoboTwin 2.0~\citep{chen2026robotwin2} & SAPIEN 3.0 & Dual ALOHA AgileX (14) & 50 & 3$\times$ RGB-D; joint \& gripper targets \\
RoboDojo~\citep{chen2026robodojo} & Isaac Sim 5.1 & Dual ARX X5 (14) & 42 & RGB / RGB-D; motion actions or joints \\
RoboCasa~\citep{nasiriany2024robocasa} & MuJoCo 3.3 & PandaOmron mobile (12) & 365 & RGB / RGB-D; OSC pose or joint pos. \\
BEHAVIOR~\citep{li2022behavior1k} & OmniGibson & R1Pro bimanual mob.\ (23) & 100 & 3$\times$ RGB-D; base, torso, dual arms \\
HandsOn~\citep{luo2026handson} & Isaac Lab & Dual ROKAE + Wuji (54) & 66 & 3$\times$ RGB; palm poses + 20-DoF hands \\
BiDex-100~\citep{wang2026bidex100} & MuJoCo 3.8 & FR3v2 / Astribot + Sharpa (58) & 106 & 3$\times$ RGB-D; 58-DoF joints, OOD cams \\
\bottomrule
\end{tabular*}
\end{table}

\subsection{Execution Isolation and Parallel Rollouts}
\label{app:kinex-sim-isolation}

Running heterogeneous simulators as native ROS~2 workspaces requires isolating conflicting Python, physics, and GPU dependencies without modifying upstream benchmark code.
\kinexsim packages each suite in a dedicated environment where physics runs on a single thread alongside a background ROS~2 executor.
Engines compatible with the ROS~2 Python runtime (MuJoCo and SAPIEN) run in-process, whereas Isaac-family suites (RoboDojo, BEHAVIOR, and HandsOn) execute physics and rendering in an isolated sidecar worker pinned to a single GPU and linked to the ROS~2 world node over local IPC.

To support concurrent rollouts on one machine without cross-talk, \kinexsim dynamically leases a separate ROS~2 domain ID for each trial.
Under stepped execution, cameras render lazily only when subscribed to avoid unnecessary GPU work, and final episode scoring always runs out of band via each benchmark's unmodified evaluator.

\section{Self-Improvement Mechanisms}
\label{app:self-improve}

This appendix describes key mechanisms behind the self-improvement pipeline in Section~\ref{sec:selfimprove}.

\subsection{Sandboxed Execution and Verdict Isolation}
\label{app:self-improve-sandbox}

Every practice worker and every distillation session runs inside a mandatory sandbox, using Linux namespaces (\code{bubblewrap}) where available or a Docker container otherwise.
Inside the sandbox, agents have read-only access to the host runtime, \kinex binaries, and shared Python/ROS environment, and can write only to their own workspace and log directory.
Session histories and subagent records stay private to each container so concurrent jobs cannot inspect one another's work.

Crucially, \kinexsim and the benchmark evaluator run outside the sandbox in the host trial process and communicate with the worker only over ROS~2.
Because campaign state, simulator processes, and verdict files have no path inside the container, a practice agent cannot disrupt physics, inspect sibling trials, or tamper with its pass/fail verdict.

\subsection{Deterministic Orchestration and Multi-Episode Practice}
\label{app:self-improve-orchestration}

Rather than relying on an LLM or fragile in-memory history to drive the outer loop, the orchestrator is a deterministic Python controller that tracks every trial and distillation job through explicit files on disk.
Long campaigns therefore resume cleanly across restarts, and infrastructure faults such as simulator crashes or model API rate limits are left unscored and retried with backoff rather than counted as manipulation failures.
Parallel trials launch with staggered starts across available GPUs, and tasks can open progressively in batches as the library matures.

Within a practice trial, a worker attempts a task for up to $N$ sequential episodes until its first success.
Each episode starts a fresh simulator scene and a fresh conversation, while any helper files the worker writes carry over across episodes; once the trial ends, the harness archives the worker's code changes alongside its structured summary memos for distillation.
When backtesting is enabled, a solved task is re-evaluated using only the newly published global library under a standard zero-shot prompt that names no skills, verifying that the library transfers without task-specific hints.

\subsection{Distillation, Static Validation, and Publishing}
\label{app:self-improve-distill}

Between practice waves, the distillation agent works inside its own sandboxed workspace containing read-only copies of scored transcripts, verdicts, worker memos, and code diffs, and can delegate parallel trace inspection to helper subagents.
Its private cross-wave memory, including failure tallies, verified hypotheses, and task schedules, remains separate from the shipped tool and skill library so internal bookkeeping never pollutes deployed workspaces.

Before any candidate library $L_{k+1}$ is promoted, a static validation gate audits it without executing untrusted robot code, verifying skill metadata, preventing collisions with built-in \code{kinex.lib} modules, parsing all Python files under the worker's interpreter, and confirming that every library function referenced in a skill is actually defined.
If validation reports an error, the distillation agent receives bounded repair turns within the same session; once clean, the release is published atomically as an immutable snapshot that installs verbatim into standard \kinex workspaces.

\section{Additional Results}
\label{app:results}

\subsection{RoboCasa Task Structure and Skill Transfer}
\label{app:robocasa-structure}

We select RoboCasa~\citep{nasiriany2024robocasa} to study \emph{Code-as-Skill} because it organizes 365 household manipulation tasks within a single shared kitchen domain on a common mobile manipulator (PandaOmron).
Across these tasks, the robot repeatedly interacts with the same families of physical fixtures (counters, cabinets, drawers, sinks, stoves, and small appliances) under varying kitchen layouts, object instances, and goals.
This shared embodiment and fixture structure makes RoboCasa a natural testbed for evaluating whether general-purpose tools and task-agnostic skills distilled on one subset of tasks transfer cleanly to others.

The 365 tasks follow a two-level compositional hierarchy consisting of 65 \emph{atomic} tasks and 300 \emph{composite} tasks.
Atomic tasks isolate single short-horizon behaviors, such as picking and placing items across surfaces, opening or closing hinged doors and drawers, sliding appliance racks, turning knobs or levers, pressing buttons, and navigating the kitchen.
Composite tasks are long-horizon, multi-step activities built by chaining multiple atomic skills together.
For example, preparing coffee (\code{prepare-coffee}) composes opening a cabinet door, retrieving a mug, navigating to the coffee station, seating the mug beneath the dispenser, and pressing the start button.
Because composite tasks reuse the same underlying perception, grasping, navigation, and fixture-manipulation building blocks, improvements distilled into shared Python utilities and procedural skills naturally compound across the benchmark rather than remaining tied to individual tasks.

Under the official leaderboard protocol, practice runs on the \code{pretrain} split using a disjoint seed set, while zero-shot evaluation uses the curated 50-task \code{target} benchmark over unseen kitchen scenes, objects, and seeds (seeds~20--21, 100 episodes per version).
The target benchmark comprises three splits, namely \emph{Atomic-Seen} (18 tasks), \emph{Composite-Seen} (16 tasks), and \emph{Composite-Unseen} (16 novel multi-step tasks held out from pretraining), allowing evaluation of transfer both to unseen scenes and layouts and to entirely unseen composite tasks.

\subsection{Failure Modes in Execution Traces}
\label{app:step-limit}

\begin{figure}[!htb]
\centering
\resizebox{\linewidth}{!}{\input{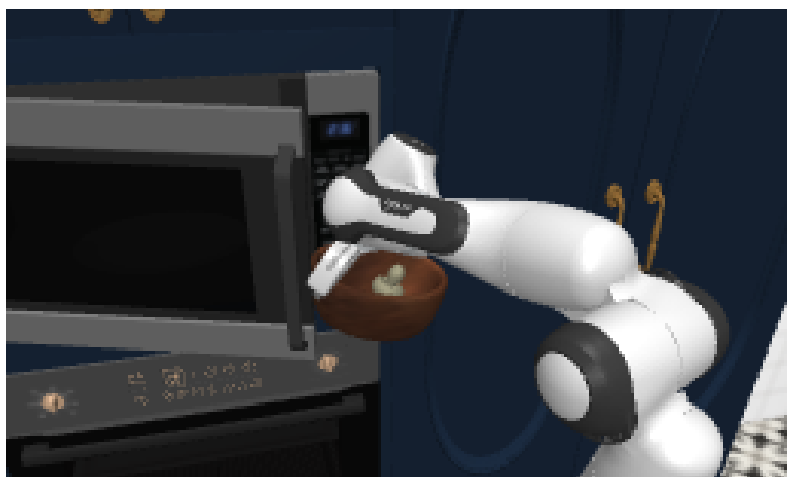}}
\captionsetup{skip=4pt}
\caption{\textbf{Three manipulation failures at the step limit.}
Each row follows one episode from an earlier camera observation (left image) to a later one (right image).}
\label{fig:step-limit-cases}
\end{figure}

Of the 131 episodes that exhausted their control-step budgets, 60 ended with a missed or unverified placement or contact effect, and 47 with a failed grasp or lost object (Table~\ref{tab:failure-modes}). On the same 100 RoboCasa trials with $L_{10}$, grasp or object-loss timeouts fell from 11 at \code{medium} to three at \code{xhigh}. Figure~\ref{fig:step-limit-cases} follows three cases from an intermediate success to the obstacle the agent could not resolve in time.

\begin{table}[!htb]
\centering
\caption{\textbf{Why tasks remained unfinished at the step limit.}
Each column covers the same 84 RoboDojo task--layout pairs or 100 RoboCasa task--seed pairs within its benchmark. We assigned each timed-out episode one label from its final actions and task report.}
\label{tab:failure-modes}
\small
\setlength{\tabcolsep}{5pt}
\begin{tabularx}{\linewidth}{@{}X*{6}{r}@{}}
\toprule
 & \multicolumn{3}{c}{RoboDojo} & \multicolumn{3}{c}{RoboCasa} \\
\cmidrule(lr){2-4}\cmidrule(l){5-7}
 & \multicolumn{3}{c}{Hand-designed} & Basic ($L_0$) & \multicolumn{2}{c}{Code-as-Skill ($L_{10}$)} \\
 & \code{low} & \code{medium} & \code{xhigh} & \code{xhigh} & \code{medium} & \code{xhigh} \\
\midrule
Missed or unverified placement/contact & 13 & 14 & 11 & 9 & 9 & 4 \\
Failed grasp or lost object & 8 & 8 & 4 & 13 & 11 & 3 \\
Approach obstructed & 0 & 1 & 0 & 0 & 5 & 3 \\
Other or unresolved & 8 & 3 & 2 & 0 & 2 & 0 \\
\midrule
Total at step limit & 29 & 26 & 17 & 22 & 27 & 10 \\
\bottomrule
\end{tabularx}
\end{table}

\subsection{Agent Strategies in Execution Traces}
\label{app:agent-strategies}

\paragraph{Choosing when to look again.}
After a bottle handoff in RoboDojo, the \emph{Basic} agent put the lift, carry, and descent into one \code{exec} call. It ran 46 control steps before asking for another image, when it needed to decide whether to release the bottle over the bin. On the same task and layout (seed~0, layout~0), \code{uni-robot-agent} returned images to the model four times during the transfer (Figure~\ref{fig:robodojo-decisions}). Both \code{xhigh} runs succeeded. The estimated API cost for the full episode was \$0.80 with \emph{Basic} and \$3.95 with \code{uni-robot-agent}.

\paragraph{Using two views to revise a grasp.}
After a missed grasp, the agent marked the coin again in the head and wrist images. The supplied triangulation routine put it 12.6\,mm lower in the right-arm frame. The agent reopened the gripper, lowered its approach, and deposited the coin (100/100). RoboDojo's $L_{10}$ visual-registration skill documents how to pair wrist frames with joint readings at exposure and check the gap between viewing rays.

\begin{figure}[!htb]
\centering
\resizebox{\linewidth}{!}{\input{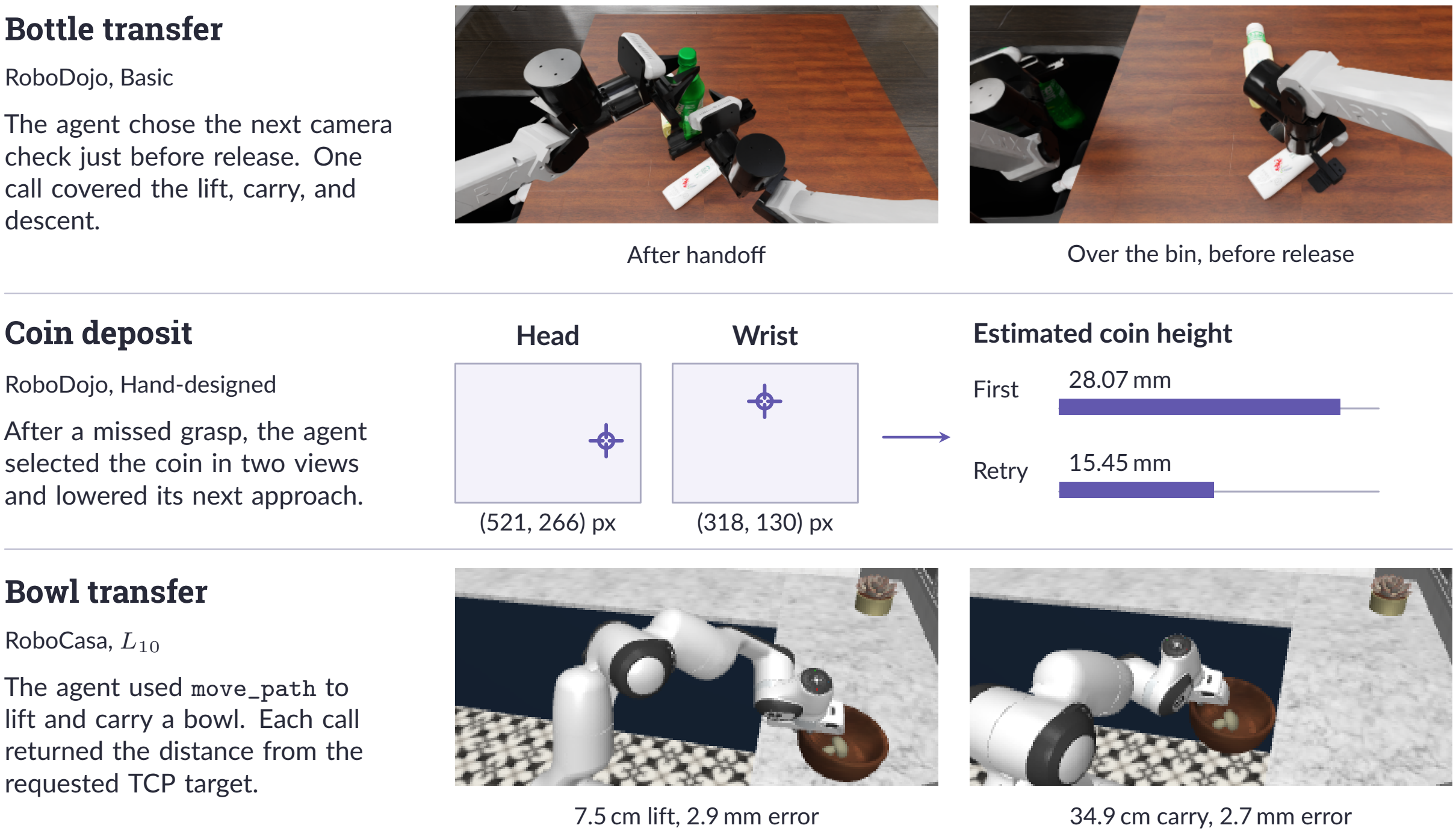}}
\captionsetup{skip=4pt}
\caption{\textbf{Decisions and feedback in three manipulation traces.}
Camera frames show the bottle and bowl transfers. The coin diagram shows the selected pixels and estimated heights. The bottle and coin tasks succeeded. The bowl reached both pictured targets before the door blocked placement (Figure~\ref{fig:step-limit-cases}).}
\label{fig:agent-strategies}
\end{figure}

\paragraph{Checking a reach inside the motion tool.}
On RoboCasa's \emph{Coffee Setup Mug}, the \emph{Basic} agent wrote a helper to solve inverse kinematics, send joint targets, and read back the tool-center-point (TCP) position. In $L_{10}$, \code{move\_tcp} also corrects residual error. On seed~20, one call reduced the maximum joint error from 0.0169 to 0.0011\,rad. The TCP finished 0.17\,mm from its target (tolerance 30\,mm). The mug later shifted and the episode timed out. On seed~21, $L_{10}$ finished in 303 steps and \emph{Basic} exhausted all 600. Figure~\ref{fig:agent-strategies} shows two reaches checked by $L_{10}$'s \code{move\_path} during a bowl transfer.

\section{Tool Design Comparison on RoboDojo}
\label{app:robodojo-tool-comparison}

\begin{figure}[!htb]
\centering
\resizebox{0.94\linewidth}{!}{\input{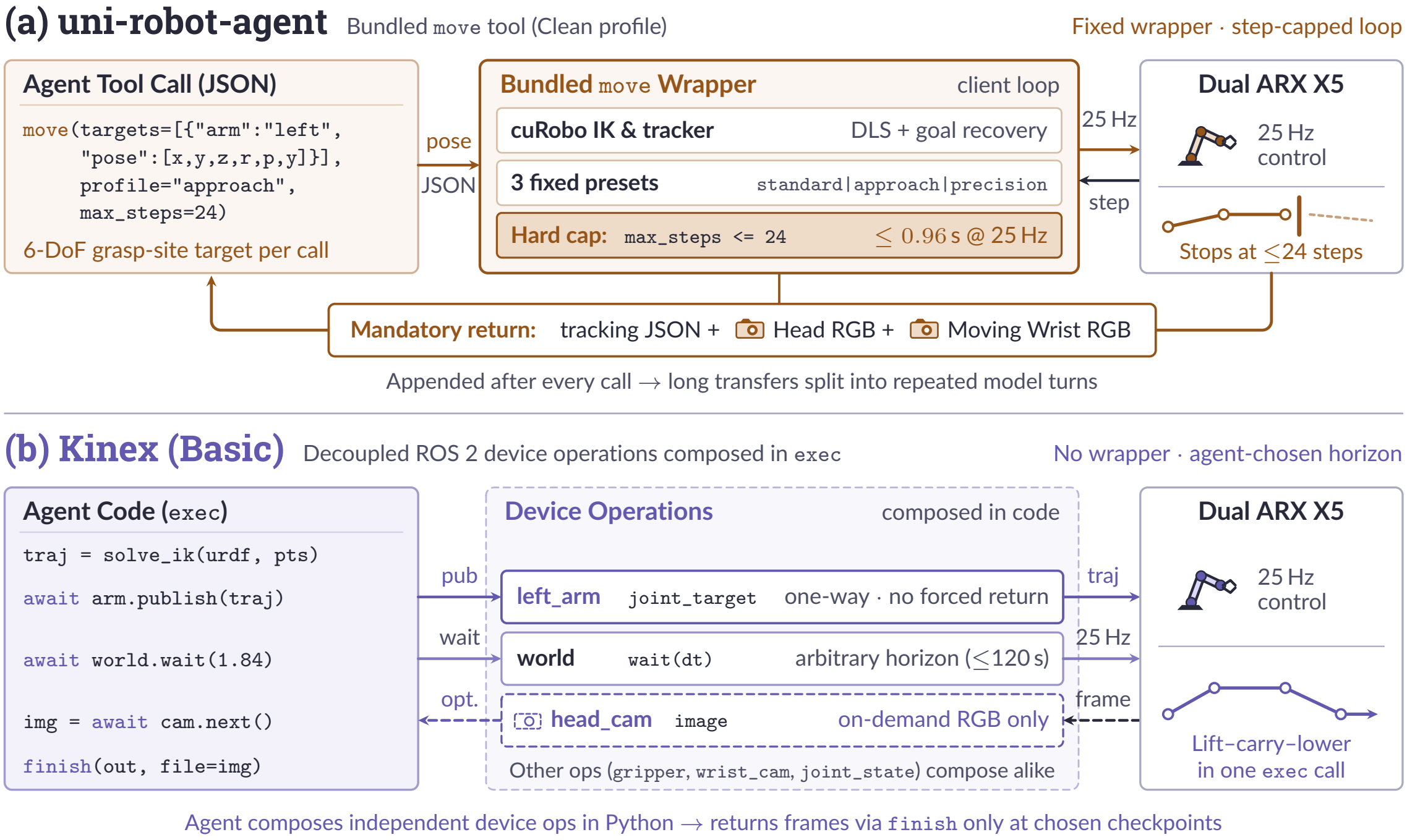}}
\captionsetup{skip=3pt}
\caption{\textbf{Arm tool design comparison on RoboDojo.}
\textbf{(a)}~\code{uni-robot-agent} bundles IK, tracking, fixed presets, a 24-step cap, and mandatory image returns inside one \code{move} tool.
\textbf{(b)}~\kinex (\emph{Basic}) decouples arm actuation, timing, and cameras into independent ROS~2 operations composed on demand inside \code{exec}.}
\label{fig:app-ura-vs-basic}
\end{figure}

To make the tool-design contrast behind our RoboDojo results (Sections~\ref{sec:exp-interactive} and~\ref{sec:exp-analysis}) concrete, Figure~\ref{fig:app-ura-vs-basic} and Table~\ref{tab:app-ura-vs-basic} compare the bundled \code{move} tool in \code{uni-robot-agent}'s Clean profile~\citep{yuan2026openrua} against the raw ROS~2 arm device interface in \kinex (\emph{Basic}) on the same Dual ARX~X5 robot at 25\,Hz control.

\paragraph{Bundled motion wrapper in uni-robot-agent.}
In \code{uni-robot-agent}, arm motion is packaged into a single \code{move} tool that combines cuRobo~\citep{sundaralingam2023curobo} IK, waypoint tracking, three fixed presets, and a 24-step cap, unconditionally appending tracking feedback plus head and moving-arm wrist RGB frames on every return.
This ready-made wrapper aids moderate reasoning on short moves (Table~\ref{tab:exp-robodojo}), but breaks multi-stage transfers into repeated model turns with redundant image tokens (Figure~\ref{fig:robodojo-decisions}).

\paragraph{Composable device primitives in \kinex (Basic).}
By contrast, \kinex (\emph{Basic}) provides no built-in planner or bundled motion wrapper.
Arm control is a one-way \code{joint\_target} topic alongside \code{arm.urdf} and raw state and stop primitives, decoupled from timing (\code{world.wait}) and cameras (\code{cam.next()}).
Composing these independent operations in \code{exec} lets the agent chain custom IK and multi-phase motions of arbitrary duration while inspecting cameras only at chosen checkpoints, explaining both its lower \code{medium}-effort starting point and its steep \code{xhigh} scaling at nearly $5\times$ lower API cost (Section~\ref{sec:exp-interactive}).

\begin{table}[!htb]
\centering
\captionsetup{skip=3pt}
\caption{\textbf{Arm-control interface comparison on RoboDojo.}
Contrast between the bundled \code{move} tool in \code{uni-robot-agent} (Clean profile) and the raw ROS~2 arm device interface in \kinex (\emph{Basic}) on the Dual ARX~X5 robot (25\,Hz control).}
\label{tab:app-ura-vs-basic}
\scriptsize
\renewcommand{\arraystretch}{0.94}
\setlength{\tabcolsep}{4pt}
\begin{tabularx}{\linewidth}{@{} >{\raggedright\arraybackslash}p{0.15\linewidth} >{\raggedright\arraybackslash}X >{\raggedright\arraybackslash}X @{}}
\toprule
\textbf{Dimension} & \textbf{uni-robot-agent (move tool)} & \textbf{\kinex (Basic arm device)} \\
\midrule
Control abstraction &
High-level JSON tool call specifying absolute 6-DoF world grasp-site pose $[x,y,z,\text{roll},\text{pitch},\text{yaw}]$ and optional metric gripper gap per arm &
Four raw ROS~2 primitives per arm (\code{joint\_state}, \code{pose\_state}, \code{joint\_target} topics; \code{stop} service) plus \code{arm.urdf}, invoked via Python \code{exec} \\
\addlinespace[1pt]
Kinematics \& trajectory planning &
Built-in cuRobo~\citep{sundaralingam2023curobo} IK with damped-least-squares fallback, 0.25\,rad per-step joint-delta guard, automatic goal-region search recovery, and incremental Cartesian waypoint tracking &
None pre-built; the agent writes its own IK, multi-waypoint paths, and closed-loop checks directly in Python using URDF kinematics \\
\addlinespace[1pt]
Motion profiles \& pacing &
Three fixed presets (\code{standard}: 4\,cm/step, 3\,cm/0.10\,rad tol.; \code{approach}: 4\,cm/step, 2\,cm/0.05\,rad; \code{precision}: 1\,cm/step, 5\,mm/0.05\,rad); translation and rotation interpolate together &
Continuous \code{JointTrajectory} waypoints with arbitrary spacing, velocity shaping, and strictly increasing \code{time\_from\_start} up to 120\,s; optional stamped start for dual-arm sync \\
\addlinespace[1pt]
Per-call horizon &
Schema-capped at $1 \le \code{max\_steps} \le 24$ control steps per call ($\le 0.96$\,s at 25\,Hz), splitting long transfers across turns &
Unbounded within episode budget; a single \code{exec} call spans micro-adjustments or full multi-stage lift--carry--lower sequences \\
\addlinespace[1pt]
Observation return &
Unconditionally appends state/feedback JSON plus final RGB images from the head camera and every moving arm's wrist camera after every call &
On demand; the agent samples cameras (\code{cam.next()}) and returns frames or JSON via \code{finish} only at chosen checkpoints \\
\bottomrule
\end{tabularx}
\end{table}

\end{document}